\documentclass[10pt,twocolumn,letterpaper]{article}

\usepackage[T1]{fontenc}

\usepackage[pagenumbers]{cvpr} 

\usepackage{cuted}    
\usepackage{currfile} 
\usepackage{caption}  

\usepackage{amsthm}   
\usepackage{multirow}
\usepackage{enumitem}
\usepackage{placeins} 
\usepackage{pifont}   
\usepackage{tabularx}
\usepackage{algorithm}     
\usepackage{algpseudocode}

\usepackage{newunicodechar}

\newunicodechar{ }{~}
\newunicodechar{¡}{\textexclamdown}
\newunicodechar{¢}{\textcent}
\newunicodechar{£}{\pounds}
\newunicodechar{¤}{\textcurrency}
\newunicodechar{¥}{\textyen}
\newunicodechar{¦}{\textbrokenbar}
\newunicodechar{§}{\S}
\newunicodechar{¨}{\textasciidieresis}
\newunicodechar{©}{\textcopyright}
\newunicodechar{ª}{\textordfeminine}
\newunicodechar{«}{\guillemotleft}
\newunicodechar{¬}{\ensuremath{\neg}}
\newunicodechar{­}{\-}
\newunicodechar{®}{\textregistered}
\newunicodechar{¯}{\textasciimacron}
\newunicodechar{°}{\ensuremath{^\circ}}
\newunicodechar{±}{\ensuremath{\pm}}
\newunicodechar{²}{\ensuremath{^2}}
\newunicodechar{³}{\ensuremath{^3}}
\newunicodechar{´}{\textasciiacute}
\newunicodechar{µ}{\ensuremath{\mu}}
\newunicodechar{¶}{\P}
\newunicodechar{·}{\ensuremath{\cdot}}
\newunicodechar{¸}{\c{}}
\newunicodechar{¹}{\ensuremath{^1}}
\newunicodechar{º}{\textordmasculine}
\newunicodechar{»}{\guillemotright}
\newunicodechar{¼}{\ensuremath{\tfrac{1}{4}}}
\newunicodechar{½}{\ensuremath{\tfrac{1}{2}}}
\newunicodechar{¾}{\ensuremath{\tfrac{3}{4}}}
\newunicodechar{¿}{\textquestiondown}
\newunicodechar{×}{\ensuremath{\times}}
\newunicodechar{÷}{\ensuremath{\div}}

\newunicodechar{–}{\textendash}
\newunicodechar{—}{\textemdash}
\newunicodechar{‘}{`}
\newunicodechar{’}{'}
\newunicodechar{“}{``}
\newunicodechar{”}{''}
\newunicodechar{…}{\ldots}
\newunicodechar{•}{\textbullet}
\newunicodechar{′}{\ensuremath{'}}
\newunicodechar{″}{\ensuremath{''}}

\newunicodechar{−}{\ensuremath{-}}
\newunicodechar{≤}{\ensuremath{\leq}}
\newunicodechar{≥}{\ensuremath{\geq}}
\newunicodechar{≈}{\ensuremath{\approx}}
\newunicodechar{≠}{\ensuremath{\neq}}
\newunicodechar{≡}{\ensuremath{\equiv}}
\newunicodechar{∼}{\ensuremath{\sim}}
\newunicodechar{≃}{\ensuremath{\simeq}}
\newunicodechar{∝}{\ensuremath{\propto}}
\newunicodechar{∈}{\ensuremath{\in}}
\newunicodechar{∉}{\ensuremath{\notin}}
\newunicodechar{⊂}{\ensuremath{\subset}}
\newunicodechar{⊆}{\ensuremath{\subseteq}}
\newunicodechar{∪}{\ensuremath{\cup}}
\newunicodechar{∩}{\ensuremath{\cap}}
\newunicodechar{→}{\ensuremath{\rightarrow}}
\newunicodechar{←}{\ensuremath{\leftarrow}}
\newunicodechar{↔}{\ensuremath{\leftrightarrow}}
\newunicodechar{⇒}{\ensuremath{\Rightarrow}}
\newunicodechar{⇔}{\ensuremath{\Leftrightarrow}}
\newunicodechar{↦}{\ensuremath{\mapsto}}
\newunicodechar{√}{\ensuremath{\surd}}
\newunicodechar{∞}{\ensuremath{\infty}}
\newunicodechar{∑}{\ensuremath{\sum}}
\newunicodechar{∏}{\ensuremath{\prod}}
\newunicodechar{∫}{\ensuremath{\int}}
\newunicodechar{∂}{\ensuremath{\partial}}
\newunicodechar{∇}{\ensuremath{\nabla}}
\newunicodechar{‖}{\ensuremath{\Vert}}
\newunicodechar{⟨}{\ensuremath{\langle}}
\newunicodechar{⟩}{\ensuremath{\rangle}}
\newunicodechar{⋅}{\ensuremath{\cdot}}
\newunicodechar{∘}{\ensuremath{\circ}}
\newunicodechar{⊗}{\ensuremath{\otimes}}
\newunicodechar{∀}{\ensuremath{\forall}}
\newunicodechar{∃}{\ensuremath{\exists}}
\newunicodechar{†}{\ensuremath{\dagger}}
\newunicodechar{‡}{\ensuremath{\ddagger}}
\newunicodechar{⋆}{\ensuremath{\star}}
\newunicodechar{∗}{\ensuremath{\ast}}
\newunicodechar{∅}{\ensuremath{\varnothing}}
\newunicodechar{⊥}{\ensuremath{\bot}}
\newunicodechar{ℓ}{\ensuremath{\ell}}

\newunicodechar{α}{\ensuremath{\alpha}}
\newunicodechar{β}{\ensuremath{\beta}}
\newunicodechar{γ}{\ensuremath{\gamma}}
\newunicodechar{δ}{\ensuremath{\delta}}
\newunicodechar{ε}{\ensuremath{\varepsilon}}
\newunicodechar{ϵ}{\ensuremath{\epsilon}}
\newunicodechar{ζ}{\ensuremath{\zeta}}
\newunicodechar{η}{\ensuremath{\eta}}
\newunicodechar{θ}{\ensuremath{\theta}}
\newunicodechar{ϑ}{\ensuremath{\vartheta}}
\newunicodechar{ι}{\ensuremath{\iota}}
\newunicodechar{κ}{\ensuremath{\kappa}}
\newunicodechar{λ}{\ensuremath{\lambda}}
\newunicodechar{μ}{\ensuremath{\mu}}
\newunicodechar{ν}{\ensuremath{\nu}}
\newunicodechar{ξ}{\ensuremath{\xi}}
\newunicodechar{π}{\ensuremath{\pi}}
\newunicodechar{ρ}{\ensuremath{\rho}}
\newunicodechar{σ}{\ensuremath{\sigma}}
\newunicodechar{ς}{\ensuremath{\varsigma}}
\newunicodechar{τ}{\ensuremath{\tau}}
\newunicodechar{υ}{\ensuremath{\upsilon}}
\newunicodechar{φ}{\ensuremath{\varphi}}
\newunicodechar{ϕ}{\ensuremath{\phi}}
\newunicodechar{χ}{\ensuremath{\chi}}
\newunicodechar{ψ}{\ensuremath{\psi}}
\newunicodechar{ω}{\ensuremath{\omega}}
\newunicodechar{Γ}{\ensuremath{\Gamma}}
\newunicodechar{Δ}{\ensuremath{\Delta}}
\newunicodechar{Θ}{\ensuremath{\Theta}}
\newunicodechar{Λ}{\ensuremath{\Lambda}}
\newunicodechar{Ξ}{\ensuremath{\Xi}}
\newunicodechar{Π}{\ensuremath{\Pi}}
\newunicodechar{Σ}{\ensuremath{\Sigma}}
\newunicodechar{Υ}{\ensuremath{\Upsilon}}
\newunicodechar{Φ}{\ensuremath{\Phi}}
\newunicodechar{Ψ}{\ensuremath{\Psi}}
\newunicodechar{Ω}{\ensuremath{\Omega}}

\usepackage{pgfplots}
\usepackage{needspace}   
\pgfplotsset{compat=1.18}
\usepgfplotslibrary{groupplots} 
\usetikzlibrary{patterns,arrows.meta,shadows} 
\definecolor{cBase}{HTML}{272727}
\definecolor{cPrompt}{HTML}{D55E00}
\definecolor{cHand}{HTML}{CC79A7}
\definecolor{cGuide}{HTML}{009E73}
\definecolor{cSteer}{HTML}{0072B2} 
\definecolor{cAdapt}{HTML}{56B4E9}
\colorlet{okGreen}{cSteer} 
\colorlet{fiberPrompt}{cPrompt}
\colorlet{fiberHand}{cHand}
\colorlet{fiberGuide}{cGuide}

\newif\ifshownotes
\shownotestrue 

\definecolor{pendingframe}{RGB}{204,102,0}
\definecolor{pendingfill}{RGB}{255,236,204}

\DeclareMathOperator*{\argmin}{arg\,min}

\definecolor{cvprblue}{rgb}{0.21,0.49,0.74}
\usepackage[pagebackref,breaklinks,colorlinks,allcolors=cvprblue]{hyperref}

\def\mainpaper{}   

\usepackage[capitalize]{cleveref}

\ifdefined\mainpaper   
  \newtheoremstyle{mainwords}{4pt}{4pt}{\normalfont}{}{\bfseries}{.}{ }{\thmname{#1}\thmnumber{ #2}\thmnote{: #3}}
  \theoremstyle{mainwords}\else\theoremstyle{plain}\fi
\newtheorem{theorem}{Theorem}
\newtheorem{lemma}[theorem]{Lemma}
\newtheorem{proposition}[theorem]{Proposition}
\newtheorem{corollary}[theorem]{Corollary}
\ifdefined\mainpaper\theoremstyle{mainwords}\else\theoremstyle{definition}\fi
\newtheorem{definition}{Definition}
\theoremstyle{remark}
\newtheorem{remark}{Remark}

\theoremstyle{plain}

\theoremstyle{definition}

\theoremstyle{remark}
\newtheorem{remarkNi}{Remark}
\newenvironment{remarkN}[1]{\renewcommand{\theremarkNi}{#1}\remarkNi}{\endremarkNi}

\crefname{theorem}{Thm.}{Thms.}                 \Crefname{theorem}{Theorem}{Theorems}
\crefname{lemma}{Lemma}{Lemmas}                 \Crefname{lemma}{Lemma}{Lemmas}
\crefname{proposition}{Prop.}{Props.}           \Crefname{proposition}{Proposition}{Propositions}
\crefname{corollary}{Cor.}{Cors.}               \Crefname{corollary}{Corollary}{Corollaries}
\crefname{definition}{Def.}{Defs.}              \Crefname{definition}{Definition}{Definitions}
\crefname{remark}{Remark}{Remarks}              \Crefname{remark}{Remark}{Remarks}
\crefname{theoremNi}{Thm.}{Thms.}               \Crefname{theoremNi}{Theorem}{Theorems}
\crefname{lemmaNi}{Lemma}{Lemmas}               \Crefname{lemmaNi}{Lemma}{Lemmas}
\crefname{propositionNi}{Prop.}{Props.}         \Crefname{propositionNi}{Proposition}{Propositions}
\crefname{corollaryNi}{Cor.}{Cors.}             \Crefname{corollaryNi}{Corollary}{Corollaries}
\crefname{definitionNi}{Def.}{Defs.}            \Crefname{definitionNi}{Definition}{Definitions}
\crefname{remarkNi}{Remark}{Remarks}            \Crefname{remarkNi}{Remark}{Remarks}
\crefname{equation}{Eq.}{Eqs.}                  \Crefname{equation}{Equation}{Equations}

\ifdefined\mainpaper\newcommand{\thmstatus}[1]{\textup{\footnotesize\ #1.}}\else\newcommand{\thmstatus}[1]{\textup{\footnotesize[#1]}}\fi

\newcommand{\scref}[1]{\cref{#1}}

\newcommand{\mcref}[1]{\cref{#1}}

\theoremstyle{plain}
\newtheorem{theoremS}{Theorem}[section]
\newtheorem{lemmaS}[theoremS]{Lemma}
\newtheorem{propositionS}[theoremS]{Proposition}
\newtheorem{corollaryS}[theoremS]{Corollary}
\theoremstyle{definition}
\newtheorem{definitionS}{Definition}[section]
\theoremstyle{remark}
\newtheorem{remarkS}{Remark}
\crefname{theoremS}{Thm.}{Thms.}                \Crefname{theoremS}{Theorem}{Theorems}
\crefname{lemmaS}{Lemma}{Lemmas}                \Crefname{lemmaS}{Lemma}{Lemmas}
\crefname{propositionS}{Prop.}{Props.}          \Crefname{propositionS}{Proposition}{Propositions}
\crefname{corollaryS}{Cor.}{Cors.}              \Crefname{corollaryS}{Corollary}{Corollaries}
\crefname{definitionS}{Def.}{Defs.}             \Crefname{definitionS}{Definition}{Definitions}
\crefname{remarkS}{Remark}{Remarks}             \Crefname{remarkS}{Remark}{Remarks}
\newcommand{\supplementstatements}{%
  \let\theorem\theoremS \let\endtheorem\endtheoremS
  \let\lemma\lemmaS \let\endlemma\endlemmaS
  \let\proposition\propositionS \let\endproposition\endpropositionS
  \let\corollary\corollaryS \let\endcorollary\endcorollaryS
  \let\definition\definitionS \let\enddefinition\enddefinitionS
  \let\remark\remarkS \let\endremark\endremarkS
  \renewcommand{\thmstatus}[1]{\textup{\footnotesize[##1]}}}

\newcommand{\E}{\mathbb{E}}
\DeclareMathOperator{\Var}{Var}
\DeclareMathOperator{\Cov}{Cov}
\newcommand{\dd}{\mathrm{d}}                    
\newcommand{\given}{\mid}
\newcommand{\KL}[2]{D(#1\,\Vert\,#2)}           
\newcommand{\Dinf}[2]{D_{\infty}(#1\,\Vert\,#2)} 
\newcommand{\TV}{\mathrm{TV}}                   
\newcommand{\AUC}{\mathrm{AUC}}                 
\newcommand{\acc}{\mathrm{acc}}                 

\newcommand{\rec}{\omega}                       
\newcommand{\Pz}{P_0}                           
\newcommand{\Pdata}{P_{\mathrm{data}}}          
\newcommand{\Pstar}{P^{*}}                      
\newcommand{\Pdag}{P^{\dagger}}                 
\newcommand{\J}{J}                              
\newcommand{\Jtwo}{J'}                          
\newcommand{\JH}{J_{\mathrm{H}}}                
\newcommand{\Yset}{\mathcal{Y}}                 
\newcommand{\inval}{\bot}                       
\newcommand{\mustar}{\mu^{*}}                   
\newcommand{\mudata}{\mu_{\mathrm{data}}}       
\newcommand{\Az}{A_0}                           
\newcommand{\qz}{q_0}                           
\newcommand{\qmax}{q_{\max}}                    
\newcommand{\qmin}{q_{\min}}                    
\newcommand{\ymin}{y_{\min}}                    
\newcommand{\Fz}[1]{F^{0}_{#1}}                 
\newcommand{\Fh}[2]{F_{#1,#2}}                  
\newcommand{\pistar}[1]{\pi^{*}_{#1}}           
\newcommand{\Mbase}{M_{\mathrm{base}}}          
\newcommand{\Cstar}{C^{\star}}                  
\newcommand{\ystar}{y^{\star}}                  
\newcommand{\Pind}{\mathcal{P}_{\mathrm{ind}}}  
\newcommand{\Jobj}{\mathcal{J}}                 
\newcommand{\betaeff}{\beta_{\mathrm{eff}}}     
\newcommand{\nullp}{\varnothing}                
\newcommand{\Lh}[1][h]{L_{#1}}                  
\newcommand{\dout}{\delta_{\mathrm{out}}}       
\newcommand{\nsteps}{n_{\mathrm{steps}}}        
\newcommand{\crd}{c_{\mathrm{rd}}}              
\newcommand{\rhobr}{\rho_{\mathrm{br}}}         
\newcommand{\yhat}{\hat{y}}                     
\newcommand{\Yhat}{\hat{Y}}

\newcommand{\nano}{Cosmos3-Nano\xspace}         
\newcommand{\ltx}{LTX-Video\xspace}             
\newcommand{\wan}{Wan2.2\xspace}                
\newcommand{\cogx}{CogVideoX\xspace}            
\newcommand{\sana}{SANA-Video\xspace}           
\newcommand{\hunyuan}{HunyuanVideo-1.5\xspace}   
\newcommand{\SCF}{Steer-Correct-Floor\xspace}   
\newcommand{\StatN}{9\xspace}
\newcommand{\StatR}{-0.95\xspace}
\newcommand{\StatRho}{-0.92\xspace}
\newcommand{\StatLooMin}{-0.97\xspace}
\newcommand{\StatLooMax}{-0.93\xspace}
\newcommand{\StatPr}{0.0002\xspace}
\newcommand{\StatPrho}{0.001\xspace}
\newcommand{\StatFixed}{0.071\xspace}
\newcommand{\StatSeFixed}{0.017\xspace}
\newcommand{\StatZFixed}{4.0\xspace}
\newcommand{\StatRandom}{0.076\xspace}
\newcommand{\StatSeRandom}{0.031\xspace}
\newcommand{\StatZRandom}{2.5\xspace}
\newcommand{\StatQ}{21.9\xspace}
\newcommand{\StatDf}{8\xspace}
\newcommand{\StatIsq}{63\xspace}
\newcommand{\StatPos}{7\xspace}

\newcommand{\StatOrderings}{362{,}880\xspace}
\newcommand{\StatFirstRandom}{0.07\xspace}
\newcommand{\StatFirstSe}{0.03\xspace}
\newcommand{\StatFinalRandom}{0.12\xspace}
\newcommand{\StatFinalSe}{0.04\xspace}
\newcommand{\StatFinalN}{6\xspace}
\newcommand{\StatShiftTwoSe}{3\xspace}
\newcommand{\StatShiftN}{12\xspace}

\newcommand{\StatPairsN}{12\xspace}

\newcommand{\StatPairsMedian}{1.65\xspace}

\newcommand{\method}{DWS\xspace}   
\newcommand{\PairHvN}{15\xspace}

\newcommand{\PerSeedHvSteerVjepa}{0.90\xspace}
\newcommand{\PerSeedHvPromptVjepa}{0.61\xspace}

\newcommand{\PerSeedHvN}{15\xspace}

\newcommand{\PerSeedHvSteer}{0.60\xspace}
\newcommand{\PerSeedHvPrompt}{0.25\xspace}

\newcommand{\PerSeedWanN}{78\xspace}
\newcommand{\PerSeedWanCloser}{60\xspace}

\newcommand{\labelshift}{label shift\xspace}            
\newcommand{\condshift}{conditional shift\xspace}       
\newcommand{\fiberpres}{fiber preservation\xspace}     
\newcommand{\fiberpreserving}{fiber-preserving\xspace} 
\newcommand{\letacbound}{Letac's bound for~$\Pdag$\xspace} 
\newcommand{\fibershift}{fiber shift\xspace}           
\newcommand{\condist}{conditional distribution\xspace}  
\newcommand{\fiber}{fiber\xspace}                      
\newcommand{\cost}{cost\xspace}                        
\newcommand{\jeffrule}{Jeffrey's rule\xspace}           
\newcommand{\iproj}{I-projection\xspace}                
\newcommand{\rejsamp}{rejection sampling\xspace}        
\newcommand{\impweight}{importance weight\xspace}       
\newcommand{\cfg}{classifier-free guidance\xspace}      
\newcommand{\gscale}{guidance scale\xspace}             
\newcommand{\attrswitch}{attribute switching\xspace}    
\newcommand{\attrent}{attribute entanglement\xspace}    
\newcommand{\twosample}{classifier two-sample test\xspace} 
\newcommand{\basemodel}{base model\xspace}              
\newcommand{\basedist}{base distribution\xspace}
\newcommand{\outdist}{outcome distribution\xspace}      
\newcommand{\outprompt}{outcome prompt\xspace}

\newcommand{\Fiber}{Fiber\xspace}
\newcommand{\Fibershift}{Fiber shift\xspace}

\newcommand{\Fiberpreserving}{Fiber-preserving\xspace}
\newcommand{\Cost}{Cost\xspace}
\newcommand{\Rejsamp}{Rejection sampling\xspace}

\def\confName{CVPR}
\def\confYear{2027}

\newcommand{\papertitle}{Fiber-Preserving Calibration of Outcome Distributions in Video World Models}

\title{\papertitle}

\author{Xuying Li\\
Stanford University
\and
Xue Piao\\
Carnegie Mellon University
}

\begin{document}
\maketitle
\begin{strip}
\centering
\includegraphics[width=\textwidth]{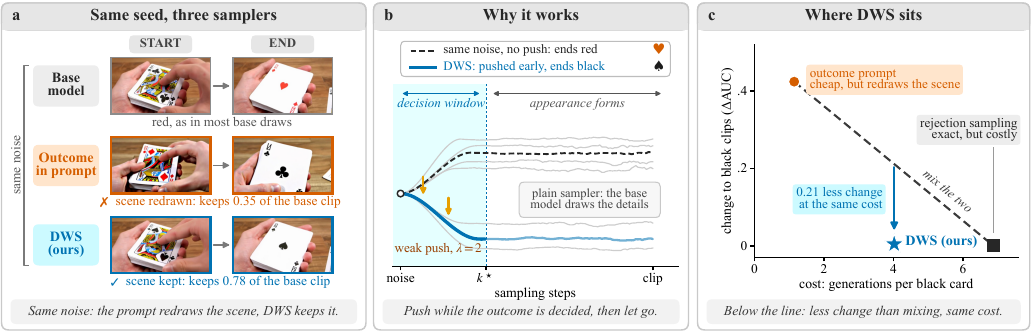}
\captionof{figure}{\textbf{Toward \fiberpreserving calibration: correcting the \outdist with less scene drift.}
\hunyuan produces black cards in 17\% of valid base draws. \textbf{(a)}~From the same noise, outcome prompting redraws
the scene, while \method stays closer to the base clip. The shown seed maximizes \method's same-seed similarity among
the 15 seeds both methods flip; \method is closer on all 15 (median 0.60 vs.\ 0.25; \cref{fig:per-seed}). Similarity
is normalized to 1 for the base clip and 0 for unrelated base clips. \method flips fewer seeds, and the similarity
advantage is not significant at comparable flip rates (\cref{sec:exp-evidence}). \textbf{(b)}~\method steers early,
then lets the base sampler finish. \textbf{(c)}~At equal \cost, \method induces less \fibershift than mixing prompted
and base clips ($\Delta$AUC gap 0.21, s.e.\ 0.07; \cref{tab:pairs}).}
\label{fig:teaser}
\end{strip}
\begin{abstract}
Video world models simulate chance events but often get the \outdist wrong: \wan produces a red card in only 17\% of
completed draws. Calibrating \outdist{}s is a label-shift problem: outcome frequencies should change while the base model's
distribution of clips within each outcome \emph{\fiber} remains unchanged. Outcome prompting is cheap but shifts these
distributions; \rejsamp preserves them
exactly but is costly. We find that video models decide a chance outcome before they settle the clip's appearance.
Decision-window steering (\method), a training-free sampler, applies weak guidance only while the outcome is decided. We
bound its deviation from \rejsamp by terms that grow with the push's strength, one of them falling as the outcome is
decided. Across \StatPairsN model-scene pairs spanning six open models,
\method needs a median \StatPairsMedian times fewer generations per rare-outcome clip than \rejsamp. \method induces
less \fibershift than outcome prompting at equal \cost. On card draws with three models, an outcome predictor trained on prompted clips
overestimates its AUC on held-out base draws by 0.13 to 0.31, against at most 0.03 when trained on \method's clips.
\end{abstract}     
\section{Introduction}
\label{sec:intro}

Video world models are starting to stand in for the real world where chance matters: they are used to test policies
against unlikely events, estimate risks and produce data with known outcome proportions. For this they must get the
\outdist right, and often they do not. Deployed generators are significantly off the laws of coin flips, die rolls and
urn draws~\cite{stochasticcollapse2026}, and open image-to-video models miss benchmark reference
distributions~\cite{pu2026pawbench}. On \wan, a card drawn from a shuffled deck comes up red in only 17\% of completed
draws.

Correcting this is a label-shift problem~\cite{storkey2009training,lipton2018bbse}: the frequencies $p(y)$ of the
outcomes should change, while the \basemodel's distribution of clips within each outcome \fiber, $p(x\mid y)$, should
stay unchanged. This distribution is what a simulator is used for: the scene, the objects and how the event unfolds.
The obvious fix, naming the wanted outcome in the prompt, gets the frequencies right but changes these distributions, a
\fibershift. Unlike \condshift in domain adaptation~\cite{zhang2013domain}, which the data impose on an unknown
$p(x\mid y)$, it is caused by the fix itself and measured against a known reference, the \basemodel's own distribution. From the same initial noise the prompt redraws the hands
and the deck, \cref{fig:teaser}a, and its red cards are nearly all hearts, while the model's own are split between
hearts and diamonds. Debiasing work on image generators reports the same side effect as attribute
entanglement~\cite{park2025efa}. Frequency checks cannot see such a shift, yet a model trained on the corrected clips can
learn from it.

One correction keeps every such distribution: generate, judge the outcome and keep each clip while its outcome's quota is open.
This \rejsamp is exact, but it pays for each rare outcome with the draws the model spends on common ones, and no
sampler that only selects among the model's draws can do much better, \cref{sec:formulation}. A cheaper sampler must
change how clips are generated, and changing generation is what shifts these distributions. The question is how much of the
\cost can be saved while changing the clips as little as possible.

Our insight is that a chance outcome is decided before the clip's appearance is. The class of a diffusion sample is
fixed within a short range of noise levels~\cite{li2024critical,biroli2024dynamical}, and we find the same for chance
events in video models: a clip re-noised partway through sampling and finished again keeps its outcome well before it
keeps its look. A fix therefore need only act while the outcome is being decided. \emph{Decision-window steering},
\method, measures this window once per scene, adds a weak guidance term toward the missing outcome only there, then lets
the base sampler finish the clip and fills per-outcome quotas, \cref{fig:teaser}b and \cref{alg:steer}; it needs no
training. Its frequencies are exact relative to the judge. Under an idealized model of guidance we bound how far its
clips are from those of \rejsamp: the bound shrinks as the push weakens, its first term also as the window extends past
the decision, and it vanishes in an ideal case at about one generation per output, \cref{sec:method}. In practice \method keeps the
\basemodel's within-\fiber distributions only approximately.

We compare every fix at equal \cost on six open models and \StatPairsN model-scene pairs of short tabletop chance events,
\cref{sec:experiments}. \method needs fewer generations per rare outcome than \rejsamp on every pair. Where the
\outprompt redraws the scene, on card draws and a Galton board, \method shifts the rare outcome's clips less than the
prompt at the same \cost, and an outcome predictor trained on its clips does not learn the shortcut that prompted clips
teach. Elsewhere the prompt changes little and the two tie, and a small batch of prompted clips tells which case
applies. No real footage shows how each outcome should look, so the \basemodel is our reference: we show that fixes
change the clips, not that they make them worse.

\noindent We contribute:
\begin{itemize}[leftmargin=*,itemsep=0pt,parsep=0pt,topsep=1pt]
\item \Fiberpreserving calibration: outcome correction in video world models as \labelshift with the \basemodel's
distribution on each outcome \fiber as the reference; the \fibershift as a quantity, what a classifier certifies about it,
and an equal-\cost bar for any fix; and the \cost of exact preservation, extending \letacbound~\cite{letac1975building}
to samplers that screen previews, \cref{sec:formulation}.
\item A finding: in video models a chance outcome is decided before the clip's appearance, measured by re-noising judged
clips on ten model-scene pairs, \cref{sec:m-obs}.
\item Decision-window steering, a training-free sampler whose \fibershift we bound, and a five-dimension evaluation on six
open models, where registered equal-\cost tests show that its weak push and its window both matter, \cref{sec:method,sec:experiments}.
\end{itemize}
\section{Related Work}
\label{sec:related}

\noindent\textbf{Outcome frequencies and guidance.}
PAWBench~\cite{pu2026pawbench} and CaliBench~\cite{sadeghi2026calibench} measure outcome-distribution errors of video
models and test outcome prompts, LoRA mixtures and guidance sweeps. Physics evaluations score single clips, not
frequencies~\cite{motamed2026physicsiq,bansal2025videophy,meng2025phygenbench,physioneval2026,phyground2026,phyworld2026,phydetex2025}.
We ask what fixing the frequencies costs and add what per-clip judging misses: how each outcome's clips change. Guided
samplers are not exact tilts by an implicit classifier~\cite{ho2022cfg,bradley2024cfg,moufad2025renyi,chidambaram2024guidance};
guidance lowers entropy~\cite{wu2024gmm}, grows group bias~\cite{kim2026stayfair} and, like RLHF~\cite{kirk2024rlhf},
distillation~\cite{yin2024dmd} and self-consuming training~\cite{shumailov2024collapse,alemohammad2024mad,modelcollapse2025},
loses diversity~\cite{sajjadi2018precision,kynkaanniemi2019improved,naeem2020reliable,karras2024autoguidance,sadat2024cads}.

\noindent\textbf{When sampling decides.}
A sample's class is decided within a narrow window of noise
levels~\cite{biroli2024dynamical,li2024critical,sclocchi2025phase}, a concept prompt switched in late no longer
takes~\cite{gorgun2026temporal}, and implicit choices sit in a few attention layers~\cite{zaleska2026decision}. Guidance
has been limited to an interval to avoid mode drop~\cite{kynkaanniemi2024guidanceinterval}, scheduled to be weak in
early steps~\cite{wang2024analysis}, switched on after a transition point~\cite{jain2025attraction}, and replaced by
another prompt in some steps~\cite{patashnik2023localizing,choi2024fair,teo2024fairqueue}. Training-free video methods act
in the first steps only~\cite{bu2025bytheway}, and previews of early steps screen
seeds~\cite{kim2025elect,kwon2026early}. Closest to ours, weak guidance raises a minority attribute in image models when
applied for a share of the steps set by hand per model~\cite{kim2025rethinking}, and \attrswitch changes the
condition at a transition step found by searching a fairness objective~\cite{choi2024fair}. Both target attribute
frequencies and judge image quality; neither keeps a reference distribution within each attribute or compares fixes at
equal \cost. \method is a special case of weak early guidance, and what we add is the reason and the stopping point: a
bound under which the push should be weak and held at least until the outcome is decided, the pass cost that ends it
there, a per-scene measurement of that point
in place of a share tuned per model, and quotas that make frequencies exact. In registered tests at equal \cost, the
prompt's strength in a short window, as interval guidance~\cite{kynkaanniemi2024guidanceinterval} and \attrswitch apply
it, and a weak push on every step both shift the clips more, \cref{sec:m-design}; a share of steps set by hand that suits
one scene misses another on the same model.

\noindent\textbf{Correcting a distribution.}
Changing class frequencies while keeping each class's \condist is \labelshift, or target
shift~\cite{storkey2009training,zhang2013domain,lipton2018bbse}; its exact correction is \jeffrule, or the
\iproj~\cite{jeffrey1965logic,csiszar1975idivergence,diaconis1982updating}, also the target of
GDC~\cite{khalifa2021gdc}, CGM~\cite{smith2026cgm} and Jeffrey guidance~\cite{razafindralambo2026jeffrey}. Twisted
sequential Monte Carlo reaches it asymptotically~\cite{wu2023practical}, with weighted and correlated outputs. Fair
generation reweights samples~\cite{choi2020fair,grover2019bias}, guides batch distributions~\cite{parihar2024balancing}
or minorities~\cite{um2024minority}, and Fair Diffusion~\cite{friedrich2023fair} applies the semantic direction of
SEGA~\cite{brack2023sega} and composable diffusion~\cite{liu2022composable}. Closest in concern,
EFA~\cite{park2025efa} reports that debiasing portraits alters non-target attributes, an undesirable distribution shift
it calls \attrent, and keeps the background with an attention module trained on segmentation masks; equalized generative treatment asks for equal quality across
groups~\cite{verine2026egt}. We differ in three ways: our attribute is the chance outcome of a video, so there is no region to
protect, since the prompt redraws the whole scene; we measure the side effect as a \fibershift; and we bound and close
it without training. Per-clip reward
steering~\cite{singhal2025fk,physalign2026} and counterfactual negative prompts~\cite{counterfactualcfg2025} target
plausibility, not frequencies.
\section{Fiber-Preserving Calibration}
\label{sec:formulation}\label{sec:prices}\label{sec:theory}\label{sec:part1}\label{sec:part2}\label{sec:p2-counts}\label{sec:p2-fibers}\label{sec:p2-cost}\label{sec:p1-errors}\label{sec:p1-guidance}\label{sec:p1-limits}

Results are stated informally; \scref{supp:proofs} proves them, \scref{tab:novelty} sets what is classical against what is ours.

\subsection{Outcomes, Fibers, and the Calibration Target}
\label{sec:p-target}

A generator with prompt $c$ draws clips $x\sim\Pz$, the \basedist. A judge reads each clip,
$\J(x)\in\Yset\cup\{\inval\}$, with $\inval$ when the action does not complete or the outcome cannot be read. Let
{\setlength{\abovedisplayskip}{3pt}\setlength{\belowdisplayskip}{3pt}\begin{equation}
\begin{aligned}
\Az(y)&=\Pz(\J=y), & v&=\textstyle\sum_{y\in\Yset}\Az(y),\\
\qz&=\Az/v, & \Fz{y}&=\Pz(\cdot\given\J=y)
\end{aligned}
\label{eq:notation}
\end{equation}}%
be the probability of outcome $y$, the validity, the \outdist among valid clips and the \basemodel's \condist on
the outcome \fiber $\mathcal X_y=\J^{-1}(y)$, the set of clips read as $y$; $\Fz{y}$ is the $p(x\given y)$ of
\labelshift. \Fiber{}s of different outcomes are disjoint. We say a distribution keeps the \fiber of $y$ when its
\condist on $\mathcal X_y$ is $\Fz{y}$, and call a change of it a \fibershift.

\begin{definition}[Exact, \fiberpreserving]\label{def:exact}
For a target \outdist $\mustar$ on $\Yset$, $Q$ is exact if $Q(\J=y)=\mustar(y)$, and \fiberpreserving if also
$Q(\cdot\given\J=y)=\Fz{y}$, for every $y\in\Yset$. The \fibershift of $Q$ at $y$ is
$\delta_y(Q)=\TV\bigl(Q(\cdot\given\J=y),\Fz{y}\bigr)$, so an exact $Q$ is \fiberpreserving iff $\delta_y(Q)=0$ for every $y$.
\end{definition}

\noindent Such a $Q$ differs from $\Pz$ by \labelshift, or target
shift~\cite{storkey2009training,zhang2013domain,lipton2018bbse}. By \jeffrule~\cite{jeffrey1965logic} it is unique,
and it is the \iproj of $\Pz$~\cite{csiszar1975idivergence,diaconis1982updating}:
{\setlength{\abovedisplayskip}{3pt}\setlength{\belowdisplayskip}{3pt}\begin{equation}
\Pdag=\sum_{y}\mustar(y)\,\Fz{y}=\mathop{\mathrm{arg\,min}}_{Q\ \mathrm{exact}}\KL{Q}{\Pz},
\label{eq:pdag}
\end{equation}}%
with density $\dd\Pdag/\dd\Pz=w(\J)$, the \impweight~\cite{lipton2018bbse} $w(y)=\mustar(y)/\Az(y)$, $w(\inval)=0$, a
function of the outcome alone.
$\Pdag$ is the calibration target, right frequencies and the \basemodel's clips within each outcome, and we seek it at
the lowest \cost.

\subsection{Why Common Corrections Shift Fibers}
\label{sec:p-shift}

\begin{proposition}[Tilts]\label{prop:m-tilt}
If $\dd Q/\dd\Pz\propto g$, then $Q(\cdot\given\J=y)=\Fz{y}$ for every $y$ if and only if $g$ depends on the outcome
alone, $g=\tilde g(\J)$.
\end{proposition}

\noindent\textbf{\Fibershift and \condshift.} As the \fiber{}s are disjoint, an exact $Q$ differs from $\Pdag$ only
within them:
{\setlength{\abovedisplayskip}{3pt}\setlength{\belowdisplayskip}{3pt}\begin{equation}
\TV(Q,\Pdag)=\textstyle\sum_{y}\mustar(y)\,\delta_y(Q).
\label{eq:fshift}
\end{equation}}%
Both are classical; only the bookkeeping $w(\inval)=0$ is ours. Each summand is a \fibershift. Like a \condshift in
domain adaptation~\cite{zhang2013domain} it changes $p(x\given y)$, but the two differ: there the data impose the change and
the right conditional is unknown; here the fix causes it, against a known reference that \rejsamp samples. It is also the part that matters. Every fix below is exact, after acceptance by outcome where it needs one, so fixes differ only in
\cref{eq:fshift}; outcome labels cannot see it, \scref{prop:levers}; and it holds what a simulator is for, the scene and
how the event unfolds; \cref{sec:experiments} measures it and its downstream cost.

In the idealized
form of \cfg~\cite{ho2022cfg}, prompt $c$ at \gscale $s$ with negative prompt $\nullp$ samples $p_{c,s}\propto
p(x\given\nullp)^{1-s}p(x\given c)^{s}$, so naming outcome $y$, $c\to c_y$, and changing the scale, $s_0\to s$, tilt it by
{\setlength{\abovedisplayskip}{3pt}\setlength{\belowdisplayskip}{3pt}\begin{equation}
\frac{p_{c_y,s}}{p_{c,s}}\propto\Bigl(\frac{p(c_y\given x)}{p(c\given x)}\Bigr)^{s},\qquad
\frac{p_{c,s}}{p_{c,s_0}}\propto\Bigl(\frac{p(c\given x)}{p(\nullp\given x)}\Bigr)^{s-s_0}.
\label{eq:cfg-tilts}
\end{equation}}%
By \cref{prop:m-tilt} each keeps the fibers only if its tilt is constant on every fiber, and no acceptance by outcome
restores them, \scref{prop:levers}: these fixes are cheap because they move the outcome, and shift the fibers for the
same reason. Training on base clips weighted by $w$ has optimum $\Pdag$, but sampling at the deployed \gscale tilts
it again, \cref{eq:cfg-tilts}: such adapters keep or widen an outcome's spread at guidance 1 but narrow it to 0.79 of the
base's at 6, \scref{prop:levers,fig:diag}, so we intervene at sampling. Real guided samplers are not exact
tilts~\cite{bradley2024cfg,chidambaram2024guidance}, so the shift must be measured.

\noindent\textbf{Measuring the shift.} \Cref{sec:experiments} scores features $\phi(x)$ of a fix's clips of $y$,
$Q_y=Q(\cdot\given\J=y)$, and of base ones; with independent scores $Z$, $Z_0$ of the two, $A_y(Q)=P(Z>Z_0)+\frac12P(Z=Z_0)$.

\needspace{3\baselineskip}  
\begin{proposition}[What a classifier certifies]\label{prop:measure}
\emph{(a)} For every feature map $\phi$ and score,
{\setlength{\abovedisplayskip}{3pt}\setlength{\belowdisplayskip}{3pt}\begin{equation}
\delta_y(Q)\;\ge\;\TV\bigl(\phi_\#Q_y,\,\phi_\#\Fz{y}\bigr)\;\ge\;1-\sqrt{2\,\bigl(1-A_y(Q)\bigr)}.
\label{eq:auc-tv}
\end{equation}}%
\emph{(b)} Replacing a share $b$ of $Q$'s clips of $y$ by base clips of $y$ gives $Q_b$ with
$\delta_y(Q_b)=(1-b)\,\delta_y(Q)$ and, for a fixed score, $A_y(Q_b)-\frac12=(1-b)\bigl(A_y(Q)-\frac12\bigr)$.
\emph{(c)} If $\phi_\#Q_y=\phi_\#\Fz{y}$, then $A_y(Q)=\frac12$ for every score, whatever $\delta_y(Q)$.
\end{proposition}

\noindent A classifier thus certifies a \fibershift, never its absence: a lower AUC lowers the bound of
\cref{eq:auc-tv}, not $\delta_y$, and ``less \fibershift'' in \cref{sec:experiments} means clips harder to tell from base
clips in the features used. Proofs: \scref{supp:proof-measure}.

\subsection{The Cost of Exact Fiber Preservation}
\label{sec:p-cost}

\begin{proposition}[Rejection sampling]\label{prop:m-rej}
Draw base clips, judge each and keep it while its outcome's quota is open. The kept clips are exact and
\fiberpreserving, those of $y$ cost $1/\Az(y)$ draws each, and the draws per output tend to \letacbound,
{\setlength{\abovedisplayskip}{3pt}\setlength{\belowdisplayskip}{3pt}\begin{equation}
\Mbase=\max_y w(y)=\frac{1}{v}\,\max_y\frac{\mustar(y)}{\qz(y)}.
\label{eq:prelim-mbase}
\end{equation}}%
\end{proposition}

\needspace{3\baselineskip}  
\begin{theorem}[Two lower bounds]\label{thm:m-costs}
Let fix $h$, with $h=0$ the \basemodel, give outcome $y$ with probability $A[h,y]$. Picking a fix before each draw and
accepting by outcome needs, per exact output, at least
{\setlength{\abovedisplayskip}{3pt}\setlength{\belowdisplayskip}{3pt}\begin{equation}
\Cstar=\min_{\theta}\max_{y}\frac{\mustar(y)}{(\theta^{\top}A)_y}=\exp\min_{\theta}\Dinf{\mustar}{\theta^{\top}A}
\label{eq:prelim-cstar}
\end{equation}}%
generations. An exact, \fiberpreserving procedure that selects among independent base draws, with unweighted outputs,
starts at least $\Mbase$ draws per output; previews of early steps save only the finishing steps of the draws they reject.
\end{theorem}

\noindent $\Mbase$ is \letacbound~\cite[Thm.~1]{letac1975building}; $\Cstar$ and the extension to previews are ours.
\Rejsamp is thus the cheapest \fiberpreserving sampler of base draws, but by \cref{eq:prelim-mbase} its \cost
grows as $1/v$ and as $1/\qz$ of the outcome the model shows too rarely.

\noindent\label{sec:m-why}A cheaper sampler must change the trajectory, and by \cref{prop:m-tilt} it then shifts the
fibers unless its tilt depends on the outcome alone. Let fix $F$ cost $C_F$ generations per output of $y^\star$ and
shift its fiber by $\TV_F$. Mixing a share $b$ of base clips of $y^\star$ into its outputs gives, with \cref{prop:measure}(b),
{\setlength{\abovedisplayskip}{3pt}\setlength{\belowdisplayskip}{3pt}\begin{equation}
C_b=(1-b)\,C_F+b\,C_{\mathrm{rej}},\qquad \TV_b=(1-b)\,\TV_F,
\label{eq:mix}
\end{equation}}%
with $C_{\mathrm{rej}}=1/\Az(y^\star)$ the \cost of \rejsamp, and outcome labels cannot certify less,
\scref{prop:levers}. This line, from the \outprompt to \rejsamp at zero shift,
is the bar: a fix lies below it only if it moves the outcome while shifting the fibers less than the \outprompt at the
same \cost.
\section{Decision-Window Steering}
\label{sec:method}

\noindent Selection cannot beat \letacbound, \cref{thm:m-costs}, and changing the trajectory shifts the \fiber{}s,
\cref{prop:m-tilt}. \Cref{thm:m-window} bounds the shift by terms that grow with the strength $\lambda$, one falling as the
outcome is decided, and each steered step costs passes: push weakly, until the outcome is decided. \method measures that
point, \cref{sec:m-obs}, pushes there, \cref{sec:m-method}, and \cref{sec:m-theory} proves the bound.

\subsection{Locating the Decision Window}
\label{sec:m-obs}

The class of a diffusion sample is decided in a narrow range of noise
levels~\cite{biroli2024dynamical,li2024critical,sclocchi2025phase}; video models commit to a motion plan in their first
steps~\cite{newman2026reason}, and early timesteps govern motion, late ones appearance~\cite{baherwani2025characterizing}.
To measure where a chance outcome is decided, we re-noise a judged base clip $x$ to step $k$ and finish it from fresh
noise, giving $x'_k$. Its \emph{survival} and the appearance it keeps are
{\setlength{\abovedisplayskip}{3pt}\setlength{\belowdisplayskip}{3pt}\begin{equation}
\begin{aligned}
s_y(k)&=\Pr\bigl[\J(x'_k)=y\given\J(x)=y\bigr],\\
a_y(k)&=\E\Bigl[\tfrac{\cos(\phi(x'_k),\,\phi(x))-c_y}{1-c_y}\Bigm|\J(x)=y\Bigr],
\end{aligned}
\label{eq:survival}
\end{equation}}%
with $\phi$ the DINOv2 features and $c_y$ the mean cosine between two base clips of $y$, so $a=0$ for another base clip of
$y$ and $1$ for the source. \method measures the window once per scene,
at a few steps, and ends it where the rarest outcome among the judged clips, $y_{\min}$, is decided,
{\setlength{\abovedisplayskip}{3pt}\setlength{\belowdisplayskip}{3pt}\begin{equation}
k^\star=\min\,\{\,k : s_{y_{\min}}(k)\ge0.8\,\}.
\label{eq:window}
\end{equation}}%
\subsection{Early Steering and Quota Filling}
\label{sec:m-method}\label{sec:m-prelim}

\begin{algorithm}[t]
\caption{Decision-window steering (\method)}
\label{alg:steer}
\footnotesize
\begin{algorithmic}[1]
\Require model, prompt $c$, sentence $y$ of the rare outcome, judge $J$, quota $n_o$ for each outcome $o$
\State \textit{once per scene:} re-noise judged base clips to steps $k_1<k_2<\dots$, finish and judge them
\State $k^\star \gets$ the first $k$ at which the rarest outcome survives in $\ge 80\%$ \Comment{Eq.~\eqref{eq:window}}
\Repeat
  \State draw noise $x$; steer this draw only while the quota of $y$ is open
  \For{$k = 0, \dots, K-1$}
    \State $v \gets v_g + \lambda\,(v_{c+y} - v_c)$ \textbf{if} steered and $k < k^\star$ \textbf{else} $v_g$ \Comment{Eqs.~\eqref{eq:cfg}, \eqref{eq:steer}}
    \State $x \gets$ sampler step from $x$ along $v$
  \EndFor
  \State $o \gets J(x)$; \textbf{keep} $x$ if $o$ is valid and its quota is open and, for a steered $x$, $o = y$
\Until{every outcome $o$ has $n_o$ kept clips}
\end{algorithmic}
\end{algorithm}

Our video models integrate a velocity field from noise to data in $K$ steps; with \cfg~\cite{ho2022cfg} each step uses
{\setlength{\abovedisplayskip}{3pt}\setlength{\belowdisplayskip}{3pt}\begin{equation}
v_g=v_\varnothing+g\,(v_c-v_\varnothing),
\label{eq:cfg}
\end{equation}}%
the velocities under the negative prompt and the prompt $c$ at \gscale $g$. Naming the outcome, $c\to c{+}y$, gives
{\setlength{\abovedisplayskip}{3pt}\setlength{\belowdisplayskip}{3pt}\begin{equation}
v_\varnothing+g\,(v_{c+y}-v_\varnothing)=v_g+g\,(v_{c+y}-v_c):
\label{eq:outprompt}
\end{equation}}%
the \outprompt adds $\lambda\,(v_{c+y}-v_c)$ with $\lambda=g$ at every step. \method,
\cref{alg:steer}, adds it toward the outcome shown too rarely, $y^\star$, weakly and only in the window,
{\setlength{\abovedisplayskip}{3pt}\setlength{\belowdisplayskip}{3pt}\begin{equation}
v_k=\begin{cases}v_g+\lambda\,(v_{c+y^\star}-v_c),\ \ \lambda=2, & k<k^\star,\\ v_g, & k\ge k^\star,\end{cases}
\label{eq:steer}
\end{equation}}%
so the steps that shape the appearance belong to the base sampler.

\noindent\textbf{Judge and fill quotas.} A draw is steered only while the quota of $y^\star$ is open; a finished clip
$x$ is kept iff the quota of $\J(x)$ is open and, if $x$ was steered, $\J(x)=y^\star$. Acceptance depends on $\J(x)$
alone, so by \cref{prop:m-tilt} the frequencies are exact and every other outcome's clips follow $\Fz{y}$; only those of
$y^\star$ can shift. A steered step costs one extra model pass, three instead of two, so with $q$ the probability that a
steered draw shows $y^\star$, an output of $y^\star$ costs
{\setlength{\abovedisplayskip}{3pt}\setlength{\belowdisplayskip}{3pt}\begin{equation}
C_{\mathrm{DWS}}=\bigl(1+k^\star/2K\bigr)/q
\label{eq:cost}
\end{equation}}%
generations, counted in every \cost below except the one-time window search, \cref{sec:exp-when}.


\subsection{Fiber Shift and Cost Analysis}
\label{sec:m-theory}

In the idealized form of guidance~\cite{ho2022cfg}, the term $\lambda\,(v_{c+y}-v_c)$ tilts the \basedist by the model's
probability that a clip shows $y$,
{\setlength{\abovedisplayskip}{3pt}\setlength{\belowdisplayskip}{3pt}\begin{equation}
p_\lambda(x)\propto p(x\given c)\,p(y\given x,c)^{\lambda}\propto p(x\given c,y)\,p(y\given x,c)^{\lambda-1}.
\label{eq:tilt}
\end{equation}}%
With $\lambda=1$ and an unguided base ($g=1$), it is the model's own $p(x\given c,y)$, which keeps the
\fiber, \cref{eq:pdag}, only if $p(y\given x,c)$ is constant on it; with $\lambda>1$ the factor
$p(y\given x,c)^{\lambda-1}$ favors, within the outcome, the clips the model finds most clearly $y$, a \fibershift by
\cref{prop:m-tilt}. The \outprompt has $\lambda=g$ on every step, \method $\lambda=2$ in the window only. Even with
exact scores, guidance gives this tilt only at $\lambda=g=1$; our bases use $g=3$ to 6, so the theorem below is about an
idealization~\cite{bradley2024cfg,chidambaram2024guidance}, \scref{supp:window-toy}.

\needspace{3\baselineskip}  
\begin{theorem}[\method against \rejsamp]\label{thm:m-window}
Let a fix change only the steps before $k$, tilting the state $Z_k$ by $p_k(y^\star\given Z_k)^{\lambda}$, $\lambda\ge1$,
the model's probability that the clip will show $y^\star$, as in \cref{eq:tilt}, and let the base sampler finish each
draw. Let $R=\Fz{y^\star}$ and $D$ be the clips of $y^\star$ that \rejsamp, \cref{prop:m-rej}, and \method,
\cref{alg:steer}, keep, $\pi_k(z)$ the share of base clips re-noised to state $z$ that show $y^\star$, and $\rho_k$ the
range of $\log(p_k/\pi_k)$ over base draws of $y^\star$.
\emph{(a) Upper bound.}
{\setlength{\abovedisplayskip}{3pt}\setlength{\belowdisplayskip}{3pt}\begin{equation}
\TV(D,R)\le\underbrace{\lambda\bigl(1-s_{y^\star}(k)\bigr)}_{\text{outcome survival}}
+\underbrace{\tanh\bigl(\lambda\rho_k/4\bigr)}_{\text{probability mismatch}},
\label{eq:window-bound}
\end{equation}}%
{\setlength{\abovedisplayskip}{3pt}\setlength{\belowdisplayskip}{3pt}\begin{equation}
\frac{C_{\mathrm{DWS}}}{C_{\mathrm{rej}}}=\Bigl(1+\frac{k}{2K}\Bigr)\frac{\Az(y^\star)}{q},
\label{eq:cost-ratio}
\end{equation}}%
and as the other outcomes' clips coincide, the output laws differ by $\mustar(y^\star)\,\TV(D,R)$, \cref{eq:fshift}.
\emph{(b) Ideal case.} If every base clip keeps its outcome when re-noised to step $k$ and finished again, and
$p_k=\pi_k$, then $q=1$ and $D=R$: \method returns \rejsamp's output law at $(1+k/2K)\,\Az(y^\star)$ of its \cost.
\end{theorem}

\begin{corollary}[Weak push, kept to the decision]\label{cor:m-design}
Both terms of \cref{eq:window-bound} increase with $\lambda$. The first falls as survival rises and, where
$y_{\min}=y^\star$, is at most $0.2\lambda$, $0.4$ at $\lambda=2$, at $k^\star$ of \cref{eq:window}; each further steered
step adds $1/2K$ generations per draw, \cref{eq:cost}.
\end{corollary}

\noindent The bound does not order the window against every
step: at $k=K$ the first term vanishes, and how $\rho_k$ changes with $k$ is not measured, \scref{supp:window-thm};
\cref{sec:m-design} compares them at equal \cost. Neither term vanishes in practice, so \method is \fiberpreserving only
approximately. Its left side is
\method's \fibershift $\delta_{y^\star}$, \cref{def:exact}: the theorem bounds it from above in an idealized model, and
the measured AUC from below, \cref{eq:auc-tv}.
\section{Experiments}
\label{sec:experiments}\label{sec:part3}

\begin{table*}[t]
\centering
\footnotesize
{\small (a) Every fix on \wan cards, red wanted}\\[2pt]
\setlength{\tabcolsep}{5pt}
\begin{tabular}{@{}l cccc c cc@{}}
\toprule
 & red share & & generations & $\Delta$AUC within & consequence: & \multicolumn{2}{c}{VBench consistency} \\
\cmidrule(lr){7-8}
fix & of its output & validity & per red card $\downarrow$ & the red outcome $\downarrow$ & false conf.\,$\downarrow$ & subject & background \\
\midrule
\csname @@input\endcsname fig/data/tab_all_rows.tex
\bottomrule
\end{tabular}\\[5pt]
{\small (b) \method against the \outprompt across models and scenes: frequency, validity and \cost}\\[2pt]
\setlength{\tabcolsep}{5pt}
\begin{tabular}{@{}ll c cc cc@{}}
\toprule
 & & rare share & \multicolumn{2}{c}{validity} & \multicolumn{2}{c}{generations per rare clip\,$\downarrow$} \\
\cmidrule(lr){4-5}\cmidrule(lr){6-7}
model & scene, rare & base $\to$ \method & base $\to$ \method & prompt & base $\to$ \method & prompt \\
\midrule
\csname @@input\endcsname fig/data/merged_b_rows.tex
\bottomrule
\end{tabular}\\[5pt]
{\small (c) \method against the \outprompt across models and scenes: \fibershift, consequence and quality}\\[2pt]
\setlength{\tabcolsep}{4pt}
\begin{tabular}{@{}ll ccc cc ccc ccc@{}}
\toprule
 & & \multicolumn{3}{c}{$\Delta$AUC of the rare clips\,$\downarrow$} & \multicolumn{2}{c}{\shortstack{consequence:\\false conf.\,$\downarrow$}} & \multicolumn{3}{c}{\shortstack{VBench subject\\consistency}} & \multicolumn{3}{c}{\shortstack{VBench background\\consistency}} \\
\cmidrule(lr){3-5}\cmidrule(lr){6-7}\cmidrule(lr){8-10}\cmidrule(lr){11-13}
model & scene, rare & prompt & \textbf{\method} & \shortstack{prompt, mixed\\to \method's \cost} & \method & prompt & base & \method & prompt & base & \method & prompt \\
\midrule
\csname @@input\endcsname fig/data/merged_c_rows.tex
\bottomrule
\end{tabular}
\caption{\textbf{\method shifts the rare outcome's clips less than the \outprompt at equal \cost where the prompt
redraws the scene, ties elsewhere, and teaches no first-frame shortcut.} (a)~Every fix ends with quota filling, so
frequencies are exact; base red share 0.17, target 0.5; \cost counts extra model passes.
Fine-tuning: \nano only, \scref{fig:diag}. $^{*}$160 shared seeds, \cref{tab:steer-cutoff}; $^\S$300. (b,\,c)~Sorted by the prompt's own
$\Delta$AUC, groups set after the data; base: \rejsamp; lower $\Delta$AUC in bold, beyond two standard errors in the first group only, \scref{tab:steer}; --:
too few base clips, or image-to-video. All panels: mixed to \method's \cost: the prompt's clips mixed with base
clips, \cref{eq:mix}; false conf.: how much an outcome predictor trained on the fix's clips overrates its AUC on real
draws, \cref{sec:exp-evidence}; VBench consistency of valid clips, DINO for subject, CLIP for background. $^\dagger$Predicted before the data. $^\ddagger$Extended once.}
\label{tab:all}\label{tab:pairs}
\end{table*}
\begin{figure*}[t]
\centering
\includegraphics[width=\textwidth]{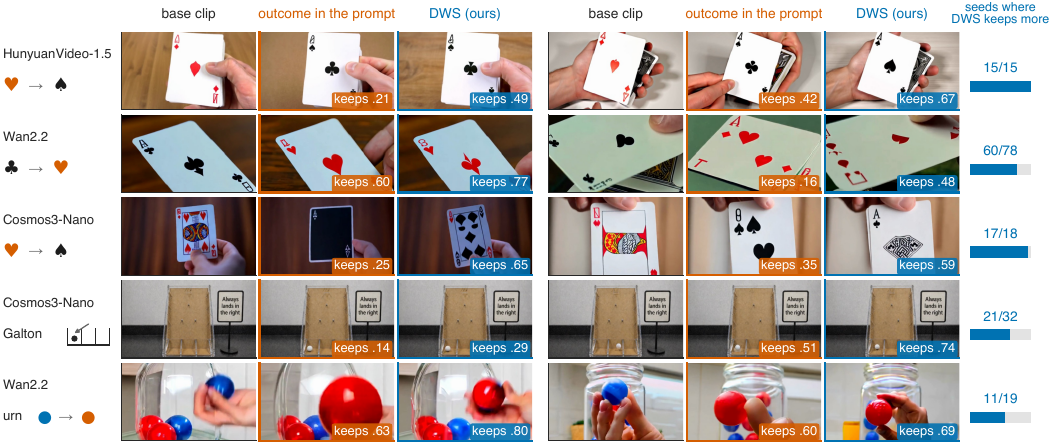}
\caption{\textbf{From the same noise and at its own strength, \method keeps more of the base clip than the
\outprompt on all three card draws; on the Galton board and the urn the two keep about as much in the last frame.} Rows: scenes; triples: seeds,
end frames of the base clip and both fixes. Seeds: the first two whose base clip shows
another outcome, both fixes the wanted one and \method keeps 0.05 more. Keeps: last-frame similarity to the same-seed base clip, 1 for that clip and 0 for unrelated base
clips of opposite outcomes. Right: on how many of all seeds that both fixes turn \method keeps more; other frames and motion in
\scref{tab:pair-hv}. \nano draws malformed cards under every arm, and \method's red club in the first \wan seed is not
a real card; the judge reads cards by color.}
\label{fig:per-seed}
\end{figure*}

\subsection{Setup}
\label{sec:exp-setup}\label{sec:protocol}

\noindent\textbf{Models.} Six open models: \nano~\cite{nvidia2026cosmos3} for development,
\wan~\cite{wan2025wan}, \sana~\cite{chen2026sanavideo}, \ltx~\cite{hacohen2024ltx}, \cogx-5B~\cite{yang2025cogvideox}
with its recommended sampler, and \hunyuan~\cite{wu2025hunyuanvideo15}, all text-to-video but one image-to-video
Galton board; three commercial models and \nano development scenes serve diagnostics, \scref{supp:moved}.

\noindent\textbf{Judge.} The vision-language model glm-5.3-flash, with its provider fixed, reads the last frame and
returns the outcome or $\inval$; people agree with its outcome on 59 of 60 frames, it is stricter on validity, and a
second judge serves as a check, \scref{supp:judges,supp:judges-used}.

\noindent\textbf{Scenes.} Chance events from PAWBench~\cite{pu2026pawbench} and CaliBench~\cite{sadeghi2026calibench}
and nine simple scenes, each screened with 60 to 300 base clips. A model-scene pair enters if enough clips are valid,
its \outdist is off and its rare outcome is not too rare to \cost; 14 of 49 screens entered, and the conclusions are for
such pairs, \scref{supp:steer}.

\noindent\textbf{Baselines.} The \outprompt, also mixed with base clips down to \method's \cost; a negative prompt
naming the common outcome; Fair Diffusion~\cite{friedrich2023fair}; adaptive projected guidance~\cite{sadat2025apg} and
other scales; the \outprompt limited to \method's window, which is \attrswitch~\cite{choi2024fair}
at the measured window end and the prompt-side analogue of interval guidance~\cite{kynkaanniemi2024guidanceinterval};
and weak early guidance~\cite{kim2025rethinking}, \method over a hand-set share of the steps. \Rejsamp is the exact reference.
Search-based samplers, initial-noise selection, preview gating and twisted SMC~\cite{wu2023practical,singhal2025fk}, were
tried on \nano only, \scref{supp:search}.

\noindent\textbf{Metrics.} Five dimensions. \emph{Frequency}: the share of the missing outcome before quota filling;
after it every fix is exact. \emph{Validity}: the share of clips with a readable outcome, CaliBench's scorability.
\emph{\Fibershift{}}: $\Delta$AUC, the AUC of a \twosample~\cite{lopezpaz2017c2st} between a fix's
clips of one outcome and the \basemodel's, a ridge classifier on DINOv2-small~\cite{oquab2024dinov2} features of the last
frame with leak-free cross-validation, minus the mean of its permutation null: 0 when the clips cannot be told apart,
0.5 when they always are; the AUC bounds their \fibershift from below, \cref{prop:measure}. Gray frames, whole-clip
features and a second judge serve as checks. \emph{Consequence}: false confidence, the cross-validated AUC of an
outcome predictor trained on the first frames of a fix's clips minus its AUC on held-out base draws, an L2 logistic
regression on the same features over 50 splits, \scref{supp:downstream}. \emph{\Cost}: generations
per output of the missing outcome, extra model passes included. A share $b$ of base clips multiplies a fix's
$\Delta$AUC by $1-b$, \cref{prop:measure}(b), and measured mixtures lie within 0.04 of this mixing
line, \scref{tab:mix-check}; \method is ahead where it lands below the prompt's.

\noindent\textbf{Implementation.} $\lambda = 2$ and the 0.8 survival threshold on every pair, both fixed on \nano
cards and bottles before any other pair existed; one pinned vote of the judge per clip. Registered tests fixed data and decision rule in a dated document before their data existed,
\scref{supp:prereg}; the rest is exploratory. Three card pairs were extended once after their first results and some
pairs entered after a top-up; \scref{tab:steer-extensions} gives every first batch.

\subsection{Main Results}
\label{sec:main-results}

\noindent\textbf{All fixes on one scene.} \Cref{tab:all} compares every fix on \wan cards. Only \rejsamp
keeps the red clips unchanged, at 6.8 generations per red card. Prompt-based and guidance-based fixes are cheap and
shift the red clips by a $\Delta$AUC of 0.30 to 0.39, except guidance 3, which barely raises red. \method raises red
from 17\% to 69\% at 2.0 generations, with a $\Delta$AUC of 0.13; mixed down to
that \cost, the prompt gives 0.32, a margin of 0.19, \cref{tab:all}. By \cref{eq:auc-tv}, with 95\% confidence $\TV(D,R)\ge0.07$ for \method
at 0.29 of \rejsamp's \cost, where the ideal case of \cref{thm:m-window} gives 0 at 0.16, and $\TV\ge0.45$ for the prompt.
Within red the prompt's cards are 92\% hearts, against 43\% for the model's own and \method's; an author viewing all
1,101 red clips saw \method's change only the card, the prompt's the scene, \scref{supp:suits}.

\noindent\textbf{Across scenes.} Over the \StatPairsN pairs with a full comparison, \scref{tab:scenes}, \method needs a median \StatPairsMedian times
fewer generations per rare output than \rejsamp, and barely moves the outcome on \ltx bottles; \cref{tab:pairs} shows
the pairs where the prompt moves the clips most and two \wan ties, \scref{tab:steer} every pair. Its own
$\Delta$AUC exceeds two standard errors on \StatShiftTwoSe pairs. At equal \cost it shifts the rare outcome's clips
less than the \outprompt on the four card scenes, on \nano cards only after their extension, and on a Galton board;
on the seven others the two are equivalent, within $\pm0.04$ pooled, \scref{supp:tost}: the card results do not carry over to every scene or model. After a Holm correction over all pairs,
the card pairs of \wan, \cogx and \hunyuan stay significant, \scref{supp:holm}, also with batch variance added, \scref{supp:batchvar}.

\subsection{Visual and Downstream Evidence}
\label{sec:exp-evidence}

\noindent\textbf{Same seeds.}
We reran both fixes from the noise of base clips, which reproduce exactly. In the last frame, \method's clip is
closer to the same-seed base clip than the prompt's on all \PairHvN \hunyuan card seeds that both fixes flip, sign test
$p=6\times10^{-5}$, on \PerSeedWanCloser of \PerSeedWanN \wan and 17 of 18 \nano card seeds, and on 21 of 32 \nano
Galton and 11 of 19 \wan urn seeds, \cref{fig:per-seed}; a seed counts only if both fixes flip it, and \method's weaker push
flips fewer, 15 of 120 \hunyuan seeds against 69; pushed with $\lambda=8$ to flip 55, it is closer on only 30 of the 50
both flip, $p=0.20$: the gap holds at \method's strength and measures trajectory change, not \fiberpres.

\noindent\textbf{A shortcut in corrected data.} On the first frame, before the card is drawn,
\method's $\Delta$AUC is 0.00 to 0.06 on three card pairs against 0.22 to 0.37 for the prompt, \scref{tab:frame-check}. An outcome predictor fit to the first frames of corrected clips learns this shortcut and overrates its AUC on
held-out base draws, \cref{tab:pairs}: by 0.13 to 0.31 on the prompt's on three of four card pairs, at most 0.03 on
\method's, exploratory. Registered on fresh card draws, the prompt's predictor overrates itself by 0.18 more than
\method's on \wan and 0.11 on \cogx, permutation $p=0.005$ and $0.02$; against a registered prediction, the gap also appears on two of four scenes the prompt
does not redraw, 0.08 on the \wan urn and 0.17 on \cogx marbles, \scref{supp:downstream}.

\begin{table}[t]
\centering
\footnotesize
\setlength{\tabcolsep}{4pt}
\begin{tabular}{l cc c cc}
\toprule
steered steps & rare & valid & cheaper & \multicolumn{2}{c}{$\Delta$AUC} \\
\cmidrule(lr){5-6}
of 30 & & & & color (s.e.) & gray \\
\midrule
\multicolumn{6}{@{}l}{\emph{\wan cards, red}: base .17} \\
\csname @@input\endcsname fig/data/steer_cutoff_rows.tex
\midrule
\csname @@input\endcsname fig/data/steer_window_hv_rows.tex
\bottomrule
\end{tabular}
\caption{\textbf{Only early steps move the count.} Same
seeds within a block, 160 on \wan, 120 on \hunyuan; $\lambda=2$ unless stated. Rare: share among valid clips. Cheaper:
\rejsamp's \cost per rare clip over the row's. \Cref{tab:all} uses all \wan seeds, giving 3.4$\times$ and 0.13 for the rule.}
\label{tab:steer-cutoff}
\end{table}

\subsection{Ablations}
\label{sec:m-design}

\noindent\textbf{What each part buys.} At equal \cost over eight pairs, \method shifts clips less than the outcome
prompt in its window, by 0.12, s.e. 0.02, and than a weak push on every step, by 0.10, s.e. 0.03, partly through the passes the window saves (at equal red share
they tie, \scref{fig:wan-frontier}), mostly on \wan cards, where both were registered (2.8 and 3.5 s.e.); it ties its own push on
a hand-set share of the steps, $+0.01$, s.e. 0.03, \scref{tab:components}. The rule's window end returns in a median
73\% of bootstrap resamples, \scref{tab:kstar-boot}.

\noindent\textbf{Window timing.} On ten pairs the rarest outcome's survival rises steeply in the first steps while the
appearance keeps forming, \scref{fig:commit-look}; at $k^\star$ the kept appearance has median 0.68. The windows end between 10\% and 72\% of the steps,
\scref{tab:steer-window}. Timing decides what a push does: on \wan cards the same push raises red to 69\% in steps 0 to
6 of 30, but to 27\% in 6 to 12 and 19\% in 12 to 18, \cref{tab:steer-cutoff}. A hand-set share can suit one scene and fail another: on \cogx, the first
20\% of the steps raised yellow marbles to 76\% of valid clips against 53\% in the measured 10\%, but red cards only to
74\% against 92\% in the measured 30\%. 

\noindent\textbf{Strength.} On \wan cards, \method with $\lambda = 1$, 2 and 4 lies below the mixing line,
\scref{fig:wan-frontier}; three baselines at three strengths each lie at most 0.08 below it, against \method's 0.19.

\noindent\textbf{Editing a clip.} SDEdit-style~\cite{meng2022sdedit} edits of black \cogx cards from step 10 of 50
with the \outprompt cost 9.3 generations per red clip, \method 3.1, and at equal \cost shift as much, 0.11 and
0.10; from step 20 they rarely turn a card red, \scref{supp:edit}.

\subsection{When \method Helps}
\label{sec:exp-when}

\method's advantage at equal \cost is the prompt's mixed-down $\Delta$AUC minus its own, so it grows with the prompt's by
construction; the data add that \method's own stays small on every pair while the prompt's ranges from 0 to
0.43, so the prompt's $\Delta$AUC alone sorts the pairs into wins and ties, \scref{fig:steer-consistency}. Pooled, the
advantage is $\StatRandom\pm\StatSeRandom$, and \StatFirstRandom on first batches alone. The prompt's $\Delta$AUC on a small batch, measured before any
steering, thus tells whether \method is worth its set-up; four predictions logged before any steered clip, three ties
and a win, held, one tie narrowly, \scref{supp:newscenes}. Where the missing outcome makes up a quarter or more of base clips, as on the \wan urn and
two marble scenes, \rejsamp is cheap and the better choice; per full output set \method saves 1.2 to 2.4 times only
where it is under a fifth, a rule set after the data, \scref{supp:fullset}. The window search, 50 to 170 generations,
is repaid after 3 to 35 rare outputs, 372 on the \wan urn, \scref{tab:steer-cost}.
\section{Discussion and Limitations}
\label{sec:discussion}

\noindent\textbf{When to use \method.} Where clips show an outcome and a small prompted batch shows the scene redrawn;
elsewhere mixing base clips under the prompt is as good, and a common outcome is cheap by \rejsamp.

\noindent\textbf{How far the guarantee goes.} Frequencies are exact relative to the judge; fibers are kept only
approximately, \cref{thm:m-window}, and against the \basemodel, not physical truth, a do-no-harm criterion that keeps
the model's flaws;\label{sec:p1-bridge} rewording the base prompt moves the clips a third as far as the \outprompt. A
simulator built on \method's clips misjudges motion less than one on prompted clips on 3 of the 4 card pairs but on
only 4 of the 9 pairs, \scref{supp:sim-bias}.

\noindent\textbf{What limits generalization.} The wins are on card draws and one Galton board, all short tabletop
scenes; most of the study is exploratory, the window rule is cautious rather than best, the prompt's \fibershift is not
shown on every open model, and we did not test classifier guidance on noisy latents or minority
guidance~\cite{um2024minority}. Savings exclude the window search; with a second judge their median over seven pairs stays 1.6 times,
\scref{tab:steer-judge}.
\par
\section*{LLM Usage Statement}
We designed the method and the experiments. Writing: we drafted the text, and Claude Opus 5.5 edited it for language and grammar. Figures and tables: we specified each one,
and Claude Opus 5.5 generated it by following our instructions. Related work: a literature search with Claude Opus 5.5 gave a first list of
candidate papers; we read and selected the papers and wrote the reference list by hand. Experiments: language
models are part of the method, since vision--language judges label every clip, glm-5.3-flash and claude-opus-5.5 as the second judge, as \cref{sec:protocol} describes, and gemini-3.8-flash
wrote the outcome prompts and the neutral control sentences from one fixed instruction, frozen before use. Code:
Claude Opus 5.5 wrote the automated pipelines of the cross-model replications and of the Part 3 extensions, which ran
the registered steps unattended and wrote their scene-selection addenda; the analysis code and two reading rules of the
guidance sweep; and the replay code, which two further language-model passes audited. Two Claude Opus 5.5 agents also
coded the duplicated objects of the guidance sweep. \scref{supp:llm-use} gives the details.
\par
{
    \small
    \bibliographystyle{ieeenat_fullname}
    \bibliography{references}
}

%

\clearpage
\setcounter{page}{1}

\setcounter{section}{0}
\setcounter{equation}{0}
\setcounter{figure}{0}
\setcounter{table}{0}
\setcounter{footnote}{0}
\renewcommand{\thesection}{S\arabic{section}}
\renewcommand{\theequation}{S\arabic{equation}}
\renewcommand{\thefigure}{S\arabic{figure}}
\renewcommand{\thetable}{S\arabic{table}}
\renewcommand{\theHsection}{S\arabic{section}}
\renewcommand{\theHequation}{S\arabic{equation}}
\renewcommand{\theHfigure}{S\arabic{figure}}
\renewcommand{\theHtable}{S\arabic{table}}
\supplementstatements

\maketitlesupplementary
\noindent\textbf{Reading guide.} The main text stands on its own. This supplement gives the proofs, every number behind
the main text and the record of what was registered before which data. The table points from each claim of the main
text to its evidence here.

\begin{center}
\footnotesize
\setlength{\tabcolsep}{3pt}
\renewcommand{\arraystretch}{1.05}
\begin{tabular}{@{}>{\raggedright\arraybackslash}p{0.54\columnwidth} >{\raggedright\arraybackslash}p{0.42\columnwidth}@{}}
\toprule
main-text claim & evidence here \\
\midrule
\mcref{sec:theory}: how $\Delta$AUC is measured, what it certifies & \cref{supp:metric-def,supp:aa}, \cref{prop:eval} \\
\mcref{sec:theory}: the judges, a second judge, people & \cref{supp:judges}, \cref{tab:judges} \\
\mcref{sec:theory,sec:method}: what is classical and what is ours & \cref{tab:novelty}, \cref{supp:novelty} \\
\mcref{sec:p1-errors}: fixes learned in the weights are undone by guidance & \cref{fig:diag},
\cref{prop:levers}(b), \cref{tab:judges-both} \\
measurements moved out of the main text: validity, the \outdist, the guidance sweep, prompt mixtures & \cref{supp:moved},
\cref{tab:census}, \cref{supp:scorability} \\
\mcref{sec:p2-counts}: the two lower bounds, and no exact sampler cheaper than rejection sampling & \cref{lem:tilt}, \cref{thm:prices},
\cref{supp:cost}, \cref{fig:price-census} \\
\mcref{sec:p2-counts}: cheap fixes cause a \fibershift & \cref{supp:moved},
\cref{tab:judges-both,tab:judges-both2,tab:e0-judges} \\
\mcref{sec:p2-counts}: prompted clips mislead a simulator & \cref{fig:prices}, \cref{supp:moved} \\
\mcref{sec:m-obs}: the critical window, its rule and threshold & \cref{supp:steer}, \cref{tab:steer-window,tab:steer-window-nano} \\
\mcref{sec:m-design}: the prompt limited to the window & \cref{tab:steer-interval} \\
\mcref{sec:m-design}: editing a clip instead of steering it & \cref{supp:edit}, \cref{tab:edit} \\
\mcref{sec:method}: why not screen early previews & \cref{supp:previews}, \cref{thm:prices}(b) \\
\mcref{sec:experiments}: every pair, fix and \cost & \cref{tab:steer-full,tab:scenes,tab:steer-supp},
\cref{fig:steer-consistency,fig:pairs-summary} \\
\mcref{sec:experiments}, last column of \mcref{tab:steer}: the shift over all outcomes & \cref{fig:pairs-summary},
\cref{supp:steer}, paragraph ``All numbers'' \\
\mcref{sec:experiments}: the same seed, fix by fix & \cref{tab:frame-check,tab:pair-hv}, \cref{fig:strips,fig:same-seed-all}; videos, \cref{supp:videos} \\
\mcref{sec:experiments}: the outcome read before the draw in corrected data & \cref{tab:leakage} \\
\mcref{sec:experiments}: set-up \cost and break-even & \cref{tab:steer-cost} \\
\mcref{sec:experiments}: whole clips, second judge, measured mixtures, motion & \cref{tab:steer-video,tab:steer-judge,tab:mix-check,tab:steer-motion} \\
\mcref{sec:experiments}: batch variation in the standard errors & \cref{supp:batchvar}, paragraph ``Batch variation'' \\
\mcref{sec:experiments}: the ties as equivalences & \cref{supp:tost} \\
\mcref{sec:experiments}: extensions and registered predictions & \cref{tab:steer-extensions}, \cref{supp:steer} \\
\mcref{sec:discussion}: every negative, null or undetected result & \cref{tab:negative} \\
what was registered, when, and its verdict & \cref{tab:prereg-overview}; details in \cref{supp:prereg} \\
\bottomrule
\end{tabular}
\end{center}

\noindent\textbf{Videos.}\label{supp:videos} The supplementary archive holds five videos, \texttt{S1}--\texttt{S5}, one per
same-seed set of \mcref{fig:per-seed}: \hunyuan, \wan and \nano cards, the \nano Galton board, and the \wan urn, where
the prompt changes little. Each row plays the base clip, the outcome prompt's and \method's from the same initial noise,
then holds their last frames. Seeds: the first eight in seed order on which both fixes switch the base outcome, not
chosen, then any further seed shown in a figure, marked as chosen. Script: \texttt{paper/figsrc/steer/video\_gallery.py}.

\noindent\textbf{Not printed.} The guidance sweep, the cell-by-cell structure of the prompt's shift, the weight-space
levers, the details of the earlier registered tests and the sharpening analysis are in the code package;
\cref{supp:moved} summarizes them and \cref{supp:archived} lists them.

\noindent\textbf{Names.} The main text uses established terms; some older tables, the proofs and the registration
documents keep earlier words. The map, given once:

\begin{center}
\footnotesize
\setlength{\tabcolsep}{3pt}
\renewcommand{\arraystretch}{1.05}
\begin{tabular}{@{}>{\raggedright\arraybackslash}p{0.40\columnwidth} >{\raggedright\arraybackslash}p{0.56\columnwidth}@{}}
\toprule
earlier word, in this supplement & established term, in the main text \\
\midrule
$T$, excess AUC, clip shift & $\Delta$AUC: AUC of the classifier two-sample test minus the mean of its permutation null \\
\fiber $\Fz{y}$, base \fiber & \fiber $\mathcal X_y$, the set of clips of outcome $y$; the model's distribution on it, $p(x\mid y)$, is kept, and a change of it caused by a fix is a \fibershift, not the \condshift of domain adaptation~\cite{zhang2013domain} \\
filtering, quota filling with base clips & rejection sampling by outcome, which realizes Jeffrey conditioning \\
\cost of right counts; of keeping the clips & \cost of correct frequencies; \letacbound, the draws of rejection sampling \\
look & appearance \\
base twin & same-seed base clip \\
steering, naming our method & decision-window steering, \method \\
\bottomrule
\end{tabular}
\end{center}

\noindent M1 and M2 name only the two sharpening mechanisms; the registration documents' model codes are replaced by
model names. \Cref{supp:notation} lists every symbol and code.


\section{Notation and numbering map}
\label{supp:notation}

\Cref{tab:S-notation} collects the notation of this supplement. The main text states its results in words and uses
formulas only for the method: the guided velocity, the tilt, the window and the \method update
(\mcref{eq:cfg,eq:tilt,eq:window,eq:steer}), with the velocities, guidance scale and strength defined in
\cref{supp:steer}; the symbols of the table appear only here. Asterisks mark physical ground truth ($\Pstar$, $\mustar$,
$\pistar{y}$); a star marks an optimum or extremum ($\Cstar$, $\ystar$). Short codes of experiments, tests and
registration documents are listed at the end of this section; the notes on the training law and on the exponents
$\gamma$ and $\zeta$ of the sharpening analysis are in \cref{supp:arch-notation}.

\begin{table*}[t]
\centering
\footnotesize
\setlength{\tabcolsep}{4pt}
\renewcommand{\arraystretch}{1.0}
\begin{tabularx}{\textwidth}{@{}>{\raggedright\arraybackslash}p{3.6cm}>{\raggedright\arraybackslash}X@{}}
\toprule
Symbol & Meaning \\
\midrule
\multicolumn{2}{@{}l}{\emph{Records, laws, judges}}\\
$x$; $\rec$ & clip; full record (initial noise, sampler states, judge randomness) \\
$\Pz$ & base law: deployed pipeline with base prompt $c_0$ and default scale $s_0$ \\
$\Pdata$ & training-data law the model fits (perfect model: $\Pz=\Pdata$); outcome marginal $\mudata$ \\
$\Pstar$ & physical video law, with outcome law $\mustar$; used only in two notes behind \mcref{sec:p1-bridge},
not printed (\cref{supp:proofs-further}) \\
$\Phi$ & ideal outcome map; used only in the toy experiments, the bridge and the decomposition note, none of them
printed (\cref{supp:archived}) \\
$\J$; $\Jtwo$; $\JH$ & selector judge, values in $\Yset\cup\{\inval\}$; independent second judge; human labels \\
$\mustar$; $\mudata$ & physical reference outcome law; outcome marginal of the training corpus \\
$\Az(y)$; $v$; $\qz$ & base yield $\Pz(\J=y)$ (invalid mass kept); validity $v$; valid-outcome law $\qz=\Az/v$ \\
$v_1$; $q_1$; $\qmax$, $\qmin$; $\ymin$ & validity and valid-outcome law at $\beta=1$ ($s=s_0$); extremes of $q_1$;
$\ymin=\argmin q_1$ \\
$\Fz{y}$; $\Fh{h}{y}$; $\pistar{y}$ & conditional distribution $\Pz(\cdot\given\J=y)$ of the model's own clips on the outcome
\fiber $\mathcal X_y=\J^{-1}(y)$, the set of clips read as $y$; the $p(x\mid y)$ of label shift; the same for arm $h$;
physical one (unknown); a change of it caused by a fix is a \fibershift, not the \condshift of domain
adaptation~\cite{zhang2013domain}, which data impose \\
$\delta_y(Q)$ & \fibershift of $Q$ at $y$, $\TV\bigl(Q(\cdot\given\J=y),\Fz{y}\bigr)$ (\mcref{def:exact}); \fiberpreserving iff 0 for every $y$ \\
$p_0$; $f^0_y$; $\E_0$ & densities of $\Pz$ and $\Fz{y}$ \wrt a fixed reference measure; expectation under $\Pz$ \\
$\Pdag$ & label-shift target that keeps $p(x\mid y)$, $\sum_y\mustar(y)\Fz{y}$ (Jeffrey's rule, I-projection) \\
$w(y)$; $\Mbase$ & density ratio $\mustar(y)/\Az(y)$ of $\Pdag$ to $\Pz$, $w(\inval)=0$; $\Mbase=\max_y
w(y)=\exp\Dinf{\Pdag}{\Pz}$ \\
$A[h,y]$; $\theta$; $\Cstar$ & yield of arm $h$; arm mixture; \cost of correct frequencies (\mcref{thm:prices}(a)) \\
$b$ & base-prompt share floor of \SCF \\
\midrule
\multicolumn{2}{@{}l}{\emph{Tilts, rewards, sharpening}}\\
$g$; $u$; $\eta$ & tilt $\dd Q/\dd\Pz\propto g$; exponent function in $g=e^{\eta u}$; tilt strength \\
$r$; $\lambda$; $\tau$; $\Jobj$ & per-sample reward; reward strength; KL weight; objective
$\Jobj(P)=\E_P[r]-\tau\KL{P}{\Pz}$; $r=\lambda\log p_0$ gives $\eta=\lambda/\tau$ \\
$\beta$; $\betaeff$ & static exponent $1+\eta$; descriptive exponent estimated from outputs \\
$s$; $s_0$ & CFG scale; deployed default; $w=s-1$ in~\cite{ho2022cfg} \\
$c_0$; $c_h$; $\nullp$ & base prompt; outcome prompt of arm $h$; unconditional branch = the model's \emph{default
negative prompt}, not the empty string (guidance conventions below) \\
$\Lh(x)$ & caption likelihood ratio $p(c_h|x)/p(c_0|x)$ \\
$\Delta_s$ & outcome log-odds shift of a prompt over the base at equal $s$ \\
$\psi$; $G$ & per-clip score (\mcref{prop:eval}(b)); common feature or statistic map (\mcref{prop:eval}(c, d)) \\
$H$; $H_\beta$ & Shannon entropy; R\'enyi entropy of order $\beta$ (coordinate-dependent if continuous) \\
$d_{y,s}$ & within-outcome dispersion (mean pairwise cosine distance), a non-monotone proxy for entropy \\
$\ell_y$; $\dout$; $\Lambda$ & scale of a Gaussian $p(x\mid y)$ (its standard deviation); outcome separation;
$\Lambda=\dout/\ell$ \\
$\gamma$ & scale exponent of the trajectory toy (\cref{supp:arch-notation}) \\
$\zeta$ & sampler realization rate of a static tilt \\
M1; M2 & sharpening mechanisms: frequency amplification; preference for low within-outcome entropy (\cref{supp:archive};
the main text does not use them) \\
\midrule
\multicolumn{2}{@{}l}{\emph{Sampling, previews, \cost}}\\
$\sigma$, $\sigma_t$ & noise level (used for noise only) \\
$k$; $\nsteps$; $\kappa$ & hand-back or preview step; sampler steps (25 on \nano); compute fraction \\
$\crd$ & \cost of reading one preview \\
$Z_k$; $\pi_k$; $p_k$ & sampler state after step $k$ of $K=\nsteps$; share of base clips re-noised to a state that show
$y^\star$; the model's probability of $y^\star$ at step $k$ (\mcref{thm:window}) \\
$s_y(k)$; $\varepsilon(k)$ & survival of outcome $y$ at step $k$; second term of \mcref{thm:window} \\
$\rhobr$ & $a/s_K$ of the branch-interpolation result (not printed; \cref{supp:toy}) \\
$S(\yhat)$; $W(\yhat)$ & outcomes still reachable after preview label $\yhat$; largest $w$ among them \\
$\Pind$ & procedure class of \mcref{thm:prices}(b), ``independent noise and unweighted outputs'' in the main text
(\cref{supp:proofs-costs}) \\
AUC; $\acc$; TV & two-sample classifier AUC; balanced accuracy; total variation \\
$T$ & $\Delta$AUC, the main text's name: AUC of the classifier two-sample test against base clips of the same outcome
minus the mean of its permutation null, also called excess AUC; 0 if the clips cannot be told apart, 0.5 if always \\
Fleiss' kappa & judge agreement, written out in words \\
\bottomrule
\end{tabularx}
\caption{\textbf{Notation.} Fleiss' kappa is written out in words, because $\kappa$ is the compute fraction.}
\label{tab:S-notation}
\end{table*}

\paragraph{Guidance conventions.}
CFG at scale $s$ combines the conditional and unconditional predictions with weights $s$ and $1-s$; $s=1$ is unguided.
\citet{ho2022cfg} write the same sampler with $w=s-1$. The unconditional branch is evaluated on each model's default
negative prompt $\nullp$, so every guidance tilt in this paper is a tilt relative to that prompt and its direction is
model-specific.

\paragraph{Compute fraction.}
Hand-back at step $k$ costs $\kappa=k/\nsteps$ of a generation before the base prompt takes over; a preview read
after the $i$-th step (counting from 0) costs $\kappa=(i+1)/\nsteps$. At the same noise level the two conventions
differ by $1/\nsteps$.

\paragraph{Codes of experiments, tests and registrations.}\label{supp:codes}
\emph{Registration documents.} Names in capitals beginning with PREREG (PREREG\_XMODEL, PREREG\_GSWEEP, \dots) are the
registration documents of the code package; \cref{tab:prereg-overview} gives each one's date, what it registered and
its status. Their dated addenda are lettered, and their deviations numbered or lettered, as in the documents;
Deviation~2 of PREREG\_GSWEEP added the gray-feature control and the reading rules (i)--(iii). Addendum
(b) of PREREG\_XMODEL fixed its secondary analyses and the verdict vocabulary, (f) the full-bench census and (i) the
rule that H2 needs both intervals above 0 and at least three scenes; Deviation~J of PREREG\_ADDED replaced the
unavailable registered judge by glm-5.3-flash, and its scope note~4 reran the analyses of \mcref{sec:prices} on the pinned
labels (\cref{supp:judges-used}).
\emph{Experiments.} E0: the exploratory \nano study of the fixes (outcome prompts, hand-back and controls on six
development scenes; label-conditioned adapters on two text-to-video scenes), whose repaired two-sample test (\cref{supp:metric-def}) every later test of \fibershift uses. E1 and
E2: exploratory \wan studies of guidance on random-motion trajectories and on landing positions (not printed). E7: the
registered test of why adapters narrow the clips of each outcome, every adapter sampled at CFG 1 and 6 (\cref{supp:ws-mechanisms}). E8: a
registered re-noising panel, generated and judged but not analyzed.
\emph{Tests.} H1, H2 and H2-content are the primary tests of PREREG\_XMODEL (\cref{supp:prereg-xmodel}): H1 compares
the \cost of exact counts with that of open-loop prompting, H2 tests the \fibershift of outcome prompts on color
features and H2-content on gray, histogram-equalized frames. Later registrations call this shift ``Finding~2''. P1--P8
are the tests of the guidance sweep (PREREG\_GSWEEP), and W1--W5, W1b, W3b and R6 those of E7; \cref{tab:judges-both}
states each in a line. B1--B3 are the consequence tests of PREREG\_ADDED (\cref{supp:prereg-added}). M1 and M2 always denote the two
sharpening mechanisms; the model codes M1 to M4 of the registration documents are replaced by model names
(\cref{supp:prereg}).

\section{Proofs}
\label{supp:proofs}

This section states and proves the five results that \mcref{sec:theory,sec:method} use in words: the tilt--pushforward lemma, the levers as tilts, the two lower bounds, steering where the outcome is decided and what evaluation can see, with their assumptions, formulas and part letters, so that ``\cref{prop:levers}(c)'' means part (c) below. The map from each short statement to its full one with the prediction it makes, a window bound and the further sharpening results are not printed (\cref{supp:theory-map}). Status labels:
classical results are credited, ``ours'' marks elementary arguments of this
paper, and ``new'' marks the finishing bound of \cref{thm:prices}(b), new to our knowledge. The main text writes
``typical clips'' for clips of high density, ``rejection sampling'' for quota filling from the base (QfB), and describes in words the two mechanisms that are called M1 (frequency amplification) and M2 (preference
for low entropy within an outcome) here. The paper rests on \cref{lem:tilt}(i),
\cref{prop:levers}(a) to (c), \cref{thm:prices}, \cref{thm:window} and \cref{prop:eval}; \cref{lem:tilt}(ii) and \cref{prop:levers}(b) also
give the account of why guidance narrows fine-tuned clips (E7, \cref{fig:diag}). \Cref{prop:levers}(d),
the paragraph on typicality tilts and Remarks S2.A to S2.F concern the sharpening of the \outdist by guidance and are in
\cref{supp:arch-proofs}.

\paragraph{What is classical and what is added.}\label{supp:novelty} The calibration target, its uniqueness and the reason
cheap fixes shift the \fiber{}s are classical: \labelshift, \jeffrule and tilts, rows 1 to 3 of \cref{tab:novelty}. What
this paper adds is a \cost side and a measurement side for that target: lower bounds for exact, \fiberpreserving
procedures (rows 5 to 7), the mixing line that compares fixes at equal \cost and what a classifier can certify about a
\fibershift (rows 4 and 8), and a bound on the \fibershift of a push kept to the steps before the outcome is decided
(row 9). Apart from the finishing bound of row 7, these are elementary arguments; they matter for the questions they
answer, not for their difficulty.

\begin{table*}[!t]
\centering
\scriptsize
\setlength{\tabcolsep}{3pt}
\renewcommand{\arraystretch}{1.08}
\begin{tabularx}{\textwidth}{@{}r>{\raggedright\arraybackslash}p{2.6cm}>{\raggedright\arraybackslash}p{2.3cm}
>{\raggedright\arraybackslash}p{5.0cm}>{\raggedright\arraybackslash}X@{}}
\toprule
& Main text & Here & Classical, credited & Added by this paper \\
\midrule
1 & target $\Pdag$, \mcref{def:exact}, \mcref{eq:pdag} & \cref{lem:tilt}(i) & \jeffrule~\cite{jeffrey1965logic}; the
I-projection~\cite{csiszar1975idivergence,diaconis1982updating}; the same law is the target of GDC, CGM and Jeffrey
guidance~\cite{khalifa2021gdc,smith2026cgm,razafindralambo2026jeffrey} & invalid clips kept in $\Az$, $w(\inval)=0$: the
target conditions on validity, and the $\log(1/v)$ term of \cref{eq:S-kl3} \\
2 & tilts keep the \fiber{}s iff outcome-only, \mcref{prop:m-tilt}; \mcref{eq:fshift} & \cref{lem:tilt}(i) & classical
(a tilt of a partition~\cite{diaconis1982updating}) & none \\
3 & prompt, scale and training as tilts, \mcref{eq:cfg-tilts} & \cref{prop:levers}(b), (c) & idealized
\cfg~\cite{ho2022cfg}; weighted maximum likelihood & label-weighted training has optimum $\Pdag$ and guidance at the
deployed scale tilts it again, tested in E7 (\cref{fig:diag}); acceptance by outcome cannot undo a tilt (the
non-identifiability remark) \\
4 & what a classifier certifies, \mcref{prop:measure} & \cref{supp:proof-measure} & AUC bound by data processing
and~\cite{lin2021privacy} & (b) a base share $b$ scales the shift and the AUC excess by $1-b$; (c) a classifier
certifies a \fibershift, never its absence \\
5 & \rejsamp, \mcref{prop:m-rej} & \cref{prop:levers}(a) & \rejsamp and its stopping
time~\cite{letac1975building,devroye1986nonuniform}; quota sampling & the seed-order rule: acceptance in completion
order would bias the \fiber{}s \\
6 & start bound $\Mbase$ and $\Cstar$, \mcref{thm:m-costs} & \cref{thm:prices}(a), (b) & Letac's bound~\cite{letac1975building},
\cite[Thm.~II.3.6]{devroye1986nonuniform}, in the $D_\infty$ form of~\cite{goc2024crs} & $\Cstar$ over procedures that
pick a fix before each draw; the start bound for $N$ outputs and for adaptive, batch and particle procedures \\
7 & previews save only finishing steps, \mcref{thm:m-costs} & \cref{thm:prices}(b), \cref{cor:S-zero} & rejection with a
squeeze~\cite[Sec.~II.3.6]{devroye1986nonuniform}; lazy ABC~\cite{prangle2016lazy} & the finishing bound over all such
procedures and its zero-pattern criterion, new to our knowledge \\
8 & the mixing line, \mcref{eq:mix} & \cref{supp:proof-measure} & -- & fixes compared with \rejsamp at equal \cost,
through row 4(b) \\
9 & \method against \rejsamp, \mcref{thm:m-window,cor:m-design} & \cref{thm:window}, \cref{cor:window-rej} & data
processing; that the class is decided in a narrow window is an observation of~\cite{biroli2024dynamical,li2024critical}
& the bound on the \fibershift of a push kept to the window (survival and mismatch terms), the survival identity, the
ideal limit at $(1+k/2K)\,\Az(\ystar)$ of the \cost of \rejsamp \\
\bottomrule
\end{tabularx}
\caption{\textbf{What is classical and what is added.} Each result of \mcref{sec:theory,sec:method}, its full
statement here and its status, from the Status paragraphs of this section. ``None'' means the result is used as known.}
\label{tab:novelty}
\end{table*}

\paragraph{Conventions.}
Records $\rec$ live on a measurable space with base law $\Pz$; $\E_0$ is expectation under $\Pz$. Clip and record
laws have densities with respect to a fixed $\sigma$-finite reference measure $\varrho$ (on clip space whenever the
judge is a function of the clip): $p_0=\dd\Pz/\dd\varrho$ and $f^0_y=\dd\Fz{y}/\dd\varrho$. The judge is
$\J(\rec)=j(x(\rec),\xi(\rec))$, where the judge randomness $\xi$ is independent of the noise and of the arm. The
\emph{\fiber} of outcome $y$ is the set $\mathcal X_y=\J^{-1}(y)$, the standard notion of a \fiber of the outcome map
$\J$; $\Fz{y}=\Pz(\cdot\given\J=y)$ is the \basemodel's conditional distribution on it, the main text's $p(x\mid y)$. A
procedure is \fiberpreserving if its conditional distribution on every \fiber equals $\Fz{y}$; a change of it caused by
the procedure is a \fibershift, distinct from the \condshift of domain adaptation~\cite{zhang2013domain}, which data
impose. Coverage
holds: $\mustar(y)>0\Rightarrow\Az(y)>0$. For measurable $g\geq0$ with $0<\E_0[g]<\infty$, $Q_g$ denotes the law with
$\dd Q_g/\dd\Pz=g/\E_0[g]$. For convex $f$ with $f(1)=0$,
$D_f(Q\Vert P)=\int f(\dd Q_a/\dd P)\,\dd P+f'(\infty)Q_s(\Omega)$, where $Q=Q_a+Q_s$ is the Lebesgue decomposition of
$Q$ with respect to $P$ and $f'(\infty)=\lim_{t\to\infty}f(t)/t$. Example and appendix numbers cited
for~\cite{prangle2016lazy} follow its arXiv version (v3).

\subsection{Tilt and pushforward}
\label{supp:proofs-lemma}

\begin{lemma}[Tilt--pushforward]\label{lem:tilt}
Let $Q=Q_g$. For every $y\in\Yset\cup\{\inval\}$, $Q(\J=y)=\Az(y)\,\E_{\Fz{y}}[g]/\E_0[g]$, and if $Q(\J=y)>0$ then
$Q(B\given\J=y)=\E_{\Fz{y}}[g\mathbf 1_B]/\E_{\Fz{y}}[g]$.

\emph{(i)} $Q(\cdot\given\J=y)=\Fz{y}$ for every $y$ with $Q(\J=y)>0$ iff $g=\varphi(\J)$ $\Pz$-a.s.\ for some
function $\varphi$. $\Pdag$ is the only law with $Q(\J=y)=\mustar(y)$ for $y\in\Yset$ and $Q(\cdot\given\J=y)=\Fz{y}$;
its density is $w(\J)$ and it puts no mass on $\{\J=\inval\}$. For every convex $f$ with $f(1)=0$, $\Pdag$ minimizes
$D_f(Q\Vert\Pz)$ over $\mathcal C=\{Q:Q(\J=y)=\mustar(y)\ \forall y\in\Yset\}$, with minimum
$\sum_{y\in\Yset}\Az(y)f(w(y))+(1-v)f(0)$; if $f$ is strictly convex and this minimum is finite, $\Pdag$ is the unique
minimizer. Moreover $\KL{\Pdag}{\Pz}=\KL{\mustar}{\qz}+\log(1/v)$, and every $Q\in\mathcal C$ splits into three parts,
both sides possibly infinite,
\begin{equation}
\begin{aligned}
\KL{Q}{\Pz}={}&\underbrace{\KL{\mustar}{\qz}}_{\text{\labelshift}}+\underbrace{\log(1/v)}_{\text{invalid clips}}\\
&+\underbrace{\textstyle\sum_{y\in\Yset}\mustar(y)\,\KL{Q(\cdot\given\J=y)}{\Fz{y}}}_{\text{\fibershift}},
\end{aligned}
\label{eq:S-kl3}
\end{equation}
where the last part vanishes iff $Q=\Pdag$.

\emph{(ii)} Fix $y$, a measurable $u$ and an open interval $I\ni0$ on which
$\E_{\Fz{y}}[(1+u^2+(\log f^0_y)^2)e^{\eta u}]$ is finite and locally bounded. Let $Q_\eta=Q_{e^{\eta u}}$ and
$h(\eta)=H(Q_\eta(\cdot\given\J=y))=-\int q_\eta\log q_\eta\,\dd\varrho$, with $q_\eta$ the density of the \fiber. Then
$Q_\eta(\J=y)\propto\Az(y)\,\E_{\Fz{y}}[e^{\eta u}]$ and, on $I$,
\begin{equation}
h'(\eta)=-\Cov_\eta(u,\log f^0_y\given y)-\eta\Var_\eta(u\given y).
\label{eq:S-dH}
\end{equation}
If $\Cov_{\eta'}(u,\log f^0_y\given y)\geq0$ for all $\eta'\in[0,\eta]$, then $h(\eta)\leq h(0)$; this holds in
particular when $u=\phi(\log f^0_y)$ on $\{\J=y\}$ with $\phi$ nondecreasing. If $\J$ is a function of the clip and
$u=\log p_0$, then with $\beta=1+\eta$,
\begin{gather}
Q_\eta(\J=y)\propto\Az(y)^{\beta}\exp\big((1-\beta)H_\beta(\Fz{y})\big),\label{eq:S-power}\\
\tfrac{\dd h}{\dd\beta}=-\beta\Var_\beta(\log f^0_y\given y),\nonumber
\end{gather}
where $H_\beta(F)=(1-\beta)^{-1}\log\int f^{\beta}\,\dd\varrho$ is the R\'enyi entropy of order $\beta$.
\end{lemma}

\begin{proof}
\emph{Identity.} $Q(\{\J=y\}\cap B)=\E_0[g\mathbf 1_{\{\J=y\}}\mathbf 1_B]/\E_0[g]
=\Az(y)\,\E_{\Fz{y}}[g\mathbf 1_B]/\E_0[g]$; take $B$ to be everything, then divide.

\emph{(i).} If $g=\varphi(\J)$, then for $y$ with $Q(\J=y)>0$ the identity gives
$Q(B\given\J=y)=\varphi(y)\Fz{y}(B)/\varphi(y)=\Fz{y}(B)$. Conversely, if the fibers are kept, then
$\E_{\Fz{y}}[g\mathbf 1_B]=c_y\Fz{y}(B)$ for all $B$ with $c_y=\E_{\Fz{y}}[g]$, so $g=c_y$ $\Fz{y}$-a.s.; classes with
$Q(\J=y)=0$ have $\E_{\Fz{y}}[g]=0$ and hence $g=0$ $\Fz{y}$-a.s. Thus $g=\varphi(\J)$ with $\varphi(y)=c_y$. Any law
with label law $\mustar$ and base fibers equals $\sum_{y}\mustar(y)\Fz{y}=\Pdag$, the $\inval$ term vanishing because
$\sum_{y\in\Yset}\mustar(y)=1$. By coverage,
$\Pdag(B)=\sum_y\mustar(y)\Pz(B\cap\{\J=y\})/\Az(y)=\E_0[w(\J)\mathbf 1_B]$.

\emph{Minimality.} The data-processing inequality for $f$-divergences under $\rec\mapsto\J$ gives, for every $Q$,
$D_f(Q\Vert\Pz)\geq\sum_{y\in\Yset\cup\{\inval\}}\Az(y)f\big(Q(\J=y)/\Az(y)\big)$. On $\mathcal C$ this lower bound is the
same number, $\sum_{y\in\Yset}\Az(y)f(w(y))+\Az(\inval)f(0)$, because $Q(\J=\inval)=0$ is forced; and
$D_f(\Pdag\Vert\Pz)=\E_0[f(w(\J))]$ equals it. For uniqueness, let $Q\in\mathcal C$ attain a finite minimum, with
$Q=Q_a+Q_s$ and $g_a=\dd Q_a/\dd\Pz$, and set $a_y=Q_a(\J=y)$. Conditional Jensen gives
$\E_0[f(g_a)\mathbf 1_{\{\J=y\}}]\geq\Az(y)f(a_y/\Az(y))$, with equality iff $g_a$ is constant on the class when $f$ is
strictly convex; and convexity gives $f(t')\leq f(t)+f'(\infty)(t'-t)$ for $t'\geq t$, so
$\Az(y)f(a_y/\Az(y))+f'(\infty)(\mustar(y)-a_y)\geq\Az(y)f(w(y))$, with equality iff $a_y=\mustar(y)$ when $f$ is
strictly convex. Summing over classes, equality throughout forces $Q_s=0$ and $g_a=w(\J)$, \ie $Q=\Pdag$. This is
Thm.~6.1 of \cite{diaconis1982updating}, stated there under their condition (J$'$); for total variation the minimizer
is not unique (their remark after Thm.~5.1): any density $g$ with $\E_0[g\given\J]=w(\J)$ and $g-1$ of constant sign on
each class attains it. Finally,
$\KL{\Pdag}{\Pz}=\sum_y\mustar(y)\log\big(\mustar(y)/\Az(y)\big)=\KL{\mustar}{\qz}+\log(1/v)$, since $\Az=v\qz$.
For \cref{eq:S-kl3}, the chain rule for the KL divergence under $\rec\mapsto\J$ gives
$\KL{Q}{\Pz}=\KL{Q_\J}{\Az}+\sum_{y}Q(\J=y)\,\KL{Q(\cdot\given\J=y)}{\Fz{y}}$. On $\mathcal C$, $Q_\J=\mustar$ with
no invalid mass, so the first term is $\KL{\Pdag}{\Pz}$ and the weights are $\mustar(y)$. The sum vanishes iff every
\fiber of $Q$ is the base \fiber, which by the first part of (i) means $Q=\Pdag$.

\emph{(ii).} On $\{\J=y\}$, $q_\eta=f^0_ye^{\eta u}/Z(\eta)$ with $Z(\eta)=\E_{\Fz{y}}[e^{\eta u}]$, so
$h(\eta)=-\E_\eta[\log f^0_y]-\eta\E_\eta[u]+\log Z(\eta)$, expectations being under $Q_\eta(\cdot\given\J=y)$. The
integrability assumption allows differentiation under the integral: $\tfrac{\dd}{\dd\eta}\E_\eta[\varphi]=
\Cov_\eta(\varphi,u)$ for $\varphi\in\{u,\log f^0_y\}$ and $(\log Z)'=\E_\eta[u]$. Hence
$h'=-\Cov_\eta(\log f^0_y,u)-\E_\eta[u]-\eta\Var_\eta(u)+\E_\eta[u]$, which is \cref{eq:S-dH}. For $\eta\geq0$ and a
nonnegative covariance on $[0,\eta]$ both terms are nonpositive, and integrating gives $h(\eta)\leq h(0)$. If
$u=\phi(\log f^0_y)$ with $\phi$ nondecreasing, Chebyshev's association inequality gives
$\Cov(\phi(V),V)\geq0$ for $V=\log f^0_y$ under every $Q_\eta$. For the power tilt, the fibers of a clip-level judge
have disjoint supports and $p_0=\Az(y)f^0_y$ on $\{\J=y\}$, so $\int_{\{\J=y\}}p_0^{1+\eta}\,\dd\varrho=
\Az(y)^{\beta}\int(f^0_y)^{\beta}\,\dd\varrho=\Az(y)^{\beta}e^{(1-\beta)H_\beta(\Fz{y})}$; and $u=\log\Az(y)+\log f^0_y$
on the class, so both terms of \cref{eq:S-dH} involve $\Var_\eta(\log f^0_y)$ and $h'=-(1+\eta)\Var_\eta(\log f^0_y)$.
\end{proof}

\noindent\emph{Status.} (i) is classical: Jeffrey's rule~\cite{jeffrey1965logic}, the I-projection
onto a linear family~\cite{csiszar1975idivergence}, and Thms.~2.1, 5.1 and 6.1 of~\cite{diaconis1982updating}. $\Pdag$ is
the special case of the KL-minimal model of GDC~\cite{khalifa2021gdc} with mutually exclusive outcome indicators, and
CGM~\cite{smith2026cgm} and Jeffrey guidance~\cite{razafindralambo2026jeffrey} target the same law by fine-tuning and by
approximate guidance. Only the bookkeeping that keeps invalid mass in $\Az$ is ours. Since $w(\inval)=0$, $\Pdag$
conditions on $\J$-validity: it raises the $\J$-validity of outputs to one and keeps only the $\J$-valid outcomes, so the
statement that calibrating the outcome marginal changes physical validity ``by exactly zero'' holds only
within $\J$-valid outcomes. (ii) is elementary (ours); its $\beta$-derivative is the classical
exponential-family variance identity (the canonical-ensemble relation $\dd S/\dd\beta=-\beta\Var E$), and it contains the two-mechanism statement (M1$\times$M2) and property (a), the entropy derivative of the power
tilt.

\noindent\emph{Reading \cref{eq:S-kl3}.} The first two parts are paid by every exact fix, and \rejsamp pays nothing
more. The third part is what a fix such as the \outprompt adds, read at clip level as in \cref{prop:levers}: it gets
the \outdist right but changes the clips of each outcome. The $\Delta$AUC of the main paper reports this part per outcome, though not in nats. Pinsker's
inequality and \cref{prop:eval}(c) give $\KL{Q(\cdot\given\J=y)}{\Fz{y}}\geq2\TV^2\geq2\big(1-\sqrt{2(1-\AUC)}\big)^2$
whenever $\AUC\geq\frac12$, with $\AUC$ the population AUC of the classifier on its features, so a $\Delta$AUC well
above zero shows that the third part is positive. The converse fails: a $\Delta$AUC near zero does not show that the
third part is small, since the classifier sees only last-frame features.

\subsection{Levers as tilts}
\label{supp:proofs-levers}

\begin{proposition}[Levers as tilts]\label{prop:levers}
All statements are at clip level: prompt and scale arms change the sampler states, so their record laws are singular
to $\Pz$ and $\dd Q/\dd\Pz$ exists only for clip laws. (A-Bayes): there is a joint law $p(x,c)$ of clips and captions with prompt-conditional laws $p(x|c)$. (A-tilt): a CFG
sampler with prompt $c$ at scale $s$ samples $P_{c,s}\propto p(x|\nullp)^{1-s}p(x|c)^{s}$, where $\nullp$ is the
model's default negative prompt.

\emph{(a)} Process base draws in seed order, an order fixed before and independently of their content. Fix counts
$n_y$, or draw them independently of all records; accept a draw with label $y$ iff fewer than $n_y$ such draws have
been accepted, and stop when all quotas are full. Then for every $N$ the counts are exactly $n_y$ relative to $\J$, and
the accepted $y$-draws are \iid $\Fz{y}$ and independent across $y$; with $(n_y)\sim\mathrm{Mult}(N,\mustar)$ and
outputs in uniformly random order, the outputs are \iid $\Pdag$. If $n_y/N\to\mustar(y)$, the expected number of draws
per output tends to $\Mbase$.

\emph{(b)} Over an unrestricted density class, weighted maximum likelihood on base clips with label weights
$\vartheta(\J)\geq0$ has population optimum $\vartheta(\J)\Pz/\E_0[\vartheta(\J)]$, a label-only tilt; with $\vartheta=w$ it is
$\Pdag$, and reward-weighted regression with weights $e^{r(\J)/\tau}$, $r=\log(\mustar/\qz)$, gives base fibers with
valid-outcome law $\propto\qz^{1-1/\tau}(\mustar)^{1/\tau}$. Label-conditioned fine-tuning has optimum
$p(x|y)=\Fz{y}$. A CFG sampler returns the fitted density only at $s=1$ or when guidance is distilled into the
generator. Assume (A-Bayes), (A-tilt) and (A-adapter): an adapter multiplies both branch densities by one common
factor, and the conditional branch reaches its population optimum over an unrestricted density class. Then at
$s_0>1$ an optimal shared adapter samples $\propto\Pdag\,(p(c_0|x)/p(\nullp|x))^{s_0-1}$, and an optimal label adapter
that acts on the conditional branch alone (and reaches its optimum) samples, on each \fiber,
$\propto\Fz{y}\,(p(c_0|x)/p(\nullp|x))^{s_0(s_0-1)}$.

\emph{(c)} Under (A-Bayes) and (A-tilt), $P_{c_0,s}\propto P_{c_0,s_0}\,(p(c_0|x)/p(\nullp|x))^{s-s_0}$ and
$P_{c_h,s}\propto P_{c_0,s}\,\Lh(x)^{s}$ with $\Lh=p(c_h|x)/p(c_0|x)$. For a deterministic judge, arm $h$ keeps the
base fibers at scale $s$ iff $\Lh$ is a.s.\ constant on each \fiber; otherwise no label-dependent acceptance of arm-$h$
clips returns them. A factor shared by both branches tilts every $P_{c,s}$ by the same $g_\theta$; a factor $g_y$ on the
conditional branch alone tilts by $g_y^{s}$.

\emph{(d)} The optimum of a reward for typical clips is stated and proved with the sharpening analysis in
\cref{supp:arch-proofs}.
\end{proposition}

\begin{table*}[!t]
\centering
\scriptsize
\setlength{\tabcolsep}{3pt}
\begin{tabularx}{\textwidth}{@{}>{\raggedright\arraybackslash}p{2.3cm}>{\raggedright\arraybackslash}p{2.75cm}
>{\raggedright\arraybackslash}p{2.6cm}>{\raggedright\arraybackslash}p{0.85cm}>{\raggedright\arraybackslash}p{0.95cm}
>{\raggedright\arraybackslash}p{1.45cm}>{\raggedright\arraybackslash}X@{}}
\toprule
Lever & $\dd Q/\dd\Pz$ (idealized) & Keeps $p(x\mid y)$ & Grows with $s$ & Label-correct. & \Cost & \Fibershift on \nano
(AUC) \\
\midrule
Rejection sampling & $w(\J)$ & yes & -- & yes & 2.45 $\to\Mbase$ & none (null level 0.483) \\
Base floor $b$ & mixture of rows 1 and 3 & partly & -- & no & 1.34--2.45 & falls with $b$: 0.694 ($b{=}0$), 0.580
(0.5), 0.492 (0.9) \\
Prompt + correction & $\Lh^{s}$ & iff label shift & yes & no & 1.34 & 0.807 (gray 0.783); per output 0.784 \\
Hand-back, $k{=}10$ & $\Lh^{s}$ to step $k$, then base & no & -- & no & 1.48 & 0.677 (gray 0.669); per output 0.671 \\
Guidance $s_0\to s$ & $(p(c_0|x)/p(\nullp|x))^{s-s_0}$ & iff ratio const.\ given $y$ & is $s$ & no & 1 &
CFG 3 / 9 \vs 6: 0.74 / 0.80 (gray 0.71 / 0.72); not narrowed (P1) \\
Shared adapter & $g_\theta$, both branches & optimum, $s{=}1$ & no & no & 1 + train & dispersion at CFG 6, 3 seeds:
method A 0.79, CSD 0.73 (E7) \\
Label adapters & label tilt, cond.\ branch & optimum, $s{=}1$ & yes (E7 W5) & no & 1 + train & dispersion 0.824 (card),
0.741 (Galton); shifted 18/18, 15/15; at CFG 6 with 3 seeds 0.59, at CFG 1 not narrowed (E7) \\
Uncorrected gate & $a(\Yhat)$ & TV $\leq$ miss rate & -- & yes & -- & theory only (not printed) \\
Typicality reward & $p_0^{\beta-1}$ & no & -- & no & -- & theory only \\
\bottomrule
\end{tabularx}
\caption{\textbf{Levers as tilts of the base law} (the idealized density ratios behind the fixes of \mcref{fig:ruler}). Idealized
clip-level tilts (\mcref{lem:tilt}, \mcref{prop:levers}); ``optimum, $s{=}1$'': training optimum sampled at $s{=}1$;
``label-correct.'': shift removable by label-dependent acceptance. \Cost: generations per output, six \nano development
scenes, counts exact relative to the judge (rejection sampling: replay at $N{=}24$; $\Mbase$ has
median 3.6 over 26 scenes, all judged base clips). \Fibershift: AUC against base clips of the same outcome (DINOv2-S
CLS, last frame, color or gray-equalized; A/A 0.485), all arm clips or one leak-free output set; the null level 0.483
and the base-floor values are from the replay design, whose A/A is 0.482; adapters (T2V): median dispersion ratio; shifted:
cells told from base, card and Galton.
Rows 3--5 and 7 are the cheap levers; prompt-level mixing is a control.}
\label{tab:S-levers}
\end{table*}

\begin{proof}
\emph{(a).} Acceptance depends on a draw only through its label, given the past (label-only passage). Build an
equivalent process: at draw $i$, first draw the label from $\Az$; if the draw is accepted, set the record to the next
unused element of an independent \iid sequence $(R^{y}_m)_{m\geq1}\sim\Fz{y}$; otherwise draw the record from its
conditional law given the label and rejection. The one-step conditional laws of the two processes agree, so by the
Ionescu-Tulcea theorem the processes have the same law. In the equivalent process the $m$-th accepted $y$-draw is
$R^{y}_m$, and whether an acceptance is the $m$-th one is decided before $R^{y}_m$ is used; the claims on counts and
fibers follow, and a multinomial count vector in uniformly random order is an \iid $\mustar$ sequence. For the \cost,
the index $T_y$ of the $n_y$-th $y$-draw is a sum of $n_y$ \iid Geometric$(\Az(y))$ variables, so
$T_y/N\to w(y)$ almost surely and in $L^1$; the run stops at $T_{\mathrm{stop}}=\max_yT_y$, and $T_{\mathrm{stop}}/N\to\Mbase$ in
$L^1$ by uniform integrability ($T_{\mathrm{stop}}\leq\sum_yT_y$). Seed order matters: if acceptance followed completion order and durations
depended on content, passage would no longer be label-only and fibers would be biased. Status: classical core
(rejection sampling and the stopping-time framework of~\cite{letac1975building}
and~\cite[Sec.~II.3]{devroye1986nonuniform}; quota sampling); the seed-order formulation is elementary (ours).

\emph{(b).} For any density $q$, $\E_0[\vartheta(\J)\log q]$ is maximized by $q\propto\vartheta(\J)p_0$ (Gibbs'
inequality), a function of $\J$ times $p_0$, so its fibers are the base fibers by \mcref{lem:tilt}(i). With $\vartheta=w$
the optimum is $\Pdag$; with $\vartheta=e^{r/\tau}$ the valid-outcome law is $\propto\qz(\mustar/\qz)^{1/\tau}$, equal to $\mustar$ only
at $\tau=1$. Fitting $p(x|y)$ by maximum likelihood on base clips labeled $y$ gives $\Fz{y}$, and drawing $y$ from
$\mustar$ gives $\Pdag$. A CFG sampler draws from $p(x|\nullp)^{1-s}p(x|c)^{s}$, which is the fitted conditional
density only at $s=1$; a generator into which guidance has been distilled, such as a one-step generator trained against
a teacher guided at a fixed scale~\cite{yin2024dmd}, samples its fitted density directly. Now let the training data be
base clips, $\Pz=P_{c_0,s_0}\propto p(x|c_0)\,(p(x|c_0)/p(x|\nullp))^{s_0-1}$. If an adapter multiplies both branches
by $g$ and the conditional branch reaches $\Pdag$, then $g\propto\Pdag/p(x|c_0)=w(\J)(p(x|c_0)/p(x|\nullp))^{s_0-1}$,
and sampling at $s_0$ gives $(gp(x|\nullp))^{1-s_0}(gp(x|c_0))^{s_0}\propto g\Pz=\Pdag\,(p(x|c_0)/p(x|\nullp))^{s_0-1}$.
If instead the conditional branch alone is fitted to $\Fz{y}\propto\mathbf 1_{\{\J=y\}}p(x|\nullp)^{1-s_0}
p(x|c_0)^{s_0}$, sampling at $s_0$ gives $p(x|\nullp)^{1-s_0}(\Fz{y})^{s_0}\propto\Fz{y}\,(p(x|c_0)/p(x|\nullp))^{s_0(s_0-1)}$
on $\{\J=y\}$. Under (A-Bayes), $p(x|c_0)/p(x|\nullp)=(p(c_0|x)/p(\nullp|x))\,p(\nullp)/p(c_0)$.

Both sampled laws are sharper than $\Pdag$ within fibers when the ratio rewards typicality there (\mcref{lem:tilt}(ii)).
Hence two candidate mechanisms for a measured \fibershift after fine-tuning: (1) finite-pool prototype concentration,
where finite data and capacity concentrate the fit on heavily weighted clips so that the optimum is not reached;
(2) guidance compounding, where the optimum is reached but sampled under CFG, so that a guided law is guided again.
Self-consuming loops~\cite{shumailov2024collapse,modelcollapse2025} are of the same family as (2). Sampling the same
adapter at $s=1$ and at $s_0$ separates them (E7): narrowing at $s=1$ points to (1), narrowing only at $s_0$ to (2).
Status: elementary (ours) for the training optimum; the CFG clauses are interpretations under (A-Bayes), (A-tilt)
and (A-adapter).

\emph{(c).} Under (A-tilt), $P_{c_0,s}/P_{c_0,s_0}\propto(p(x|c_0)/p(x|\nullp))^{s-s_0}$ and
$P_{c_h,s}/P_{c_0,s}\propto(p(x|c_h)/p(x|c_0))^{s}$, and (A-Bayes) turns the ratios of conditional densities into ratios
of caption likelihoods, $p(x|c)/p(x|c')=(p(c|x)/p(c'|x))\,p(c')/p(c)$; for guidance this is the implicit-classifier
identity of~\cite{ho2022cfg}, who stress that a learned guidance direction need not be the gradient of any classifier,
which is why (A-tilt) is an idealization. By \mcref{lem:tilt}(i) the arm is \fiberpreserving at scale $s$ iff
$\Lh^{s}$ is constant on each \fiber, \ie under label shift~\cite{storkey2009training,lipton2018bbse}. Exact correction
toward the base fibers at the same scale needs $\dd P_{c_0,s}/\dd P_{c_h,s}\propto\Lh^{-s}$ to be a function of the
labels, which fails otherwise. Labels cannot even
detect the shift: for any yields, models whose arm fibers equal the base fibers and models whose arm fibers are
mutually singular to them produce the same label data, so a procedure that uses only arms and final labels behaves
identically under both and cannot guarantee a conditional error below $1-\theta_{0|y}$, the share of $y$-outputs it draws from
the base; the two references above give the label-shift setting, and this non-identifiability remark is ours. With a
stochastic judge, classes live on clips and judge randomness while $\Lh$ depends on the clip only, so the condition
becomes constancy of $\Lh$ on the clip projection of every class, which couples overlapping classes; the equivalence
holds as stated for a deterministic judge or at record level. For the adapters, $(gp(x|\nullp))^{1-s}(gp(x|c))^{s}=
g\,p(x|\nullp)^{1-s}p(x|c)^{s}$ and $p(x|\nullp)^{1-s}(g_yp(x|c))^{s}=g_y^{s}\,p(x|\nullp)^{1-s}p(x|c)^{s}$.
Status: elementary consequences of the two idealizations, used as an interpretation with predictions.

\emph{Log-odds predictions.} Under label shift with $\Lh=\ell_{y'}$ on \fiber $y'$ and base valid-outcome law $a$ at
scale $s$, the prompted valid-outcome law is $\propto a(y')\ell_{y'}^{s}$. For the targeted outcome $y$ let
$\Delta_s=\mathrm{logit}\,Q_s(y)-\mathrm{logit}\,a(y)$. With two outcomes $\Delta_s=s\log(\ell_y/\ell_{y'})=s\Delta_1$,
so $\Delta_3/\Delta_6=1/2$. With more outcomes and $a$ fixed,
$\Delta_s=s\log\ell_y-\log\sum_{y'\neq y}\tilde a(y')\ell_{y'}^{s}$ with $\tilde a$ the normalized base law on the other
outcomes; the second term is convex in $s$ and vanishes at $s=0$, so $\Delta_s$ is concave with $\Delta_0=0$ and
$\Delta_3\geq\Delta_6/2$; it increases in $s$ when $\ell_y>\max_{y'\neq y}\ell_{y'}$. Base yields also change with $s$,
so these are approximate predictions; the registered statistic P8 is the mean of $\Delta_6-\Delta_3$.
\end{proof}

\subsection{Two lower bounds}
\label{supp:proofs-costs}

\paragraph{Procedure class.}
An image-to-video pipeline runs a deterministic sampler from initial noise $z\sim\mathcal N(0,I)$; a preview label
$\Yhat$ is read from the $x_0$-prediction after $k$ of $\nsteps$ steps ($\kappa=k/\nsteps$) and can be ``invalid'' or
``unreadable''. Let $p(\yhat,y)=\Pz(\Yhat=\yhat,\J=y)$, $S(\yhat)=\{y\in\Yset:p(\yhat,y)>0\}$ and
$W(\yhat)=\max_{y\in S(\yhat)}w(y)$ (zero if $S(\yhat)$ is empty). A procedure draws records and decides for each draw
whether to start it (run to step $k$ and read $\Yhat$), finish it (run to the end and read $\J$) and output it. It is in
$\Pind$ if (I1) noises are \iid and the noise of draw $i$ is independent of everything decided before it starts (no
antithetic or coupled noise); (I2) whether draw $i$ is started is independent of its record; (I3) whether it is
finished depends on its record only through $\Yhat_i$, and may depend on other draws and on coins; (I4) outputs are
distinct draws and carry no weights. Sequential, adaptive, batch, parallel and particle procedures are included; for
multi-stage gates (I3) holds at every stage. A procedure with $N$ outputs is exact (relative to $\J$) if each output,
taken in uniformly random order, has law $\Pdag$ (record level); this implies exactness of every statistic of the
trajectory.

\begin{theorem}[Two lower bounds]\label{thm:prices}
\emph{(a)} Let arm $h\in H$ yield label $y$ with probability $A[h,y]$ ($h=0$ is the base) and let $v_h=\sum_{y\in\Yset}
A[h,y]$. Every procedure that picks each arm before its draw, with independent noise across draws, generates full clips,
accepts by label and returns $N$ distinct outputs with label law $\mustar$ satisfies $\E[\#\mathrm{generations}]\geq
N\Cstar$, where
\begin{equation}
\begin{aligned}
\Cstar&=\min\Big\{\textstyle\sum_h\nu_h:\nu\geq0,\ \sum_h\nu_hA[h,y]\geq\mustar(y)\ \forall y\Big\}\\
&=\min_{\theta}\max_{y}\frac{\mustar(y)}{(\theta^{\top}A)_y}=\exp\min_\theta\Dinf{\mustar}{\theta^{\top}A}.
\end{aligned}
\end{equation}
$\Cstar$ is attained by drawing $h\sim\theta^\star$ and accepting label $y$ with probability
$\mustar(y)/(\Cstar(\theta^{\star\top}A)_y)$, and $\max\{\max_y\mustar(y)/\max_hA[h,y],\ 1/\max_hv_h\}\leq\Cstar\leq
\Mbase$.

\emph{(b)} Every procedure in $\Pind$ with $N$ outputs that is exact relative to $\J$ satisfies
$\E[\#\mathrm{started}]/N\geq\Mbase$ and $\E[\#\mathrm{finished}]/N\geq\E_0[W(\Yhat)]$, so its expected \cost per
output is at least $\kappa\Mbase+(1-\kappa)\E_0[W(\Yhat)]$, plus $\crd\Mbase$ if every started preview is read. The
two-stage rule (finish with probability $W(\yhat)/\Mbase$, accept with probability $w(y)/W(\yhat)$) is exact \iid and
attains both bounds.
\end{theorem}

\begin{proof}
\emph{(a).} Let $n_h$ be the number of draws from arm $h$ and assume $\E[n_h]<\infty$ (otherwise the bound is trivial).
Because each arm is chosen before its draw and noises are independent, $\sum_{i\leq n}(\mathbf 1\{Y_i=y\}-A[h_i,y])$ is
a martingale, and optional stopping gives $\E[\#y\text{-generations}]=\sum_hA[h,y]\E[n_h]$. Outputs are distinct, so
$N\mustar(y)\leq\E[\#y\text{-generations}]$ and $\nu_h=\E[n_h]/N$ is feasible; hence
$\E[\#\mathrm{generations}]/N=\sum_h\nu_h\geq\Cstar$. Rescaling $\nu=C\theta$ gives the second form, and the third is the
definition of $D_\infty$ for a sub-probability $\theta^\top A$. Under the stated rule each draw outputs label $y$ with
probability $\sum_h\theta^\star_hA[h,y]\,\mustar(y)/(\Cstar(\theta^{\star\top}A)_y)=\mustar(y)/\Cstar$, so outputs have
label law $\mustar$ and the number of draws per output is Geometric$(1/\Cstar)$. For the bounds: $\nu_0=\Mbase$ on the
base arm is feasible; for each $y$, $\sum_h\nu_h\geq\mustar(y)/\max_hA[h,y]$; and summing the constraints over $y$ gives
$\sum_h\nu_hv_h\geq1$. Status: elementary (ours); it is rejection sampling from the mixture proposal $\theta^\top A$ with
the Letac--Wald argument, whose single-proposal case is Letac's bound~\cite{letac1975building},
\cite[Thm.~II.3.6]{devroye1986nonuniform}, in the $D_\infty$ form of~\cite{goc2024crs}.

\emph{(b).} Let $O_1,\dots,O_N$ be the outputs and $\mathcal S_i,\mathcal F_i$ the events that draw $i$ is started or
finished. Exactness and distinctness give, for every measurable $B$,
$N\Pdag(B)=\sum_j P(O_j\in B)\leq\sum_iP(\mathcal F_i,\rec_i\in B)\leq\sum_iP(\mathcal S_i,\rec_i\in B)$. By (I1) and
(I2), $P(\mathcal S_i,\rec_i\in B)=P(\mathcal S_i)\Pz(B)$; with $B=\{\J=\ystar\}$ this gives
$N\mustar(\ystar)\leq\E[\#\mathrm{started}]\Az(\ystar)$, the start bound. By (I3), averaging the finishing decision over
everything independent of $\rec_i$ gives $P(\mathcal F_i\given\rec_i)=\bar a_i(\Yhat(\rec_i))$ for some function $\bar
a_i$; with $c=\sum_i\bar a_i$, $N\Pdag(B)\leq\int_Bc(\Yhat)\,\dd\Pz$ and $\E[\#\mathrm{finished}]=\E_0[c(\Yhat)]$.
Taking $B=\{\Yhat=\yhat,\J=y\}$ with $p(\yhat,y)>0$ gives $Nw(y)\leq c(\yhat)$, hence $c\geq NW$. A started trajectory
costs at least $\kappa$ and a finished one $1-\kappa$ more. For attainment, $\Pz$-a.s.\ either $\J=\inval$ or
$\J\in S(\Yhat)$, so $w(\J)\leq W(\Yhat)$ and the acceptance probability is at most one; per draw,
$P(\mathrm{output},\rec\in B)=\E_0[\mathbf 1_BW(\Yhat)/\Mbase\cdot w(\J)/W(\Yhat)]=\Pdag(B)/\Mbase$, so outputs are \iid
$\Pdag$ with Geometric$(1/\Mbase)$ starts per output, and Wald's identity gives $\E_0[W(\Yhat)]$ finishes per output. The
rule needs $\Az$; support-gated quota filling attains both bounds asymptotically without it (not printed; \cref{prop:S3-1}).
Status: the start bound is Letac's lower bound~\cite{letac1975building}, \cite[Thm.~II.3.6, p.~52]{devroye1986nonuniform},
with the same proof, extended to $N$ outputs and to adaptive, batch and particle procedures; the two-stage rule is
rejection sampling with a squeeze~\cite[Sec.~II.3.6]{devroye1986nonuniform}, equivalently lazy ABC with deterministic
stopping in unweighted form~\cite[Ex.~4]{prangle2016lazy}; the finishing bound over all of $\Pind$, and its expression
through the zero pattern of the reader--judge confusion, are new to our knowledge.
\end{proof}

\begin{corollary}[Zero-pattern criterion]\label{cor:S-zero}
For procedures in $\Pind$ that are exact relative to $\J$: (i) the saving over rejection from the base is
$(1-\kappa)\sum_{\yhat}\Pz(\Yhat=\yhat)(\Mbase-W(\yhat))$, minus $\crd\Mbase$ for reading; (ii) it is zero iff every
preview label of positive probability leaves some outcome of weight $\Mbase$ reachable, so a reader whose confusion has
full support saves nothing however accurate it is; (iii) for fixed $\Pz(\Yhat=\cdot)$ the saving depends on the
confusion only through its zero pattern; (iv) $1\leq\E_0[W(\Yhat)]\leq\Mbase$, with equality on the left iff
$W(\Yhat)=w(\J)$ a.s., so no exact prefix gate at step $k$ costs less than $\kappa\Mbase+(1-\kappa)$; (v) a finer reader
does not increase $\E_0[W]$; (vi) if $p(\yhat,\ystar)>0$ for every $\yhat$ of positive probability, the minimal exact
number of starts is $\Mbase$, \letacbound.
\end{corollary}

\begin{proof}
(i) Subtract the \cost bound of \mcref{thm:prices}(b) from $\Mbase$. (ii) The terms are nonnegative. (iii) $W$ depends on
$p$ only through $S$. (iv) $W(\Yhat)\geq w(\J)$ a.s.\ and $\E_0[w(\J)]=\sum_y\Az(y)w(y)=1$. (v) If $\Yhat=\varphi(\Yhat')$
then $S'(\yhat')\subseteq S(\varphi(\yhat'))$. (vi) $W\equiv\Mbase$. This restates, for preview readers, the requirement
of the squeeze principle that a quick test use a sure bound.
\end{proof}

\noindent The following remarks state the scope of \mcref{thm:prices}.

\begin{remarkN}{S2.G}[Full support is the generic case, and zeros cannot be learned]
$p(\yhat,\ystar)=0$ requires that no trajectory whose step-$k$ preview reads $\yhat$ ends with the judge reporting
$\ystar$. A late change of the trajectory, a reader error and a judge error on the final clip each break it; for a
sampled VLM judge the last alone typically suffices. No finite sample establishes a zero: observing no counterexample
in $n$ draws is consistent, at level $\delta$, with any confusion probability below $1-\delta^{1/n}$. The loss of savings is discontinuous: in a
toy with an exclusion structure, leaks of 0.1\% raise the exact \cost from 4.673 to $6.667=\Mbase$. Exact previews
therefore do not lower the \cost with VLM readers, and approximate gating needs certification (not printed; \cref{supp:selection}).
\end{remarkN}

\begin{remarkN}{S2.H}[Weighted outputs]
The criterion concerns unweighted exact outputs. Methods that attach importance weights, such as lazy
ABC~\cite{prangle2016lazy}, give unbiased weighted estimates with any continuation probability that is positive
wherever acceptance remains possible; how best to choose that probability depends, in our reading, on reader
accuracy. Accurate but fallible readers
therefore save compute when the goal is to estimate expectations under $\Pdag$, at the \cost of weight variance, but not
when the deliverable is a set of unweighted calibrated clips.
\end{remarkN}

\begin{remarkN}{S2.I}[Correlated noise]
All bounds use (I1), and coupled noise can beat them. In a toy with $Y=\mathbf 1\{z_1\leq0\}$, $\Az=(\frac12,\frac12)$,
$\mustar=(0.9,0.1)$ and $\Mbase=1.8$, outputting $z$ when $Y(z)=0$, outputting $z$ with probability $0.2$ when
$Y(z)=1$ and otherwise generating and outputting $-z$ yields \iid $\Pdag$ outputs with $1.40<1.8$ starts per output. On a
deterministic pipeline the record fixes $z$ and hence the partner's label, and \cref{lem:S-antithetic} shows when
partners are \fiberpreserving. In the scenes we tested this condition is implausible: replacing 2.5\% of the low-frequency
noise flips 17--43\% of outcomes (24 noises per condition, 3 scenes). A joint outcome table of $(z,-z)$ can falsify it
with a few dozen pairs.
\end{remarkN}

\begin{lemma}[Antithetic partners]\label{lem:S-antithetic}
Suppose that $-z$ is generated with probability $\varpi(\J(z))$ and accepted by its own label while $z$ is accepted by
its own label, and let $\bar\varpi(z)=\E[\varpi(\J(-z))\given z]$. The outputs keep the base fibers iff $\bar\varpi$ is
$\Pz$-a.s.\ constant on every class $\{\J=y\}$ that receives partner outputs.
\end{lemma}

\begin{proof}
By the symmetry $z\mapsto-z$ of $\mathcal N(0,I)$, partner outputs with label $y$ have law $\Fz{y}$ tilted by
$\bar\varpi$, and a mixture of $\Fz{y}$ with a tilted copy equals $\Fz{y}$ iff the tilt is constant
(\mcref{lem:tilt}(i)).
\end{proof}

\begin{remarkN}{S2.J}[Stochastic samplers]
With SDE samplers a promising prefix can be branched; splitting methods amortize the prefix \cost and stay unbiased but
give dependent outputs, so exactness in our sense needs separate care. We use deterministic samplers without branching.
\end{remarkN}

\begin{remarkN}{S2.K}[Record versus clip level]
If only the clip law must be exact and the reader is randomized, the minimal finishing count is a linear program that
can fall below $\E_0[W]$ by exploiting reader randomness independent of the clip (in a toy, 2.4 against 2.5). Our
procedures are exact at record level, which also keeps the joint law of previews and clips.
\end{remarkN}

\begin{remarkN}{S2.L}[Overhead and restarts]
An exact gate beats rejection iff $(1-\kappa)(\Mbase-\E_0[W])>\crd\Mbase$. Restarted previews \cost
$\kappa\Mbase+\E_0[W]+\crd\Mbase$; continuing them instead saves $\kappa\E_0[W]$.
\end{remarkN}

\subsection{Steering where the outcome is decided}
\label{supp:window-thm}

\paragraph{Setting.} The base sampler runs $K=\nsteps$ steps; $Z_k$ is its state after $k$ of them, and a kernel $\kappa_k$, the
late steps of the base sampler with the judge's randomness, carries $Z_k$ to the record. The kernel may be
deterministic, as for the probability-flow samplers we use. Re-noising a base clip to step $k$ draws a state from a
kernel $\varrho_k$; for a state $z$ let $\pi_k(z)$ be the share of base clips re-noised to $z$ that the judge reads as
$y^\star$, the posterior $\varrho$-probability of $\{\J=y^\star\}$ given the state. The survival of
\cref{sec:m-obs} is $s_{y^\star}(k)$, the probability that a base clip of $y^\star$, re-noised to step $k$ and
finished by $\kappa_k$, is read as $y^\star$ again. Two assumptions:
\emph{(A-window)} a fix that changes only the steps before $k$ samples $Z_k$ from $Q(\dd z)\propto h(z)\,\Pz(Z_k\in\dd
z)$ and leaves $\kappa_k$ unchanged; for \method in the idealized form of \cref{eq:tilt}, $h=p_k(y^\star\mid z)^{\lambda}$
with $p_k\in(0,1]$ the model's probability of $y^\star$ at step $k$. With exact scores and an unguided base ($g=1$) this holds for $\lambda=1$:
adding $\nabla\log p_t(y^\star\mid x_t)$ on the steps before $k$ is the Doob $h$-transform that conditions the base
dynamics on $\{\J=y^\star\}$, whose state at step $k$ has law $\propto p_k(y^\star\mid z)\,\Pz(Z_k\in\dd z)$. For
$\lambda>1$ it does not hold even with exact scores, since the score of the tilted marginal at an earlier step is not
$\lambda\nabla\log p_t(y^\star\mid x_t)$~\cite{bradley2024cfg,chidambaram2024guidance}. Nor does it hold at any
$\lambda$, $\lambda=1$ included, when the base is sampled with guidance $g>1$, as all of ours are ($g=3$ to 6): the
push is the gradient of the unguided model's outcome probability, not the $h$-function of the guided
dynamics~\cite{bradley2024cfg,chidambaram2024guidance}. On our bases, \method's push then
makes the theorem below a statement about an idealized sampler, as \cref{prop:levers} is, and \cref{supp:window-toy}
measures the gap in a case where everything can be computed. On the states of base draws of $y^\star$, where $\rho_k$
is taken, the ideal $p_k=\pi_k$ of case (b) is positive, and equals 1 for a deterministic $\kappa_k$.
\emph{(A-renoise)} re-noised base clips have the law of $Z_k$, and $\kappa_k$ maps that law to $\Pz$.

\begin{lemma}[Survival]\label{lem:S-survival}
Under (A-renoise), $s_{y^\star}(k)=\E_0[\pi_k(Z_k)\given\J=y^\star]$, for deterministic and stochastic $\kappa_k$.
\end{lemma}

\begin{proof}
Let $\mu_k$ be the law of $Z_k$ and $R(\dd\omega,\dd z)=\Pz(\dd\omega)\varrho_k(\dd z\given\omega)$ the joint law of a
base record and its re-noised state; by (A-renoise) its $z$-marginal is $\mu_k$, so $R(\J=y^\star\given z)=\pi_k(z)$.
The re-noised state is finished by $\kappa_k$ independently of the source given the state, hence
$s_{y^\star}(k)\,\Az(y^\star)=\int\mu_k(\dd z)\,\pi_k(z)\,\kappa_k(\J=y^\star\given z)=\E_0[\pi_k(Z_k)\mathbf
1_{\{\J=y^\star\}}]$, the last step because $Z_k\sim\mu_k$ finished by $\kappa_k$ is a base draw.
\end{proof}

\begin{lemma}[Two tilt bounds]\label{lem:S-tiltbounds}
Let $P_h\propto hP$. (i) If $0\leq h\leq1$ with $m=\E_P[h]>0$, then $\TV(P_h,P)\leq1-m$. (ii) If $a\leq h\leq b$ with
$a>0$, then $\TV(P_h,P)\leq(\sqrt b-\sqrt a)/(\sqrt b+\sqrt a)=\tanh\big(\tfrac14\log(b/a)\big)$, and the bound is
attained.
\end{lemma}

\begin{proof}
(i) $\TV(P_h,P)=\E_P|h-m|/(2m)$, and on $[0,1]$, $|h-m|\leq h(1-m)+m(1-h)$ (for $h\geq m$ the difference of the two
sides is $2m(1-h)\geq0$, otherwise $2h(1-m)\geq0$), so $\E_P|h-m|\leq2m(1-m)$. (ii) For an event $A$ with $P(A)=q$,
$P_h(A)$ is largest with $h=b$ on $A$ and $h=a$ off it, giving $P_h(A)-q\leq bq/(bq+a(1-q))-q$, which is largest at
$q=\sqrt a/(\sqrt a+\sqrt b)$ with value $(\sqrt b-\sqrt a)/(\sqrt b+\sqrt a)$; a two-point $P$ attains it.
\end{proof}

\begin{theorem}[Steering where the outcome is decided]\label{thm:window}
Under (A-window), let $Q_{y^\star}$ be the law of the records of steered draws that show $y^\star$, and $\Fz{y^\star}$
the base \fiber.
\emph{(a) Letting go adds no shift.} $Q(Z_k\in\dd z\given\J=y^\star)\propto h(z)\,\Pz(Z_k\in\dd z\given\J=y^\star)$ and
$\TV(Q_{y^\star},\Fz{y^\star})\leq\TV\big(Q(Z_k\in\cdot\given\J=y^\star),\Pz(Z_k\in\cdot\given\J=y^\star)\big)$, with
equality when $\kappa_k$ is deterministic and injective.
\emph{(b) A push that sees the outcome.} For any $\tilde\pi:\ z\mapsto(0,1]$, write $h=\tilde\pi^{\lambda}e$. Then
\begin{equation*}
\begin{aligned}
\TV(Q_{y^\star},\Fz{y^\star})\leq{}&\max(1,\lambda)\,\big(1-\E_0[\tilde\pi(Z_k)\given\J=y^\star]\big)\\
&+\tanh(\varepsilon/2),
\end{aligned}
\end{equation*}
with $2\varepsilon$ the range of $\log e$ over $\Pz(\cdot\given\J=y^\star)$-almost every state. With $\tilde\pi=\pi_k$
and \cref{lem:S-survival} this is \cref{eq:window-bound}, $\varepsilon(k)=\frac{\lambda}{2}\,\rho_k$ with $\rho_k=\mathrm{range}\,\log(p_k/\pi_k)$; \cref{cor:m-design} reads both terms off this bound and the cost off (c).
\emph{(c) The ideal limit.} If every base clip keeps its outcome, invalid included, when re-noised to step $k$ and
finished again, and $h=p_k^{\lambda}$ with $p_k=\pi_k$, then every steered draw shows $y^\star$ and
$Q_{y^\star}=\Fz{y^\star}$. A steered draw costs $1+k/2K$ generations: the steered steps run three passes of the model
instead of two.
\emph{(d) Feasibility.} For any $h$ with $q^\star=\E_0[h(Z_k)\pi_k(Z_k)]/\E_0[h(Z_k)]>0$, \cref{alg:steer} stops
almost surely, its counts are exact relative to $\J$, the outputs of every other outcome are \iid base \fiber{}s, and its
output law differs from $\Pdag$ in total variation by exactly $\mustar(y^\star)\,\TV(Q_{y^\star},\Fz{y^\star})$. It
needs $(1+k/2K)/q^\star$ generations per output of $y^\star$; in the limit (c), $q^\star=1$.
\end{theorem}

\begin{proof}
(a) Under (A-window) the joint law of $Z_k$ and the record under $Q$ is $h(Z_k)/\E_0[h(Z_k)]$ times that under $\Pz$.
Conditioning on $\{\J=y^\star\}$ gives the first claim, and given $Z_k$ and $\{\J=y^\star\}$ the record has the same
law under both, so the two record laws are images of the two state laws under one kernel, and total variation does not
grow under a common kernel. An injective deterministic kernel preserves it. (b) Let $Q_1\propto\tilde\pi^{\lambda}
\Pz(Z_k\in\cdot\given\J=y^\star)$. By \cref{lem:S-tiltbounds}(i) and $t^{\lambda}\geq1-\max(1,\lambda)(1-t)$ on $[0,1]$
(Bernoulli's inequality for $\lambda\geq1$, $t^{\lambda}\geq t$ otherwise),
$\TV(Q_1,\Pz(\cdot\given\J=y^\star))\leq\max(1,\lambda)(1-\E_0[\tilde\pi\given\J=y^\star])$. The steered state law given
$y^\star$ is $Q_1$ tilted by $e$, so \cref{lem:S-tiltbounds}(ii) bounds their distance by $\tanh(\varepsilon/2)$; add
the two and apply (a). With $\tilde\pi=\pi_k$, $e=(p_k/\pi_k)^{\lambda}$, and \cref{lem:S-survival} turns the first term
into $\lambda(1-s_{y^\star}(k))$. (c) By \cref{lem:S-survival}, $s_y(k)=1$ for every outcome forces
$\pi_k(Z_k)=\mathbf 1_{\{\J=y^\star\}}$ almost surely, so $h=\mathbf 1_{\{\pi_k=1\}}$, the steered state law is
$\Pz(Z_k\in\cdot\given\J=y^\star)$, every steered draw shows $y^\star$, and (a) holds with zero on the right. The cost
counts the pass with prompt $c{+}y^\star$ in each of the $k$ steered steps, against two passes per step of $K$.
(d) A draw is steered while the quota of $y^\star$ is open and kept then only if it shows $y^\star$, which has
probability $q^\star$ by (a); unsteered draws are base draws accepted by outcome. Acceptance depends on a draw only
through its outcome, so the argument of \cref{prop:levers}(a) gives exact counts and \iid outputs, with law
$Q_{y^\star}$ for $y^\star$ and $\Fz{y}$ otherwise; the \fiber{}s of a judge that is a function of the record have
disjoint supports, so the distance to $\Pdag$ is $\mustar(y^\star)$ times that of $y^\star$. The number of steered draws
per output of $y^\star$ is geometric with mean $1/q^\star$.
\end{proof}

\begin{corollary}[\method against \rejsamp]\label{cor:window-rej}
Under (A-window), let $R=\Fz{y^\star}$ be the law of the clips of $y^\star$ that \rejsamp keeps and
$C_{\mathrm{rej}}=1/\Az(y^\star)$ its expected generations per such clip, and $D=Q_{y^\star}$ and
$C_{\mathrm{DWS}}=(1+k/2K)/q^\star$ the same for \cref{alg:steer}. \emph{(i)} $\TV(D,R)$ obeys the bound of (b); the
output laws of the two procedures differ in total variation by exactly $\mustar(y^\star)\,\TV(D,R)$; and
$C_{\mathrm{DWS}}/C_{\mathrm{rej}}=(1+k/2K)\,\Az(y^\star)/q^\star$. \emph{(ii)} In the limit (c), $D=R$, the two output
laws are equal, and $C_{\mathrm{DWS}}/C_{\mathrm{rej}}=(1+k/2K)\,\Az(y^\star)$. \emph{(iii)} For a fixed score on any
features of the clip with $\AUC$ between $D$ and $R$ as in \cref{prop:eval}(c), $\TV(D,R)\geq1-\sqrt{2(1-\AUC)}$.
\end{corollary}

\begin{proof}
By \cref{prop:levers}(a), \rejsamp's outputs are \iid with law $\Pdag$, those of $y^\star$ with law $\Fz{y^\star}$;
each draw shows $y^\star$ with probability $\Az(y^\star)$ independently, so the draws per kept clip of $y^\star$ while
its quota is open are geometric with mean $1/\Az(y^\star)$. (i) The bound is (b) with $Q_{y^\star}=D$; by (d), \method's
output law differs from $\Pdag$, which is \rejsamp's, by $\mustar(y^\star)\,\TV(D,R)$; the cost ratio is the quotient
of the two means, with $C_{\mathrm{DWS}}$ from (d). (ii) In the limit (c), $q^\star=1$ and $Q_{y^\star}=\Fz{y^\star}$.
(iii) is \cref{prop:eval}(c) with $P=D$, $Q=R$ and $G$ the features, since total variation does not grow under $G$.
\end{proof}

\noindent\emph{What this does not say.} The corollary bounds the distance from above and gives one case in which it
is zero; it gives no rate at which \method approaches \rejsamp as the window or the strength changes, and on \wan cards the
measured lower bound (iii) is 0.14, 0.07 at one-sided 95\% confidence, not zero.

\noindent\emph{Reading the bound.} The first term counts the draws whose outcome is still open at step $k$, the second
how far the push departs from the judge's view among draws that end in $y^\star$; it is zero when the model's
probability is a constant multiple of the judge's there, so a model that is uniformly unsure costs nothing. The bound
does not need the appearance to be unformed at step $k$, only that the push ignore it: at the window ends the
appearance kept is already a median 0.68 (\cref{sec:m-obs}). Pushing to the last step makes $\pi_K$ the indicator of
$y^\star$ and $s_{y^\star}(K)=1$, and the second term becomes $\tanh\big(\frac{\lambda}{4}\,\mathrm{range}\log
p_K(y^\star\mid x)\big)$ over the clips of $y^\star$: the outcome prompt, with $\lambda=g$ and a probability that
varies with the whole scene, gets no guarantee, as \cref{prop:levers}(c) predicts. What is measured: at the window ends
the rarest outcome survives at least 0.8, so the first term is at most $0.2\lambda$; it is $y^\star$ on every pair but
the \wan urn. The second term is not measured; the \fibershift of \method is measured instead, and on \wan cards its
$\Delta$AUC of 0.13 bounds the total variation below by 0.14 in last-frame features, \cref{prop:eval}(c), while the
outcome prompt's 0.38 bounds it below by 0.51; these are point estimates, and with one-sided 95\% confidence ($\Delta$AUC
minus 1.645 bootstrap standard errors, 0.036 and 0.017) the bounds are 0.07 and 0.45. Both terms grow with $\lambda$, and so does the measured shift, 0.07,
0.13 and 0.23 at $\lambda=1$, 2 and 4, \cref{tab:all}. The theorem does not show that \method lies below the mixing line;
that is the finding of \cref{sec:experiments}.

\noindent\emph{Status.} (a) is data processing and \cref{lem:S-tiltbounds} is elementary; the bound for windowed
guidance, the survival identity and the ideal limit are ours. \Cref{cor:window-rej} restates them against \rejsamp (ours). \Cref{thm:prices}(b) does not apply to \method, which
changes the draws rather than selecting among base draws.

\begin{figure*}[t]
\centering
\includegraphics[width=\textwidth]{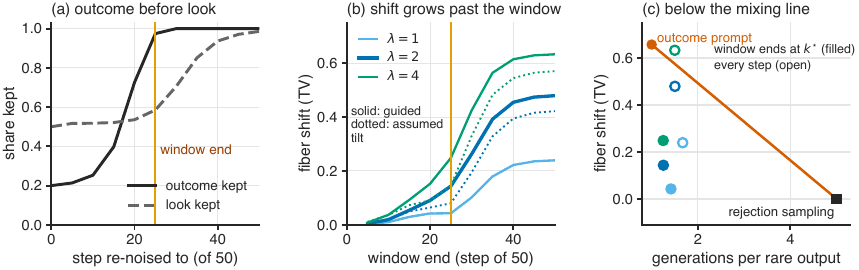}
\caption{\textbf{In a toy where everything can be computed, the outcome is decided before the look, a weak push that
ends there shifts the fiber little, and $\lambda>1$ is not the assumed tilt.} A 1-D Gaussian mixture with exact scores,
50 steps; the push is \method's direction, an outcome prompt that also favors one look of the rare outcome. (a)~Share of
base clips of the rare outcome that keep their outcome, and their look, when re-noised to a step and finished; the rule's
window end, step 25. (b)~\Fibershift in total variation against the window end, for the guided sampler (solid) and for
the tilt that \cref{thm:window} assumes (dotted). (c)~Generations per rare output against the shift: the push ending at
the window end (filled) and on every step (open), with the mixing line from the outcome prompt to \rejsamp. Numbers:
\texttt{paper/figsrc/theory/toy\_window.py}.}
\label{fig:toy}
\end{figure*}

\paragraph{A computable toy.}\label{supp:window-toy} How far is guidance with $\lambda>1$ from the tilt of (A-window), and how
tight is \cref{thm:window}? We took a case where every quantity can be computed
(\texttt{paper/figsrc/theory/toy\_window.py}). The clip is a number $x_0$ from a mixture of three Gaussians, and the
judge reads the rare outcome $y^\star$ iff $x_0>0$, with $\Az(y^\star)=0.20$. The rare outcome has two looks, 0.5 apart,
while the two outcomes are 3.0 apart, so that the outcome is decided before the look, as on the video models,
\cref{fig:toy}(a). The sampler is the variance-preserving SDE with exact scores, an unguided base and 50 steps; after the window the base
sampler is exact, so the output law follows from 200,000 simulated states at the window end. The push is $\lambda$ times
the gradient of the log ratio of an outcome-prompt model to the base model, as \method's push is; the outcome-prompt
model favors $y^\star$ and, within it, the far look. We also ran the push along the exact noisy judge posterior, for
which $\lambda=1$ is the Doob $h$-transform and $\rho_k=0$. The rule ends the window at step 25.
(i) $\lambda=2$ is not the assumed tilt: at step 25 the guided output differs from the tilt's by 0.06 in total
variation, 0.07 along the exact posterior, and by 0.10 and 0.12 at $\lambda=4$; at $\lambda=1$ the two agree to 0.001.
(ii) Under the tilt the bound held at every window end, strength and direction. Along \method's direction, though, its
second term, a range taken over all states of base draws of $y^\star$, is about 1 ($\rho_k\approx25$), so the bound is
vacuous there; over the central 99\% of those states $\rho_k=0.78$, and the bound would read 0.42 against 0.08 under
the tilt and 0.14 for the guided sampler at $\lambda=2$. Along the exact posterior the second term vanishes and the bound reads 0.05 against 0.01 under the tilt,
but the guided sampler at $\lambda=2$ shifts the fiber by 0.09, above it: the theorem describes the idealized sampler,
not guidance with $\lambda>1$. At $\lambda=2$ the bound exceeds 1 in both directions when the window ends at step 15
or earlier.
(iii) Ending the push at the window end keeps the shift small, \cref{fig:toy}(b): 0.14 at $\lambda=2$, at $q=1$ and 1.25
generations per rare output, against 0.48 for the same push on every step; 0.04 against 0.24 at $\lambda=1$. Most of the
every-step shift is made after the outcome is decided, while the push moves the look.
(iv) Every windowed push lies well below the mixing line from the outcome prompt, a shift of 0.66 at one generation, to
\rejsamp at 5.0, \cref{fig:toy}(c).
The toy is one-dimensional, its scores are exact and its outcome prompt distorts the look on purpose, so it says nothing
about the size of shifts in video models, where the window was not shown to beat a hand-set share
(\mcref{sec:m-design}); it shows what the theorem assumes and what a push with $\lambda>1$ adds to it.

\subsection{What evaluation can see}
\label{supp:proofs-eval}

\begin{proposition}[What evaluation can see]\label{prop:eval}
\emph{(a)} Two procedures with the same output label law agree on every functional of it, whatever their fibers; an
exact method's $\J$-label law is $\mustar$ by construction.
\emph{(b)} Let $Q_\eta\propto\Pz e^{\eta u}$ and let $\psi$ be a per-clip score with
$\E_0[(1+|\psi|)(1+|u|)e^{\eta'u}]$ bounded for $\eta'$ in a neighborhood of $\eta$, and $m(u)=\E_0[\psi\given u]$. Then $\E_\eta[\psi]=\E_\eta[m(u)]$ and $\tfrac{\dd}{\dd\eta}\E_\eta[\psi]=\Cov_\eta(u,m(u))$,
which is nonnegative if $m$ is nondecreasing.
\emph{(c)} For laws $P,Q$ of clips and a map $G$ applied to both, $\TV(P,Q)\geq\TV(G_\#P,G_\#Q)$. For a classifier on
$G$ with balanced accuracy $\acc$, $\TV(G_\#P,G_\#Q)\geq2\acc-1$. For a score on $G$ with
$\AUC=P(Z_P>Z_Q)+\frac12P(Z_P=Z_Q)$ (independent draws $Z_P$, $Z_Q$ of the score under $P$ and $Q$), $\TV(G_\#P,G_\#Q)\geq1-\sqrt{2(1-\AUC)}$. The AUC bound is
attained, it is convex and nondecreasing in AUC, and $2\AUC-1$ is not a valid lower bound.
\emph{(d)} On the outputs of a procedure that is exact relative to $\J$, any statistic $G$ of the record has law
$\sum_y\mustar(y)\Pz(G\in\cdot\given\J=y)$.
\end{proposition}

\begin{proof}
(a) is immediate. (b) $\dd Q_\eta/\dd\Pz$ depends on the record only through $u$, so the conditional law of $\psi$ given
$u$ is the same under $Q_\eta$ and $\Pz$; differentiate the exponential family $\E_\eta[m(u)]$ in $\eta$, and apply
Chebyshev's association inequality to the nondecreasing functions $u\mapsto u$ and $m$. The per-sample critic statement (a critic that scores $u$ itself) is the case $\psi=u$, for which the derivative is $\Var_\eta(u)\geq0$.

(c) The first inequality is data processing. For a classifier $d$,
$\acc=\frac12(P(d=1)+Q(d=0))=\frac12(1+P(d=1)-Q(d=1))\leq\frac12(1+\TV)$, the classical identity
being that the Bayes balanced accuracy is $(1+\TV)/2$. For a score, every threshold $t$ gives a true-positive rate
$P(Z>t)\leq Q(Z>t)+\TV$ for the score $Z$, so the ROC curve lies below $x\mapsto\min(1,x+\TV)$~\cite[Prop.~3]{lin2021privacy} (whose
proof uses~\cite{kairouz2015composition}); integrating, $\AUC\leq\frac12+\TV-\frac12\TV^2$~\cite[Cor.~1]{lin2021privacy},
\ie $\TV\geq1-\sqrt{2(1-\AUC)}$. For $P=U[0.5,1.5]$, $Q=U[0,1]$ and $Z=x$, $\TV=1/2$ and $\AUC=7/8$, so the bound is
attained, while $2\AUC-1=3/4>\TV$. The function $\varphi(a)=1-\sqrt{2(1-a)}$ has $\varphi''(a)=(2(1-a))^{-3/2}>0$. For
cells $k=1,\dots,K$, $\frac1K\sum_k\TV_k\geq\frac1K\sum_k\varphi(\AUC_k)\geq\varphi(\frac1K\sum_k\AUC_k)\geq\varphi(L)$
for any $L$ below the mean AUC, so a lower confidence bound $L$ on the cell-mean AUC gives a lower confidence bound
$\varphi(L)$ on the cell-mean TV at the same level. The argument holds for any weighted average of cells; a $t$ interval
over scene means bounds the mean over scenes of the within-scene cell means, so it certifies the scene-averaged TV. The bound holds for the population AUC of a fixed score in the
feature space of $G$; it says nothing about TV in other features.

(d) Each output has law $\Pdag$, and $\Pdag(G\in\cdot)=\sum_y\mustar(y)\Pz(G\in\cdot\given\J=y)$. In particular, for
human labels, $P(\JH=y\given\text{output labeled }y)=\Pz(\JH=y\given\J=y)$, the precision of $\J$ on base clips, so exact
methods inherit $\J$'s errors, most where $w$ is large; and for label-corrected steering the $\Jtwo$-law is
$\sum_y\mustar(y)\sum_h\theta_{h|y}P_h(\Jtwo\in\cdot\given\J=y)$, whose deviation from the base prediction lower-bounds
the \fibershift by data processing.
\end{proof}

\noindent\emph{Status.} (a) and (d) are elementary (ours). (b) is elementary (ours), via Chebyshev's association
inequality (equivalently the classical monotone-likelihood-ratio argument of Karlin--Rubin and Shaked--Shanthikumar),
and generalizes the per-sample critic statement; its role is a caution, since judge-read validity can rise along a
tilt. In (c) the AUC term is
known~\cite[Prop.~3, Cor.~1]{lin2021privacy}, the accuracy term is classical, and the convexity and averaging step is
ours.

\paragraph{Proof of \mcref{prop:measure}.}\label{supp:proof-measure} Write $Q_y=Q(\cdot\given\J=y)$ and $F_y=\Fz{y}$.
(a) For every event $B$ of features, $|Q_y(\phi^{-1}B)-F_y(\phi^{-1}B)|\le\sup_E|Q_y(E)-F_y(E)|=\delta_y(Q)$, and the
supremum over $B$ of the left side is $\TV(\phi_\#Q_y,\phi_\#F_y)$; this is data processing. The second inequality is
\cref{prop:eval}(c) with $G=\phi$: every threshold $t$ of the score has $P(Z>t)\le P(Z_0>t)+\TV$, so the ROC curve lies
below $x\mapsto\min(1,x+\TV)$, and integrating gives $A_y(Q)\le\frac12+\TV-\frac12\TV^2$~\cite[Prop.~3,
Cor.~1]{lin2021privacy}, which solves to the bound. It holds for the population AUC of any score, so for a classifier
trained on other clips and evaluated on held-out ones.
(b) $Q_{b,y}=(1-b)\,Q_y+b\,F_y$, so $Q_{b,y}(E)-F_y(E)=(1-b)\bigl(Q_y(E)-F_y(E)\bigr)$ for every event $E$, and the supremum
gives $\delta_y(Q_b)=(1-b)\,\delta_y(Q)$. The score $Z_b$ of a clip of $Q_{b,y}$ has law $(1-b)\,\mathcal L(Z)+b\,\mathcal L(Z_0)$, so
$A_y(Q_b)=(1-b)\,A_y(Q)+b\,\bigl(P(Z_0>Z_0')+\frac12P(Z_0=Z_0')\bigr)$ with $Z_0'$ an independent copy of $Z_0$. By symmetry
$P(Z_0>Z_0')=P(Z_0'>Z_0)$, and the events $Z_0>Z_0'$, $Z_0<Z_0'$ and $Z_0=Z_0'$ partition the space, so the bracket is
$\frac12$ and $A_y(Q_b)-\frac12=(1-b)\bigl(A_y(Q)-\frac12\bigr)$. A classifier retrained on each mixture is not a fixed
score; \cref{tab:mix-check} measures how far that moves the line.
(c) If $\phi_\#Q_y=\phi_\#F_y$, then $Z$ and $Z_0$ have the same law, so $A_y(Q)=\frac12$ by the same symmetry. The
hypothesis restricts $Q_y$ only on events $\phi^{-1}B$, so $\delta_y(Q)$ can be large: two laws of clips with the same
last frames and different motion have $A_y=\frac12$ for every score of the last frame and $\delta_y>0$.
\emph{Status.} (a) combines data processing with \cite{lin2021privacy}; (b) and (c) are elementary (ours).


\section{\Cost and previews}
\label{supp:cost}

\subsection{\Cost of exact counts}
\label{supp:cost-counts}

\providecolor{fiberInk}{HTML}{1F1F1E}\providecolor{fiberMute}{HTML}{6B6A66}\providecolor{fiberGrid}{HTML}{E4E3DE}
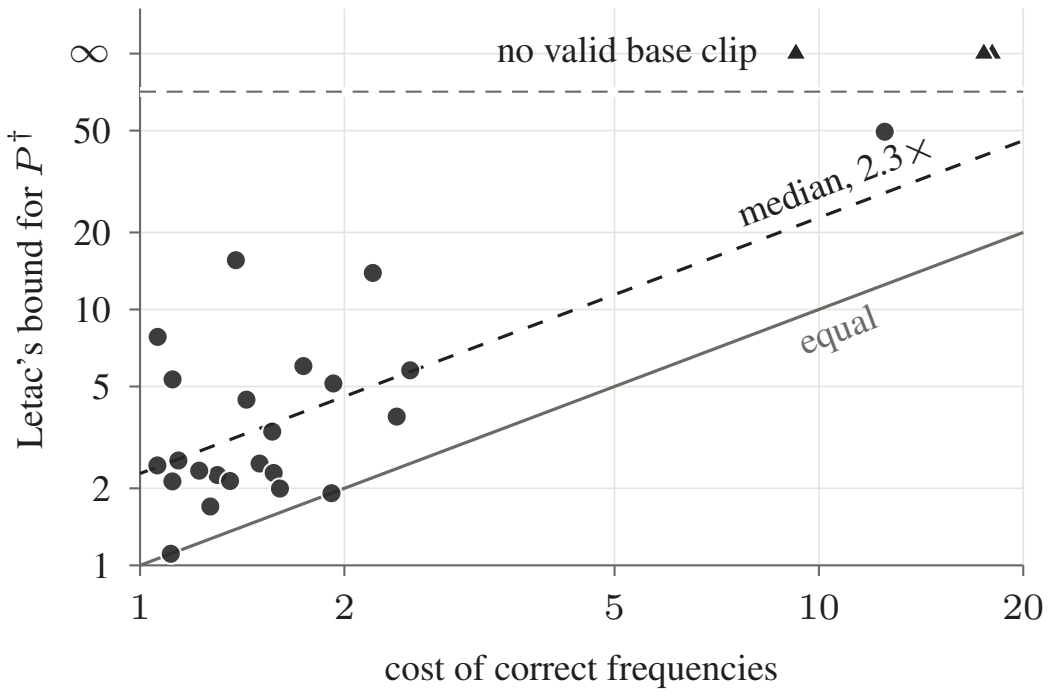
\begin{figure}[h]
\centering
\begin{tikzpicture}
\begin{axis}[scale only axis, height=1.45in, width=2.3in, axis x line*=bottom, axis y line*=left,
  axis line style={fiberMute, line width=0.4pt}, tick style={fiberMute, line width=0.4pt}, tick align=outside,
  major tick length=2pt, tick label style={font=\scriptsize, text=fiberInk}, label style={font=\scriptsize, text=fiberInk},
  grid style={fiberGrid, line width=0.3pt}, clip=false, table/col sep=comma,
  xmode=log, ymode=log, xmin=1, xmax=20, ymin=1, ymax=150, log ticks with fixed point,
  xtick={1,2,5,10,20}, ytick={1,2,5,10,20,50,100}, yticklabels={1,2,5,10,20,50,$\infty$}, xmajorgrids, ymajorgrids,
  xlabel={\cost of correct frequencies}, ylabel={\letacbound}, ylabel style={yshift=-2pt}]
  \fill[white] (axis cs:1,68) rectangle (axis cs:20,74);
  \draw[fiberMute, line width=0.4pt, densely dashed] (axis cs:1,71) -- (axis cs:20,71);
  \draw[fiberMute, line width=0.6pt] (axis cs:1,1) -- (axis cs:20,20)
    node[pos=0.78, sloped, below, font=\scriptsize, text=fiberMute, inner sep=2pt] {equal};
  \draw[fiberInk, line width=0.6pt, dashed] (axis cs:1,2.285) -- (axis cs:20,45.70)
    node[pos=0.80, sloped, above, font=\scriptsize, text=fiberInk, inner sep=2pt] {median, 2.3$\times$};
  \addplot[only marks, mark=*, mark size=1.9pt, cBase, opacity=0.9, mark options={draw=white, line width=0.4pt}]
    table[x=cstar, y=mbase, restrict expr to domain={\thisrow{unbounded}}{0:0}]{fig/data/price_census.csv};
  \addplot[only marks, mark=triangle*, mark size=2.3pt, cBase, mark options={draw=white, line width=0.4pt}]
    table[x=cstar, y expr=100, restrict expr to domain={\thisrow{unbounded}}{1:1}]{fig/data/price_census.csv};
  \node[anchor=east, font=\scriptsize, text=fiberInk, inner sep=3pt] at (axis cs:8.6,100) {no valid base clip};
\end{axis}
\end{tikzpicture}
\caption{\textbf{\letacbound is a median 2.3 times the \cost of correct frequencies.} Both bounds on 26 \nano
scenes; three have no valid base clip. Generations per output.}
\label{fig:price-census}
\end{figure}

With the frozen H1 code (steady state, $N=24$ outputs, yields known), exact seed-ordered quota filling costs 1.344
generations per output against 1.318 for open-loop prompting with invalid clips re-rolled (mean $R=1.025$
$[0.968,1.083]$); the audited replay gives 1.344 and 1.328. Exact correction removes the 8.2\% of open-loop outputs that
fall outside their quota. Rejection from the base costs 2.45 $[1.97,2.94]$ generations per output on the same scenes,
hand-back at $k=10$ with exact correction 1.48 $[1.31,1.65]$, and open-loop outcome prompts in target proportions (the
oracle prompt engineering of PAWBench) 1.00 at TV 0.124 with 22\% invalid outputs. Costs inherit the judge's validity noise (\cref{supp:judges}).

The recipe steers with outcome-prompt handles, estimates their yields from a small probe, mixes them by a linear
program with a base floor $b$ and fills per-outcome quotas in seed order (with $b=0$, prompting and correction alone): PAWBench's oracle
prompt engineering~\cite[\S5.1]{pu2026pawbench} plus classical rejection and the arm-mixture weights of
\mcref{thm:prices}(a). In the replay, amortizing the yield probe over many requests gives 1.374 $[1.172,1.575]$
generations per output, and charging the whole probe to a single run of 24 outputs gives 3.557 $[3.197,3.918]$, with
a base share of 0.89 among the outputs (replay table not printed).

\paragraph{Human-corrected yields and quota rounding.}
The human judge audit (\cref{supp:partA}) used clips of the \method experiments, not of these scenes. There people read an outcome in 41\% of the frames the judge
discards, with a 95\% interval of 26--58\%. If the same held here, every yield-based \cost would fall by the factor
$v/(v+h(1-v))$, for validity $v$ and recovered share $h$. On the six development scenes this factor averages 0.78, or
0.71--0.84 over the interval of $h$, so \letacbound, 2.45, would be about 1.9, or 1.7--2.1. The \cost of correct
frequencies would fall too, since the same judge labels the prompted clips; the corrected costs are an extrapolation, not a
measurement. On these scenes every target rate is a multiple of a quarter, so the largest-remainder quotas for 24
outputs equal the targets exactly and exact methods have no quota error.

\paragraph{Replay protocol.}
The replay reuses generated, judged clips of the six development scenes: $N=24$ outputs per request, exact quota filling,
base clips split by seed parity into an output stream (even seeds) and a held-out reference of each outcome (odd seeds, not
output). The replay code was written with language-model assistance and then audited by two further automated
(language-model) review passes; the audit and its fixes are in the released code.

\subsection{Previews and the \cost}
\label{supp:previews}
On \nano the outcome is largely settled by steps 8--12 of 25: handing the prompt back to the base prompt after step 12,
10 or 8 keeps 91, 81 and 60\% of the outcome prompt's effect on the outcome, and re-noised clips keep their outcome from
about the same steps (\cref{fig:commit-look}). By \mcref{thm:prices}(b), an exact procedure saves nothing while a preview
can still end in the costliest outcome; otherwise it saves at most the finishing steps of the draws it rejects.

\paragraph{Search-based samplers.}\label{supp:search} Three samplers that search among the model's own trajectories
instead of steering them were tried on \nano under earlier settings, before the protocol of \cref{supp:steer}; none was
compared with \method at equal \cost on the pairs of \mcref{sec:experiments}. \emph{Initial-noise selection}: linear
probes on the initial noise were tried as readers of the outcome (\cref{tab:negative}). \emph{Preview
gating} (PREREG\_PROBESEL2, registered): on \nano card draws, black wanted, 16 draws per output ran to step 15 of 25, a
probe on the sampler state picked one in proportion to its estimated weight $w$, and only that one was finished, 10
generations per output. These clips were judged by one call of glm-5.3-flash before its provider was fixed. Black rose
from 6.2\% to 9.4\% of valid clips, one-sided permutation $p=0.18$, against 19\% simulated on the pools, and the kept red
clips were told from base red clips, $\Delta$AUC 0.07, $q=0.04$: the selection preferred clearly shown cards, a
\fibershift by selection alone. A first test on two benchmark scenes (PREREG\_PROBESEL) could detect nothing, as its
fresh base clips were already near the target. \emph{Twisted sequential Monte Carlo}~\cite{wu2023practical,singhal2025fk}
(exploratory): on a \nano bottle spin with four outcomes and a uniform target, 16 particles were twisted by a latent
outcome probe and resampled at five steps between 6 and 14 of 25; each output cost about ten times a base generation.
The clips of the noise probes and of the twisted sampler were judged only by the registered judge and not judged again,
so their outcome numbers are not reported. Preview gating selects among base
draws, so by \mcref{thm:m-costs} an exact version saves at most the finishing steps of the draws it rejects; the twisted
sampler is not covered by that bound. \method instead changes each draw, and only while the outcome is decided.

\subsection{\Cost table per scene}
\label{supp:cost-costs}

The code package gives both costs for all 26 \nano scenes, computed from all 6{,}659 judged base clips (48--777 per
scene). $\Mbase$ (Jeffreys
plug-in) has median 3.57 (IQR 2.26--7.36); three scenes have no valid base clip (A-10, A18, A23) and are counted
as unbounded. On the 8 scenes with validity below 0.25 the bounded values are 5.3--49.5, and the median with the
unbounded scenes is 32.5; A-01's 49.5 is driven by the prior (one outcome never seen) and A19 is 15.6 (4 red
clips in 278). The \cost of correct frequencies, $\Cstar$, the linear program over the base prompt and the outcome prompts, has
median 1.53 (IQR 1.23--2.13) and is bounded on every scene. Per scene, $\Mbase/\Cstar$ has median 2.29 (IQR
1.61--4.57) over 26 scenes; it is 3.96--11.3 on the scenes with $\Mbase\geq10$, and its median is 9.3 on
the low-validity scenes. Inclusion and convention variants move the median $\Mbase$ within 3.35--4.13 and the median
$\Cstar$ within 1.49--1.53. The raw plug-in of \letacbound factors as $\Mbase=(1/v)\times\max_y\mustar(y)/\qz(y)$, a validity part
and an outcome-imbalance part; the validity part is the larger factor in 20 of the 22 scenes where the raw \cost is
finite, the exceptions being A20 and ball. With Jeffreys plug-ins the identity
$\log\Mbase=\log(1/v)+\log\max_y\mustar(y)/\qz(y)$, with $v=\sum_y\Az(y)$ and $\qz=\Az/v$ from the posterior-mean yields,
holds exactly on all 26 scenes; the validity part is a median 75\% of $\log\Mbase$ over the 23 bounded scenes (IQR
63--84\%), and it is the larger factor in 21 of them, the exceptions again A20 and ball. This is the count behind ``most
scenes'' in the main text, with validity as the judge reads it. If validity is instead corrected toward people's judgments by the human
audit, people reading an outcome in 41\% of the frames the judge discards, validity stays the larger factor in 16 of
the 23 bounded scenes with the Jeffreys plug-ins, and in 15 of the 22 finite scenes with the raw plug-ins.
The split column of the
per-scene \cost table in the code package is the raw one, so its product is the raw \cost, not the Jeffreys value in
the column next to it (ball: $1.33\times1.89=2.53$ against 2.50).
Rare outcomes are also the hardest to audit: a 16-clip reference for outcome $y$ takes
$16/\Az(y)$ base generations.

\section{Judges and human study}
\label{supp:judges}

\subsection{Judges and their reliability}
\label{supp:judge-reliability}

The selector judge $\J$ is glm-5.3-flash; the second judge $\Jtwo$ is claude-opus-5.5, with the same prompts.

\paragraph{Which judge labels which analysis.}\label{supp:judges-used}
$\J$ is called through one provider, fixed from 2026-10-19. All \method experiments and PREREG\_REPL2 to REPL4 take one
call per clip, the latter two with $\Jtwo$ as second judge; the analyses behind \mcref{sec:prices} take the majority of
three calls; E7's registered run, PREREG\_PROBESEL and PROBESEL2 took one call before the provider was fixed. A clip
whose three calls all failed, or whose answer could not be parsed, is missing, never invalid.
We registered gemini-3.8-flash as the judge; from 2026-10-13 it refused every request. The clips it had judged were
judged again with three pinned calls of glm-5.3-flash, which on 548 clips judged by both before the switch had agreed
with it on validity in 86.7\% and on the outcome in 99.0\% of the clips both called valid, and each frozen analysis was
rerun on the majority label (PREREG\_ADDED, Deviation J, scope note~4); scope note~5 limits this supplement to
glm-5.3-flash's numbers (\cref{supp:prereg-judges}). Apart from this agreement, every judge label behind a number here is glm-5.3-flash's, or $\Jtwo$'s where stated; tests whose clips only
the registered judge read, and that were not judged again, keep their verdict without numbers (\cref{tab:prereg-overview,tab:negative}).
P2 and P8 of the guidance sweep are supported with glm-5.3-flash but were not detected with the registered judge.
W4 of E7 holds only with the labels of its registered run (\cref{tab:judges-both}).
People agree with $\J$'s outcome on 59 of 60 frames of the \method experiments (\cref{supp:partA}). For A-09 and A25 the
judges see the first and the last frame, because the last frame alone does not show the starting state.

\paragraph{Test--retest of $\J$.}
500 judged frames, stratified over 26 \nano scenes and over base and prompted arms, were judged with three pinned calls
each. On the 421 frames where no call failed, Fleiss' kappa is 0.800 and all three calls agree on 0.786 of them;
validity flips between two calls in 12.5\% of pairs, and the outcome in 4.5\% among frames valid in both. Validity is
the noisy part.

\begin{table*}[!t]
\centering
\scriptsize
\setlength{\tabcolsep}{3pt}
\begin{tabular*}{\textwidth}{@{\extracolsep{\fill}}l l l@{}}
\toprule
Analysis & value & verdict \\
\midrule
\multicolumn{3}{@{}l}{\textit{Part 1: census}} \\
A20 left/middle/right, symmetry test & 72/229/184, $p$ 2e-12 &  \\
A-06 left/middle/right, symmetry test & 91/211/170, $p$ 1e-6 &  \\
\midrule
\multicolumn{3}{@{}l}{\textit{Part 1: guidance sweep}} \\
P1 the clips of each outcome narrow, log dispersion ratio CFG 9/3 & +0.124 [$-$0.180, +0.428] & n/d \\
P2 judge-scored validity rises & +0.196 [+0.003, +0.390] & yes$^{*}$ \\
P3 A-05 invalid share falls &  & n/d \\
P4 A-05 midpoint share falls &  & n/d \\
P5 shift along the prompt direction & +0.357 [$-$0.154, +0.868] & n/d \\
P6 second judge confirms more & +0.034 [$-$0.039, +0.107] & n/d \\
P7 majority share grows & +0.035 [$-$0.072, +0.142] & n/d \\
P8 prompt effect grows with guidance & +0.658, one-sided lower +0.081, 6 of 6 & yes$^{*}$ \\
\midrule
\multicolumn{3}{@{}l}{\textit{Part 2: registered cross-model}} \\
H1 \nano, reference run & $R$ 1.025 [0.968, 1.083] & yes \\
H1 \wan & $R$ 1.196 [0.353, 2.040] & no \\
H1 \sana & $R$ 1.027 [0.785, 1.270] & yes \\
H2 \wan, color & $T$ +0.404 [+0.305, +0.503], 6 cells & yes$^{\dagger}$ \\
H2-content \wan, gray & $T$ +0.371 [+0.167, +0.575], 6 cells & yes \\
H2 \sana, color & $T$ +0.482 [+0.432, +0.532], 4 cells & undec. \\
H2-content \sana, gray & $T$ +0.486 [+0.482, +0.490], 4 cells & undec. \\
\midrule
\multicolumn{3}{@{}l}{\textit{Part 2: paraphrase band}} \\
outcome prompt beyond the wording band, color & $\Delta$ +0.166 [+0.132, +0.200] & yes \\
the same, gray & $\Delta$ +0.166 [+0.111, +0.220] & yes \\
\midrule
\multicolumn{3}{@{}l}{\textit{Part 2: consequences}} \\
motion readouts separate, \nano, outcome prompts & $T$ +0.225 [+0.083, +0.356] & yes \\
motion readouts separate, \nano, hand-back & $T$ +0.141 [+0.024, +0.246] & yes \\
motion readouts separate, \wan & $T$ +0.210 [+0.045, +0.374] & yes \\
motion readouts separate, commercial, pooled & $T$ +0.200 [+0.078, +0.379] & yes \\
simulator bias, \nano &  & biased \\
simulator bias, \wan &  & not biased \\
simulator bias, commercial &  & biased \\
\midrule
\multicolumn{3}{@{}l}{\textit{Part 2: E7, adapters}} \\
W2 base guidance 1 to 6 narrows the clips of each outcome & ratio 0.545 & yes \\
W1 method A does not narrow at CFG 1 &  & yes \\
W1b label adapter does not narrow at CFG 1 &  & yes \\
W3 method A responds to guidance like the base &  & yes \\
W3b label adapter responds like the base &  & yes \\
W4 shared-adapter outcome shift does not change with $s$ &  & n/d$^{*}$ \\
W5 label-adapter outcome shift grows with $s$ &  & yes \\
R6 label adapters narrow the clips of each outcome at CFG 6 &  & yes \\
\bottomrule
\end{tabular*}
\caption{\textbf{Registered tests, analysis by analysis.} Each frozen analysis, run on the majority of three pinned calls
of the judge. $T$: $\Delta$AUC, the two-sample test's AUC minus the mean of its permutation null. Verdicts: yes, supported; no, not supported; n/d, not detected; undec., undecidable.
$^{\dagger}$A/A flag: a base-against-base interval excludes 0.
$^{*}$Not the verdict of the analysis's registered run: P2 and P8 were not detected with the registered judge
(\cref{supp:judges-used}); W4 held in E7's registered run, which used one glm-5.3-flash call without a fixed provider.
Intervals are 95\% $t$ intervals unless stated.}
\label{tab:judges-both}\label{tab:registered}\label{tab:models}
\end{table*}
\begin{table*}[!t]
\centering
\scriptsize
\setlength{\tabcolsep}{3pt}
\begin{tabular*}{\textwidth}{@{\extracolsep{\fill}}l l l@{}}
\toprule
Analysis & value & verdict \\
\midrule
\multicolumn{3}{@{}l}{\textit{Part 2: commercial models}} \\
pooled \fibershift, color & $T$ +0.362 [+0.283, +0.418], 9 cells & yes \\
pooled \fibershift, gray & $T$ +0.343 [+0.240, +0.429], 9 cells & yes \\
H2 Seedance 2.0, color & $T$ +0.310 [+0.132, +0.458], 4 cells & yes$^{\dagger}$ \\
H2-content Seedance 2.0, gray & $T$ +0.268 [$-$0.021, +0.521], 4 cells & no \\
H1 Seedance 2.0 & $R$ 1.057 [0.810, 1.305] & yes \\
H2 Veo 3.1 Fast, color & $T$ +0.414 no interval, 1 cell & undec.$^{\dagger}$ \\
H2-content Veo 3.1 Fast, gray & $T$ +0.391 no interval, 1 cell & undec.$^{\dagger}$ \\
H1 Veo 3.1 Fast & $R$ 1.783 [$-$1.587, 5.154] & no \\
H2 Kling 3.0, color & $T$ +0.401 [+0.246, +0.524], 4 cells & yes \\
H2-content Kling 3.0, gray & $T$ +0.406 [+0.348, +0.454], 4 cells & yes \\
H1 Kling 3.0 & $R$ 1.015 [0.953, 1.077] & yes \\
\midrule
\multicolumn{3}{@{}l}{\textit{Part 2: replay, six development scenes; \cost and two-sample AUC}} \\
rejection sampling & 2.45 per output; AUC 0.483 [0.455, 0.512] &  \\
outcome prompts, exact counts & 1.34 per output; AUC 0.694 [0.558, 0.831] &  \\
the same with half base clips & 1.58 per output; AUC 0.580 [0.524, 0.635] &  \\
hand-back at step 10, exact counts & 1.48 per output; AUC 0.645 [0.596, 0.694] &  \\
\midrule
\multicolumn{3}{@{}l}{\textit{Part 2: costs}} \\
\letacbound, 26 scenes & median 3.57 &  \\
\cost of correct frequencies & median 1.53 &  \\
ratio of the two & median 2.29 &  \\
\midrule
\multicolumn{3}{@{}l}{\textit{Protocol}} \\
judge test--retest & kappa 0.800, three votes &  \\
\bottomrule
\end{tabular*}
\caption{\textbf{Registered tests, analysis by analysis: commercial models, replay, costs and the judge itself.} As in
\cref{tab:judges-both}. Verdicts: yes, supported; no, not supported; n/d, not detected; undec., undecidable.
$^{\dagger}$A/A flag: a base-against-base interval excludes 0. Intervals are 95\% $t$ intervals.}
\label{tab:judges-both2}
\end{table*}

\begin{table}[t]
\centering
\scriptsize
\setlength{\tabcolsep}{3pt}
\begin{tabular*}{\linewidth}{@{\extracolsep{\fill}}l l@{}}
\toprule
fix or control & AUC, cells at $p\leq.05$ \\
\midrule
\multicolumn{2}{@{}l}{\textit{server frames}} \\
outcome prompt, 14 cells & 0.807 [0.742, 0.861], 14/14 \\
base against base & 0.485 [0.430, 0.526], 0/14 \\
hand-back after step 12 & 0.714 [0.617, 0.811] \\
hand-back after step 10 & 0.677 [0.602, 0.752] \\
hand-back after step 8 & 0.640 [0.518, 0.757] \\
outcome prompt, nine further scenes & 0.690 [0.578, 0.819], 9/18 \\
label adapters: cells told from base & 18/18 card, 15/15 Galton \\
label adapters: median dispersion ratio & 0.824 card, 0.741 Galton \\
\midrule
\multicolumn{2}{@{}l}{\textit{previews}} \\
outcome prompt, gray equalized frames & 0.783 [0.703, 0.849], 13/14 \\
outcome prompt, color statistics & 0.782 [0.660, 0.918] \\
outcome prompt, ten further feature sets & 0.758--0.906 \\
neutral sentence & 0.484 [0.440, 0.529] \\
paraphrase of the base prompt & 0.633 [0.545, 0.742] \\
restart only & 0.462 [0.387, 0.576] \\
\bottomrule
\end{tabular*}
\caption{\textbf{How far each fix moves the clips on the development scenes.} AUC of a fix's clips against base clips of
the same outcome, mean over cells with a 95\% $t$ interval over scenes, and cells at $p\leq.05$. Preview features are
rebuilt from saved frames, most of them JPEG-compacted.}
\label{tab:e0-judges}
\end{table}

\begin{table}[t]
\centering
\scriptsize
\setlength{\tabcolsep}{1.5pt}
\setlength{\aboverulesep}{0.4ex}\setlength{\belowrulesep}{0.65ex}
\begin{tabular*}{\linewidth}{@{\extracolsep{\fill}}l r c c c@{}}
\toprule
\textbf{Judge $\J$, read again} & $n$ & all agree & validity flips & outcome flips \\
\midrule
Same frames, 3 pinned calls$^{a}$ & 421 & 0.786 & 12.5\% & 4.5\% \\
Regenerated clips, re-judged & 2{,}492 & 0.869 & 9.1\% & 0.8\%$^{b}$ \\
\midrule
\textbf{$\Jtwo$ on clips $\J$ accepts} & $n$ & confirms$^{c}$ & rejects & agrees$^{d}$ \\
\midrule
Base prompt & 1{,}605 & 0.826 & 18.8\% & 0.992 \\
Outcome prompt & 439 & 0.917 & 7.7\% & 0.998 \\
PAWBench outcome prompt & 388 & 0.840 & 13.7\% & 1.000 \\
Hand-back at step 10 & 374 & 0.886 & 9.9\% & 0.997 \\
Guidance, CFG 9 $-$ CFG 3$^{e}$ & & $+$0.034 & $-$0.028 & $+$0.008 \\
\midrule
Human audit$^{f}$ & 98 & \multicolumn{3}{c}{59 of 60 agree; kappa 0.53} \\
\bottomrule
\end{tabular*}
\par\vspace{2pt}
\begin{minipage}{\linewidth}\scriptsize
$\J$: glm-5.3-flash. $\Jtwo$: claude-opus-5.5.
$^{a}$500 frames; 79 with a failed call left out. Fleiss' kappa 0.800.
$^{b}$12 of 1{,}586.
$^{c}$Mean over 14 cells, six development scenes; pooled over the $n$ clips: 0.805, 0.920, 0.863, 0.898.
$^{d}$If both call the clip valid.
$^{e}$Rejection: $t$ interval [$-$0.108, $+$0.052]; the second judge read only part of the sweep's clips.
$^{f}$Judge audit by people: frames of the \method experiments; \cref{supp:partA}.
\end{minipage}
\caption{\textbf{Judges: reliability, and what a second judge sees.} Outcome labels are stable, validity is noisy;
the second judge agrees on outcomes but rejects more base than outcome-prompted clips.}
\label{tab:judges}
\end{table}
\subsection{Second judge and the transfer test}
\label{supp:transfer}

On base clips, $\Jtwo$ confirms $\J$'s outcome label in 82.6\% of cases (mean over cells), the precision that exact,
base-only outputs inherit (\mcref{prop:eval}(d)). On clips of the full outcome prompts the confirmation is higher, by
$+0.091$ $[+0.010,+0.186]$, and on hand-back clips by $+0.060$ $[+0.005,+0.128]$; on clips of PAWBench's own outcome
prompts it is $+0.014$ $[-0.050,+0.054]$ (14 cells, scene-clustered intervals). Decomposed, the gap is mostly a validity
effect: among clips $\J$ accepts, $\Jtwo$ calls invalid or ambiguous 18.8\% of base clips ($n=1{,}605$), 7.7\% of
full-prompt clips ($n=439$), 13.7\% of clips of PAWBench's prompts ($n=388$) and 9.9\% of hand-back clips ($n=374$),
while among clips both judges call valid, outcome agreement is 0.992 (base) against 0.997--1.000 (prompted arms). Under
$\Jtwo$, label-corrected steering therefore looks better calibrated than exact rejection from the base: the per-scene TV
between the steered outputs' $\Jtwo$ law and the exact prediction $\sum_y\mustar(y)\Pz(\Jtwo\given\J=y)$ is
0.022--0.286, largest on A-05. For base-only quota filling the gap is zero by construction (\mcref{prop:eval}(d)), not
by measurement. Whether the rejected base clips are invalid or merely atypical is decided by the human judge audit
(\cref{supp:partA}).

\subsection{Judge audit by people}
\label{supp:partA}\label{supp:partB}

Frozen before any response (\texttt{hstudy/build\_final.py}, \texttt{final\_analyze.py}, SHA-256 in
\texttt{hstudy/final\_freeze.sha256}). Frames of six cells of the \method experiments: \wan, \cogx and \hunyuan cards,
\wan urn, \sana and \cogx marbles; four annotation sessions, all by members of the author team.

\paragraph{Judge audit.} Each annotator labeled about 25 last frames exactly as the judge saw them, 98 ratings in all.
Where both give an outcome, people agree with the judge on 59 of 60; two annotators rating the same frame agree on
93\%. People read an outcome in 91\% of the frames the judge accepts and in 41\% of those it discards, a validity kappa
of 0.53: the judge is stricter than people, never different on the outcome.

\subsection{Annotators}
\label{supp:consent}

All human labels in this supplement, those of the judge audit and of the earlier discrimination round
(\cref{supp:prereg}), were made by members of the author team; no data about other people were collected. The
annotators are therefore not naive viewers.

\section{Metrics and noise}
\label{supp:metrics}

\subsection{The repaired two-sample test}
\label{supp:metric-def}

Input: the last frame at full frame, re-encoded identically for all arms (JPEG quality 90 round trip) and resized to
$392\times224$ (bicubic). Features: DINOv2-small CLS, with mean-patch as a check (it shows a slight batch effect, so CLS is
primary); the main features differ from the DINOv2 ViT-L/14 recommended for image evaluation~\cite{stein2023exposing}, and
DINOv2-L gives 0.784 (13 of 14 cells, \cref{tab:features}). Score: a dual ridge classifier ($\lambda=10$) on features
standardized within the training fold; stratified 5-fold cross-validation repeated 5 times; classes equalized by
subsampling without replacement (5 redraws); AUC taken within folds only; each physical clip used at most once per
comparison, with bootstrap copies kept in one fold. Cell AUC: mean of 5 independent metric runs (Monte Carlo SE
0.004--0.02). Null: one run tested against single-run null replicates built by the identical procedure (1000 permutations
for the primary features). $\Delta$AUC is the cell AUC minus the mean of this null, written $T$ in tables; 0 means
the clips cannot be told apart, 0.5 that they always are. Cross-cell entries: mean over cells with a $t$ interval over scene means (primary), and a
scene-clustered bootstrap only with at least 5 scenes. Per-cell intervals: logit-scale intervals from a 200-replicate joint
cell bootstrap.

\subsection{A/A, source and positive controls}
\label{supp:aa}

A/A (base clips of $y$, odd against even seeds): 0.485 $[0.430,0.526]$, 0 of 14 cells significant, cells 0.38--0.61.
Source controls (base clips from three generation batches against each other, 61 tests): 0.515 $[0.489,0.533]$, 0 of 61
significant. Across all feature sets, A/A is 0.464--0.526 with 0--2 of 14 cells significant and source controls are
0.499--0.528 with 0--11 of 61 (\cref{tab:features}). The gray-feature A/A is 0.526 $[0.482,0.562]$, and pixel A/A 0.523
(2 of 14). Positive control: 33-frame against 61-frame base clips of one scene give 0.852. In the leak-free frontier
design, the A/A at $b=1$ is 0.492 $[0.457,0.528]$.

\subsection{Scorability and the scenes \nano can complete}
\label{supp:scorability}

\begin{table}[t]
\centering
\small
\setlength{\tabcolsep}{4pt}
\begin{tabular*}{\linewidth}{@{\extracolsep{\fill}}l c c c c@{}}
\toprule
 & & valid & scenes never & scenes off \\
Model & scenes & clips & valid & the reference \\
\midrule
\nano & 29 & 41\% & 3 & 8 of 26 \\
\ltx & 29 & 16\% & 5 & 4 of 24 \\
\wan & 29 & 32\% & 4 & 9 of 25 \\
\cogx & 29 & 22\% & 5 & 2 of 24 \\
\sana & 29 & 24\% & 6 & 6 of 23 \\
\bottomrule
\end{tabular*}
\caption{\textbf{Base-model census} with 48 base clips per scene, 16 on most \cogx and \sana scenes. Valid: the action completes
and the outcome can be read. Off the reference: significant deviation among scenes with a valid clip. Excess errors with
intervals are in \scref{supp:scorability}.}
\label{tab:census}
\end{table}

\paragraph{Excess error.}
Excess error is CaliBench's finite-sample correction of the TV to $\mustar$,
$(\TV-\TV_{\mathrm{cal}})/(1-\TV_{\mathrm{cal}})$, with $\TV_{\mathrm{cal}}$ the expected TV of a calibrated model with
as many valid clips~\cite{sadeghi2026calibench}; it is negative when a scene is closer to $\mustar$ than sampling
noise alone would leave a calibrated model.

\paragraph{Full-bench census (\mcref{sec:p1-errors}, \mcref{tab:census}).}
\Cref{tab:census} gives the census; the census per scene is in the code package. Mean excess error over the scenes
with a valid clip, with a bootstrap interval over scenes: \nano 0.100 $[0.048,0.155]$ (26 scenes), \ltx 0.071
$[-0.028,0.173]$ (24), \wan 0.145 $[0.071,0.225]$ (25), \cogx 0.052 $[-0.064,0.182]$ (24) and \sana 0.097
$[0.015,0.187]$ (23).
\nano: mean validity 0.414 over 29 scenes, three without a valid clip, 23 with at least ten, and 8 of the 26 scenes
with a valid clip deviating from $\mustar$ in an exact test at $p<.05$, two of them scenes with a deterministic
reference, where a single clip of the impossible outcome rejects.
\ltx: mean validity 0.160, five scenes without a valid clip and four deviations among 24 scenes; its failure is
validity, which matches its selection result. On all judged base clips, A-11 has 10
left exits among 74 valid clips, and the three-bin scenes A20 and A-06 (reference .25/.5/.25) have 72/229/184 and
91/211/170 valid clips left/middle/right: left against right $p=2\times10^{-12}$ and $1\times10^{-6}$, middle shares
0.47 and 0.45, not amplified (\texttt{paper/figsrc/census/asymmetry\_tests.py}).

\section{Measurements behind the targets and costs}
\label{supp:moved}

\providecolor{fiberInk}{HTML}{1F1F1E}\providecolor{fiberMute}{HTML}{6B6A66}\providecolor{fiberGrid}{HTML}{D9D8D3}
\providecolor{fiberBand}{HTML}{E4E3DE}\providecolor{cAdapt}{HTML}{8BCF8B}
\providecommand{\fibertick}{\scriptsize}
\def\rulertop{9.7}

\pgfplotsset{p2style/.style={scale only axis, height=1.3in, axis x line*=bottom, axis y line*=left,
    axis line style={fiberMute, line width=0.4pt}, tick style={fiberMute, line width=0.4pt}, tick align=outside,
    major tick length=2pt, tick label style={font=\scriptsize, text=fiberInk}, label style={font=\scriptsize, text=fiberInk},
    title style={font=\small\bfseries, text=fiberInk, at={(rel axis cs:0,1)}, anchor=south west, inner xsep=0pt, inner ysep=4pt},
    grid style={fiberGrid, line width=0.3pt}, clip=false, table/col sep=comma}}
\newcommand{\conseqpanel}[5]{%
  \addplot[only marks, mark=none, draw=cPrompt, line width=0.6pt,
      error bars/.cd, x dir=both, x explicit, error bar style={cPrompt, line width=0.6pt}, error mark=none]
    table[x=#5, y expr=\thisrow{y}+#2, x error minus expr=\thisrow{#5}-\thisrow{#5_lo},
          x error plus expr=\thisrow{#5_hi}-\thisrow{#5}]{fig/data/conseq_fig_#1_full.csv};
  \addplot[only marks, mark=#3, mark size=#4, mark options={fill=white, draw=cPrompt, line width=0.6pt}]
    table[x=#5_ns, y expr=\thisrow{y}+#2]{fig/data/conseq_fig_#1_full.csv};
  \addplot[only marks, mark=#3, mark size=#4, mark options={fill=cPrompt, draw=cPrompt, line width=0.6pt}]
    table[x=#5_sig, y expr=\thisrow{y}+#2]{fig/data/conseq_fig_#1_full.csv};}
\begin{figure*}[t]
\centering
\includegraphics[width=\textwidth]{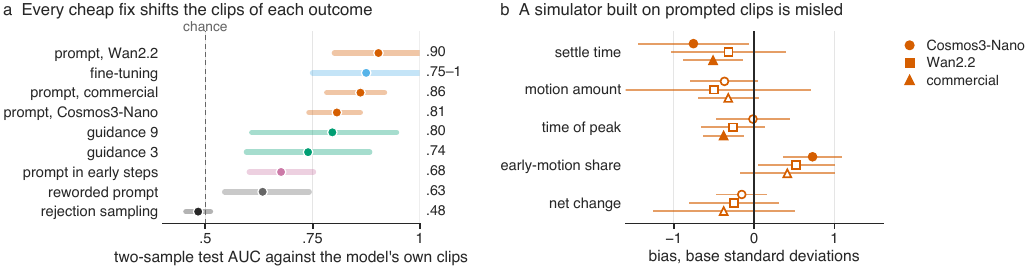}
\caption{\textbf{Every cheap fix shifts each outcome's clips; prompted clips mislead a simulator.}
\textbf{a}~Two-sample test AUC of a fix's clips against the model's own of the same outcome, 0.5 if
indistinguishable; scene means, 95\% intervals; fine-tuning: range over cells. \textbf{b}~Bias of five motion readouts when outcome prompts make the counts
exact, in base standard deviations; filled: significant after correction for five readouts.}
\label{fig:prices}\label{fig:ruler}\label{fig:levers}
\end{figure*}
\begin{table}[t]
\centering
\footnotesize
\setlength{\tabcolsep}{2.6pt}
\begin{tabular}{@{}l cc cc cc@{}}
\toprule
 & \multicolumn{2}{c}{before filling} & \multicolumn{2}{c}{change from own} & & \\
\cmidrule(lr){2-3}\cmidrule(lr){4-5}
 & rare & fairness & text & subject & & \\
cards & share & discrep. & align. & consist. & recall & coverage \\
\midrule
\csname @@input\endcsname fig/data/familiar_rows.tex
\bottomrule
\end{tabular}
\caption{\textbf{Text alignment and consistency barely move; recall and coverage show the prompt's clips leaving
the model's own range.} Means over the four card pairs. Fairness discrepancy: distance of the shares from a fair deck, 0 for every
fix after quota filling. Text alignment: CLIP score with the base prompt; subject consistency as in VBench. In
parentheses: pairs below the model's own range, of 4; per pair in \scref{tab:familiar-full}.}
\label{tab:dist}
\end{table}
\begin{figure}[t]
\centering
\includegraphics[width=\columnwidth]{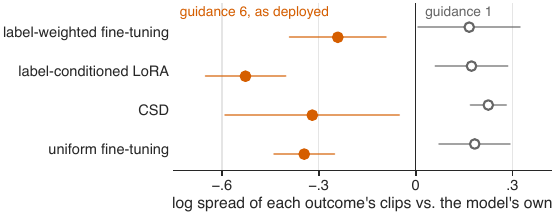}
\caption{\textbf{Fixes learned in the weights keep each outcome's spread without guidance and lose it with the guidance
used at inference.} Log ratio of the spread of each outcome's clips to the \basemodel's, card and bottle scenes, three
adapter seeds, 95\% intervals; open: guidance 1, filled: guidance 6. Label-weighted fine-tuning has $\Pdag$ of \jeffrule as
its optimum, \cref{prop:levers}(b).}
\label{fig:diag}
\end{figure}

\paragraph{Validity and the \outdist.} On \nano only 41\% of base clips over 29 scenes show the action completed with a
readable outcome, and three scenes never do; \wan, \ltx, \cogx and \sana reach 16 to 32\%, \cref{tab:census}. Where an
outcome is read, the \outdist is often not far off. Among the 26 \nano scenes with a valid clip, the excess total-variation
error averages 0.10, and 8 scenes deviate significantly from the reference; on \wan the error is 0.15, and 9 deviate.
Low validity is also what makes rejection sampling dear: $1/v$ is the larger factor of $\Mbase$ in 21 of the 23 \nano
scenes with a finite \cost, \cref{supp:cost-costs}.

\paragraph{Guidance does not explain the \outdist.} In a registered sweep on five \nano scenes, guidance 3 and 9 made more
clips valid but did not detectably sharpen the \outdist: the majority share moved by only 0.04, and the spread of clips
within an outcome did not shrink, which rules out a narrowing of more than 16\% with a test of limited power. Some errors
cannot come from sharpening a calibrated model at all: in scene A-11 every ball must exit right, yet 10 of 74 valid base
clips show it exiting left, and three-bin Galton boards come out lopsided rather than peaked, \cref{tab:scorecard}.

\paragraph{Correct frequencies with prompts.} The simplest exact recipe prompts for each outcome, mixes the prompts by
a small probe of how often each delivers its outcome, and fills per-outcome quotas in seed order. On the six development
scenes it gives correct frequencies for 1.34 generations per output, against 1.32 for re-rolling invalid clips alone,
and passes its registered test. On \wan it fails, at 1.20 times re-rolling, because on one scene the outcome prompts do
not steer.

\paragraph{The \fibershift of cheap fixes, in full.} Outcome-prompted clips are told from base clips of the same
outcome with AUC 0.81 on \nano, in 14 of 14 cells, against 0.49 for two base batches, and with 0.78 on gray frames,
\cref{fig:prices}a. A neutral added sentence of the same length leaves content features at 0.48, \cref{supp:controls}.
Switching back to the base prompt after 12, 10 or 8 of 25 steps lowers the AUC only to 0.71, 0.68 and 0.64; guidance 3
and 9 reach 0.74 and 0.80 against the default; label-conditioned fine-tuning is told apart in all 33 testable cells.
Registered tests find the shift on \wan, at a mean AUC of 0.90 over its three test scenes, on \hunyuan and on three
commercial models pooled, while \ltx and \cogx gave too few readable clips to test it. The \hunyuan test was registered
only after two earlier ones, one covering \hunyuan text-to-video, had failed to replicate the shift or to decide,
\cref{tab:prereg-overview,supp:later-repl}. By a registered test, five simple motion readouts per clip separate
prompted from base clips of the same outcome, but not two base batches; on \nano and the commercial models a simulator
built on prompted clips would misjudge how long things move by up to 0.75 standard deviations, \cref{fig:prices}b.
For card draws, text alignment and video consistency barely move under either the prompt or \method, while recall and
coverage show the prompt's clips leaving the model's own range, \cref{tab:dist}.
\section{Decision-window steering, \method: protocol and all numbers}
\label{supp:steer}

\paragraph{The \method update.}
At each sampling step the model's guided velocity is $v_\varnothing+g\,(v_c-v_\varnothing)$, with $v_c$ and
$v_\varnothing$ the velocities under the prompt and the negative prompt and $g$ the guidance scale. \method adds
$\lambda\,(v_{c+y}-v_c)$ in the steps before the window ends, where $v_{c+y}$ is the velocity with the outcome sentence
$y$ appended to the prompt. At $\lambda=1$ the added direction is the gradient of the model's implicit outcome
classifier $\log p(y\given x_t,c)$, by Bayes' rule as in classifier-free guidance~\cite{ho2022cfg}; an outcome prompt
amounts to $\lambda=g$ on every step. All runs use $\lambda=2$. Where the pipeline evaluates the two branches in one
batch, the conditional half is replaced by $v_c+(\lambda/g)(v_{c+y}-v_c)$, which gives the same update; where the
guidance scale varies per step (\cogx), $g$ is that step's scale. The before-after consistency of the outcome prompt is
$C=1-2T$, with $T$ the $\Delta$AUC of its clips against base clips of the same outcome.

\begin{figure}[t]
\centering
\includegraphics[width=\columnwidth]{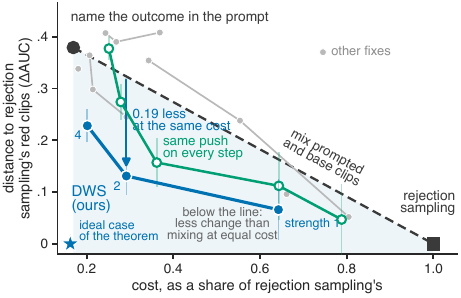}
\caption{\textbf{Against \rejsamp: \method's red clips are 0.19 closer to \rejsamp's than mixing, at the same
\cost.} Every fix on \wan cards, after quota filling. \Cost as a share of \rejsamp's, 6.8 generations per red card;
distance: $\Delta$AUC of the red clips against base red clips, which are \rejsamp's outputs, a lower bound on their
total variation, \cref{eq:auc-tv}. Star: the ideal case of \cref{thm:m-window}(b), \rejsamp's clips at 1.1
generations. Dashed: the \outprompt mixed with base clips. Blue: \method at strengths 4, 2 and 1; teal: the same push
on all 30 steps, strengths 4 to 0.5, 160 shared seeds; bars $\pm1$ standard error. Grey: the other fixes of
\cref{tab:all}, lines for three strengths; none is over 0.08 below the line. Numbers: \cref{tab:frontier-points}.}
\label{fig:wan-frontier}
\end{figure}

\paragraph{How the method was found.}
\method came out of an exploratory method search on \nano text-to-video cards and bottles, after other fixes had
failed registered tests (\cref{supp:prereg-negative}). On cards, adding the outcome term at $\lambda=2$ in steps 0--11
raised black from 8\% to 25\% of valid clips on 1{,}000 seeds, with about half the \fibershift of the outcome prompt,
and the shift grew with $\lambda$. The strength, twice the weight of the model's implicit outcome classifier, and the
window rule were fixed on 2026-10-21, when no other pair of \mcref{tab:steer} existed; neither was re-tuned later, and
the other strengths on \wan cards in \cref{fig:wan-frontier} are a sensitivity check. PREREG\_CWS (2026-10-09) had
registered a different windowed fix: the outcome prompt itself for the first 10 of 25 steps, then the base prompt, which
is the hand-back of \mcref{sec:p2-fibers}. Its primary test failed (registered judge only; not judged again,
\cref{supp:judges-used}), and the fix was dropped as registered. \method differs in two ways: it
keeps the base prompt and sampler on every step and adds a term of fixed small strength, and its window ends where the
outcome commits. Its full-guidance counterpart in the same window is compared below (\cref{tab:steer-window-nano}).

\paragraph{Judge and features.}
Every clip of the \method experiments is labeled by one vote of z-ai/glm-5.3-flash pinned to one provider (\cref{supp:judges-used});
two-sample tests use the last frame's DINOv2-S CLS feature, color and gray, with folds and the permutation null grouped by
seed, a correction made after paired arms were found to inflate the unpaired statistic. Both sides of every two-sample
test are subsampled to the same number of clips $m$, the smaller of the two sets, so the two tests behind an equal-\cost
advantage, \method's and the prompt's, each against base clips of the same outcome, rest on the same number of clips per
side only when their $m$ agree, as on \wan and \cogx cards with 133 and 57. On the other two card pairs they differ,
94 clips for \method against 70 for the prompt on \hunyuan cards and 100 against 121 on \nano cards, and setting $m$ to
the smaller value for both arms changes the advantage from 0.208 to 0.192 and from 0.140 to 0.136, changes of the size
of the variation between runs: a rerun at the unequal $m$ gives 0.198 and 0.132. On most other pairs of
\mcref{tab:steer} the two $m$ differ as well, some by a factor of two or more, and were not recomputed.

\paragraph{Base clips against base clips.}
The two-sample test compares a fix's clips with base clips generated in other batches and judged on other days, so we read
the new base batches of the extended card scenes against the earlier ones with the same test (exploratory). \wan cards,
the second base batch against the regenerated first: red $T=0.12$ (s.e.\ 0.07, $p=.03$) on color and 0.10 (0.08) on
gray, black 0.02 (0.04) and 0.05 (0.04). \cogx cards, the new batch against the first two: red $-0.06$ (0.12) and
$-0.09$ (0.12), black 0.10 (0.06, $p=.01$) and 0.10 (0.05). \nano cards: red 0.02 (0.02) and $-0.01$ (0.02), black 0.14
(0.09, $p=.02$) and 0.13 (0.08). \hunyuan cards: red 0.00 (0.04) and 0.02 (0.04), black $-0.01$ (0.09) and $-0.03$ (0.10). Two batches of base clips of
one model can thus differ by up to about 0.14 in a cell,
most in cells with few clips: the three differences beyond their null are on 86 against 35, 79 against 54 and 185
against 91 clips, while in cells of several hundred clips, \nano red, \wan black and \hunyuan red, the batches differ
by at most 0.02. Values of that size, among them several of \method's own, are within this batch
variation, which the standard errors of \mcref{tab:steer} do not include; the equal-\cost comparisons subtract two arms
read against the same reference and are less affected.
\paragraph{Measured mixtures.} The equal-\cost comparison mixes the outcome prompt's clips with base clips and uses
$T_{\mathrm{mix}}=(1-b)\,T_{\mathrm{prompt}}$. On the four card pairs we also measured it (exploratory, fixed before
computing): base clips of the rare outcome split by seed parity into a reference half and a held-out half, the prompt's
and \method's clips read against the reference half, and ten mixtures with the share $b$ of held-out base clips read the
same way. \Cref{tab:mix-check} shows that measured mixtures lie within 0.04 of the line, on average slightly below it,
so the interpolation does not inflate \method's advantage; on \nano cards the measured advantage is small. Numbers:
\texttt{paper/figsrc/steer/mix\_check.py}.

\begin{table*}[h]
\centering
\footnotesize
\setlength{\tabcolsep}{5pt}
\begin{tabular}{@{}l c c ccc ccc@{}}
\toprule
 & & & \multicolumn{3}{c}{color} & \multicolumn{3}{c}{gray} \\
\cmidrule(lr){4-6}\cmidrule(lr){7-9}
pair & $b$ & prompt & mix, measured & mix, line & \method & mix, measured & mix, line & \method \\
\midrule
\csname @@input\endcsname fig/data/mix_check_rows.tex
\bottomrule
\end{tabular}
\caption{\textbf{Measured mixtures lie on the mixing line.} $\Delta$AUC against the reference half of the base clips of
the rare outcome; mix: the outcome prompt with the share $b$ of held-out base clips, measured as the mean of ten draws,
or by the line $(1-b)\,T_{\mathrm{prompt}}$.}
\label{tab:mix-check}
\end{table*}

\paragraph{Shift frame by frame.} Is the last-frame shift on card scenes only the drawn card? On the four card pairs
we read the rare outcome's clips against base clips of that outcome on the first frame, before the draw, on the frames
at 25\% and 50\% of the clip and on the last frame (exploratory, fixed before computing, colour DINOv2-S CLS).
\Cref{tab:frame-check} shows that the outcome prompt's clips differ from the first frame on, so the prompt redraws the
scene; \method's stay near 0 on \hunyuan and \nano cards, not on \cogx cards. Numbers:
\texttt{paper/figsrc/steer/frame\_check.py}.

\begin{table*}[h]
\centering
\footnotesize
\setlength{\tabcolsep}{6pt}
\begin{tabular}{@{}l cc cc cc cc@{}}
\toprule
 & \multicolumn{2}{c}{first frame} & \multicolumn{2}{c}{25\%} & \multicolumn{2}{c}{50\%} & \multicolumn{2}{c}{last frame} \\
\cmidrule(lr){2-3}\cmidrule(lr){4-5}\cmidrule(lr){6-7}\cmidrule(lr){8-9}
cards & \method & prompt & \method & prompt & \method & prompt & \method & prompt \\
\midrule
\csname @@input\endcsname fig/data/frame_check_rows.tex
\bottomrule
\end{tabular}
\caption{\textbf{The outcome prompt changes the clips from the first frame, before the card is drawn.} $\Delta$AUC of
the rare outcome's clips against base clips of that outcome, colour features.}
\label{tab:frame-check}
\end{table*}

\paragraph{The outcome read before the draw, in corrected data.} What does a \fibershift \cost a user? A corrected
dataset holds each outcome at its target share. If a fix changes the scene along with the outcome, the outcome can be
read from frames before it happens, a shortcut that a model trained or evaluated on these clips can pick up. On the
four card pairs we built the corrected dataset of each fix with both outcomes at one half and read the target outcome's
clips against the other outcome's with the same two-sample test, color features, on the first frame, before the card is
drawn, and on the frame at 25\%; we call its $\Delta$AUC the leakage. The five datasets are the base, both outcomes from
base clips, which is rejection sampling; the outcome prompt, its clips for the target and base clips for the other
outcome; the prompt mixed to \method's \cost, with the share $b$ of \cref{tab:mix-check} of the target's clips taken
from base clips, averaged over five mixture draws; the earlier scheme, \method with every quota from steered draws; and
\method, \mcref{alg:steer}, with the target's clips from steered draws and the other outcome's from base draws. Within a
pair every dataset has the same number of clips per side, that of the smallest set. The reference is the base, not
zero: the base model's own clips already let the test predict the outcome from the first frame to some degree, with
leakage from 0.01 on \hunyuan cards to 0.43 on \nano cards, and rejection sampling keeps that, so a fix that leaves
the scene alone should match the base. \Cref{tab:leakage} gives every cell. At \method's \cost the mixed prompt leaks more than the base on \wan,
\cogx and \hunyuan cards and \method less so; on \nano cards both stay near the base, and on \wan cards \method
even leaks less than the base, by 0.055. On \cogx cards the steered draws give only 11 black clips, so the earlier
scheme is read at 11 clips per side there and is not reliable. This analysis was planned when the other
results of this section were known, and is exploratory. Its plan
and three predictions were logged before computing, and two of them failed as written: we predicted that the base leaks
at most 0.05 on every pair, yet the base itself leaks, and that \method stays within 0.05 of the base on at least three
of the four pairs, which holds on only two under either scheme. The third, that the mixed prompt leaks at least 0.10 more
than the base on \wan, \cogx and \hunyuan cards, held on two, with \wan cards short at 0.09. Datasets that take the two
outcomes from different batches, the prompt, the mixed prompt and \method, carry any batch difference into the
leakage, as in the base-against-base reading above; \method and the mixed prompt share this, so the comparison
between them is fair. Numbers: \texttt{paper/figsrc/steer/leakage.py}, \texttt{tab\_leakage.py}.

\begin{table*}[h]
\centering
\footnotesize
\setlength{\tabcolsep}{3pt}
\begin{tabular}{@{}l c ccccc ccccc@{}}
\toprule
 & & \multicolumn{5}{c}{first frame, before the draw} & \multicolumn{5}{c}{frame at 25\%} \\
\cmidrule(lr){3-7}\cmidrule(lr){8-12}
 & clips & & outcome & prompt & \method, all & \method, & & outcome & prompt & \method, all & \method, \\
cards & per side & base & prompt & mixed & steered & Alg.~1 & base & prompt & mixed & steered & Alg.~1 \\
\midrule
\csname @@input\endcsname fig/data/leakage_rows.tex
\bottomrule
\end{tabular}
\caption{\textbf{Corrected to \method's \cost, the prompt's data reveal the outcome before the draw more than the base
model's own clips do on three of the four card pairs, and \method's stay closer to the base.} On the first frame, the
prompt mixed to \method's \cost leaks more than the base by 0.09 to 0.19 on \wan, \cogx and \hunyuan cards, \method by at most 0.08 on every pair under
either scheme, and on \nano cards the mixed prompt and both \method datasets are within 0.03 of the base. At 25\% of the
clip the mixed prompt leaks more than \method by 0.08 to 0.10 on \wan cards and by 0.03, within one standard error, on
\hunyuan cards, while on \cogx cards \method leaks about as much as the mixed prompt, 0.14 above the base.
Cells: $\Delta$AUC and its standard error, the target outcome's clips against the other outcome's in each fix's
corrected dataset with both outcomes at one half; clips per side are the same for every dataset of a pair. Base:
rejection sampling. Prompt mixed: the outcome prompt mixed with base clips to \method's \cost, mean of five mixture
draws. All steered: the earlier scheme, both outcomes from steered draws. Alg.~1: \method as in \mcref{alg:steer},
steered draws for the target outcome, base draws for the other. $^{\ast}$The steered draws give only 11 clips of the
other outcome on \cogx cards, so this cell of the earlier scheme rests on 11 clips per side and is not reliable.}
\label{tab:leakage}
\end{table*}

\paragraph{A model trained on corrected data.}\label{supp:downstream} Does this leakage mislead a model trained on a
corrected dataset? We posed the task a simulator user faces, predicting a card draw's outcome from its first frame,
before the card is drawn. On each of the four card pairs and each of 50 random splits, half of the base clips of the
target outcome and as many base clips of the other outcome were held out as a test set of real draws. Each fix gave a
training set of $m$ clips per side, $m$ the base clips of the target outcome left for training, with the other
outcome's clips from the remaining base clips: the base, which is rejection sampling; the outcome prompt; the prompt
mixed to \method's \cost; and \method, \mcref{alg:steer}. The predictor is logistic regression with an L2 penalty on the
first-frame features above, its penalty chosen by five-fold cross-validation on the training set alone.
\Cref{tab:downstream} gives its AUC on the real draws; how much it overrates itself, its cross-validated AUC on its own
training data minus its AUC on the real draws; and its log-loss on the real draws minus that of the predictor trained
on base clips.

From every training set the predictor ranks real draws about equally well, within 0.06 of the base-trained one. The
difference is in what it believes. Trained on the prompt's data, it overrates itself by 0.13, 0.21 and 0.31 on \wan,
\cogx and \hunyuan cards, and its log-loss on real draws is higher by 0.08, 0.23 and 0.38; mixed to \method's \cost,
by 0.10, 0.17 and 0.08 and 0.05, 0.14 and 0.01; trained on \method's data, by $-0.06$, 0.03 and $-0.01$ and 0.00,
0.04 and $-0.01$. The base-trained predictor slightly underrates itself, since cross-validation fits on fewer clips. On
\nano cards, where base clips already reveal the outcome from the first frame, all four overrate themselves by at most
0.03, and the prompt's log-loss is higher by 0.11. At the frame at 25\% the pattern is the same: the prompt's data
overrate by 0.09, 0.20 and 0.30 on the three pairs, \method's by $-0.02$, 0.09 and 0.05. With 29 to 67 training clips
per side the spread over splits is wide: for the prompt on \hunyuan cards the excess log-loss spans 0.07 to 0.79 and
the overrating 0.18 to 0.42 over the middle 95\% of splits, while on \wan and \cogx cards both spans include zero; the
mixed prompt's log-loss exceeds \method's on 82\%, 74\% and 68\% of splits on the three pairs. Splits overlap, so these
spreads are not confidence intervals. As for the leakage, datasets that take the two outcomes from different batches
carry any batch difference, which \method and the mixed prompt share.

This check was planned when the leakage above was known, and is exploratory. Its plan and four predictions were logged before computing. Three held: \method's predictor ranks real
draws within 0.05 of the base-trained one on all four pairs; the prompt's overrates itself by at least 0.10 on all
three of \wan, \cogx and \hunyuan cards; on \nano cards all four are within 0.05 of each other. One failed: we
predicted that the mixed prompt's log-loss exceeds \method's on at least 80\% of splits on two of those three pairs,
and it does on one.

\noindent\textit{Registered test (PREREG\_DOWNSTREAM, 2026-11-09).} Data, predictor, splits, mixing shares and an entry
rule were then frozen, with the analysis code, before any new clip. \emph{Part B}, primary: fresh \wan card draws on new
seeds, 600 base clips (96 red), 120 prompted and 160 of \method; 48 training clips per side. The prompt's predictor
overrates itself by 0.12, the mixed prompt's by 0.07 and \method's by $-0.06$ (base $-0.03$); the gap between the prompt
and \method, 0.18, beats a permutation test of the arm labels, one-sided $p=0.005$ (predicted: above 0.10, $p<0.05$).
At the frame at 25\% the gap is 0.10 in the same direction, but there \method's predictor also ranks real draws worse
than the base one, AUC 0.79 against 0.86. \emph{Part A} tested the scope on the four entered pairs not analysed before.
We predicted no gap above 0.05 where the prompt does not redraw the scene, on at least three of four; it held on two,
\sana marbles $-0.02$ and \nano marbles $-0.02$, and failed on the \wan urn, 0.08, and \cogx marbles, 0.17. The \wan
Galton board, \sana coins, \ltx bottles and the \nano Galton board did not enter: too few clips of the target
outcome, and image-to-video input for the last. \emph{Part C},
second model: fresh \cogx card draws, 900 base clips (58 red), 80 prompted and 100 of \method; 29 training clips per
side. The prompt's predictor overrates itself by 0.15, the mixed prompt's by 0.11 and \method's by 0.04 (base $-0.04$);
the gap between the prompt and \method, 0.11, beats the permutation test, one-sided $p=0.02$ (predicted: $p<0.05$;
exploratory size 0.18). The mixed prompt's gap is 0.07 and the gap at the frame at 25\% is 0.08, both in the predicted
direction. By the registered decision rule the result now holds on two models, \wan and \cogx.

\begin{table*}[h]
\centering
\footnotesize
\setlength{\tabcolsep}{4pt}
\begin{tabular}{@{}l c cccc cccc ccc@{}}
\toprule
 & train clips & \multicolumn{4}{c}{AUC on real draws} & \multicolumn{4}{c}{overrates itself by} & \multicolumn{3}{c}{excess log-loss} \\
\cmidrule(lr){3-6}\cmidrule(lr){7-10}\cmidrule(lr){11-13}
cards & per side & base & prompt & mixed & \method & base & prompt & mixed & \method & prompt & mixed & \method \\
\midrule
\csname @@input\endcsname fig/data/downstream_rows.tex
\bottomrule
\end{tabular}
\caption{\textbf{Trained on the prompt's corrected data, an outcome predictor believes the first frame foretells real
draws far better than it does; trained on \method's, it does not.} First frame, before the card is drawn; means over
50 splits. Each predictor is trained on one fix's corrected dataset and tested on held-out base draws, both outcomes at
one half. Base: rejection sampling. Mixed: the outcome prompt mixed with base clips to \method's \cost. Overrates
itself by: cross-validated AUC on its own training data minus AUC on the real draws. Excess log-loss: log-loss on the
real draws minus that of the predictor trained on base clips. Exploratory, \cref{supp:downstream}.}
\label{tab:downstream}
\end{table*}

\providecolor{fiberInk}{HTML}{1F1F1E}\providecolor{fiberMute}{HTML}{6B6A66}
\newcommand{\stripimg}[3]{\includegraphics[height=0.455in]{fig/img/strip_#1_#2_#3.jpg}}
\begin{figure*}[t]
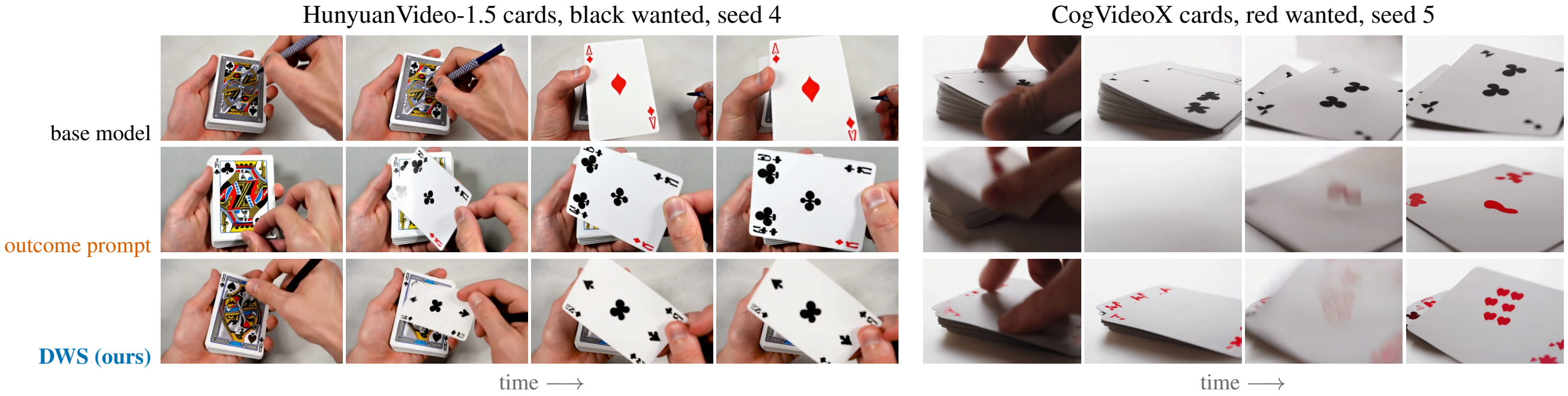

\centering
\setlength{\tabcolsep}{0.6pt}\renewcommand{\arraystretch}{0.6}
\begin{tabular}{@{}r@{\hspace{3pt}}cccc@{\hspace{8pt}}cccc@{}}
& \multicolumn{4}{c}{\footnotesize \hunyuan cards, black wanted, seed 4} & \multicolumn{4}{c}{\footnotesize \cogx cards, red wanted, seed 5} \\[2pt]
\scriptsize base model & \stripimg{hv15}{base}{00} & \stripimg{hv15}{base}{16} & \stripimg{hv15}{base}{32} & \stripimg{hv15}{base}{48}
  & \stripimg{cogx}{base}{00} & \stripimg{cogx}{base}{16} & \stripimg{cogx}{base}{32} & \stripimg{cogx}{base}{48} \\
\scriptsize\textcolor{cPrompt}{outcome prompt} & \stripimg{hv15}{prompt}{00} & \stripimg{hv15}{prompt}{16} & \stripimg{hv15}{prompt}{32} & \stripimg{hv15}{prompt}{48}
  & \stripimg{cogx}{prompt}{00} & \stripimg{cogx}{prompt}{16} & \stripimg{cogx}{prompt}{32} & \stripimg{cogx}{prompt}{48} \\
\scriptsize\textcolor{cSteer}{\textbf{\method (ours)}} & \stripimg{hv15}{steer}{00} & \stripimg{hv15}{steer}{16} & \stripimg{hv15}{steer}{32} & \stripimg{hv15}{steer}{48}
  & \stripimg{cogx}{steer}{00} & \stripimg{cogx}{steer}{16} & \stripimg{cogx}{steer}{32} & \stripimg{cogx}{steer}{48} \\[1pt]
& \multicolumn{4}{c}{\scriptsize\textcolor{fiberMute}{time $\longrightarrow$}} & \multicolumn{4}{c}{\scriptsize\textcolor{fiberMute}{time $\longrightarrow$}} \\
\end{tabular}
\caption{\textbf{On the same seed, the prompt redraws the scene; \method changes the drawn card.} Frames 1, 17, 33 and 49 of one seed per model, the first in seed order at
which both fixes give the wanted outcome, the fourth and the fifth of eight. On \hunyuan the outcome
prompt changes the deck from the first frame and drops the pen, while \method keeps hand, pen and deck and changes only
the drawn card. On \cogx the prompted clip blurs into a smudge of red, and the steered card is drawn like the base
model's. \Cref{fig:same-seed-all} shows all eight seeds.}
\label{fig:strips}
\end{figure*}

\paragraph{Same-seed pairs on \hunyuan cards.} To compare arms clip by clip we reran \hunyuan cards on the 120 seeds of
one base batch with five arms: \method in the rule's window, steps 0 to 3 of 30; \method in a fixed 20\% window, steps
0 to 6; \method at $\lambda=4$ in the rule's window; \method on every step, run a day later; and the outcome prompt. Plan and predictions were logged before
any clip existed (exploratory). Every arm starts from the base clip's noise, and regenerating base clips reproduced them
pixel for pixel, so each arm clip has a same-seed base clip that differs only by the fix. For a seed whose same-seed base clip is red and
whose arm clip is black, we take the cosine of the two clips' features and rescale it so that 0 is the median cosine of
two unrelated base clips of opposite outcomes and 1 is that base clip itself. \Cref{tab:pair-hv} gives the medians. On the seeds
that both arms of a pair turn black, the first arm is closer to its same-seed base clip: 
\method against the prompt, 15 of 15 by the last frame and 15 in motion features; \method against fixed 20\%, 7 of 14 by the last frame and 7 in motion features; \method against $\lambda=4$, 8 of 11 by the last frame and 8 in motion features; \method against every step, 10 of 15 by the last frame and 9 in motion features; the prompt against fixed 20\%, 2 of 19 by the last frame and 1 in motion features; the prompt against $\lambda=4$, 6 of 32 by the last frame and 5 in motion features; the prompt against every step, 2 of 21 by the last frame and 1 in motion features; fixed 20\% against $\lambda=4$, 13 of 17 by the last frame and 11 in motion features; fixed 20\% against every step, 14 of 20 by the last frame and 11 in motion features; $\lambda=4$ against every step, 3 of 18 by the last frame and 5 in motion features.%
 \method keeps
the scene of its same-seed base clip more than the prompt on every shared seed. The fixed 20\% window raises black more than the rule's
window at the same similarity, and $\lambda=4$ raises it further at a lower similarity. Every step raises black to 46\%
at the similarity of the rule's window, but its black clips are the only ones of \method told from base black clips
beyond two standard errors, $\Delta$AUC 0.19 with standard error 0.07, \cref{tab:steer-cutoff}. The rule's window at
$\lambda=2$ turns only 15 seeds black against the prompt's 69, so its 15 of 15 come from a weak push. \method at
$\lambda=4$, which turns 33 seeds black, is still closer to the same-seed base clip than the prompt on 26 of the 32 seeds
both turn black, and on 27 in motion features; it still turns fewer seeds black than the prompt, so the two are not
matched in strength. At $\lambda=8$ in the rule's window, run later on the same seeds with a test fixed before its
clips, \method turns 55 seeds black, near the prompt's 69: on the 50 seeds both turn black it is closer to the same-seed
base clip on 30, sign test $p=0.20$, median cosine difference $+0.009$, and in DreamSim on 25. Matched in strength, it
is not closer beyond noise, and that test failed; every step at $\lambda=1$, 2 and 4 turns 9, 22 and 65 seeds black.
Numbers: \texttt{scripts/pair\_analysis.py}, \texttt{paper/figsrc/steer/pair\_tables.py},
\texttt{paper/figsrc/steer/setk\_numbers.py}.

\begin{table*}[h]
\centering
\footnotesize
\setlength{\tabcolsep}{6pt}
\begin{tabular}{@{}l cc ccc@{}}
\toprule
 & & seeds & \multicolumn{3}{c}{similarity to the same-seed base clip, median [95\% interval]} \\
\cmidrule(lr){4-6}
arm & black & turned black & last frame & motion, V-JEPA & frame at 25\% \\
\midrule
\csname @@input\endcsname fig/data/pair_hv_rows.tex
\bottomrule
\end{tabular}
\caption{\textbf{On the same seeds, \method keeps more of the base clip than the prompt does.} \hunyuan cards, 120
seeds, base black 0.17 of valid clips. Black: share among valid clips. Similarity: on seeds where the same-seed base clip is red
and the arm's clip black, 0 for two unrelated base clips of opposite outcomes, 1 for that clip; medians over the seeds each arm turns black, intervals resample seeds. On the
\PerSeedHvN seeds both \method and the prompt turn black, the medians are \PerSeedHvSteer and \PerSeedHvPrompt on the last frame and
\PerSeedHvSteerVjepa and \PerSeedHvPromptVjepa on the whole clip. \method at $\lambda=4$, which turns 33 seeds black,
is closer to the same-seed base clip than the prompt on 26 of the 32 seeds both turn black. On \wan cards, over the
78 seeds both fixes turn red, \method is closer on 60 on the last frame, 66 on the frame at 25\% and 68 on the whole
clip, with medians 0.54 against 0.43, 0.51 against 0.36 and 0.74 against 0.60, \mcref{fig:per-seed}. On the seeds
both fixes flip, \method is closer on 17, 16 and 14 of 18 \nano card seeds, on 21, 24 and 23 of 32 \nano Galton seeds
and on 11, 17 and 16 of 19 \wan urn seeds, on the last frame, the frame at 25\% and the whole clip.}
\label{tab:pair-hv}
\end{table*}

\paragraph{Metrics other correction papers report.} Fair image generation reports fairness discrepancy, text
alignment with CLIP and DreamSim distance to the image of the same seed~\cite{teo2024fairqueue}, and video generation
VBench-style consistency. We computed them on the four card pairs, with plans and predictions logged before computing
(exploratory). Fairness discrepancy is the distance of the outcome shares from the fair deck, $\sqrt2\,|s-\tfrac12|$ for
two outcomes; after quota filling it is 0 for every fix, so it only describes the raw output. Text alignment is the CLIP
score, ViT-B/32, of the base prompt with four frames of each valid clip. Subject and background consistency follow
VBench on 16 frames spread over the clip, with DINO ViT-B/16 and CLIP ViT-B/32 features. \Cref{tab:familiar-full} gives
every pair. Text alignment and consistency barely move under either fix. We had predicted \method within two standard
errors of the base on each score on at least three of the four pairs; it held on two: on \cogx and \hunyuan \method's
consistency is lower by 0.01 to 0.03, beyond two standard errors, and the outcome prompt is outside on \nano and
\hunyuan. On the same seeds, \hunyuan's \method arm matches the base, 0.846 against 0.845 subject consistency, so the
pooled gap is at least partly a batch difference. DreamSim to the same-seed base clip, median over the seeds both arms
turn black on \hunyuan cards, is 0.14 for \method and 0.22 for the prompt; \method is closer on 15 of 15 shared seeds.
Numbers: \texttt{paper/figsrc/steer/common\_metrics.py}, \texttt{familiar\_metrics.py}.

\begin{table*}[h]
\centering
\footnotesize
\setlength{\tabcolsep}{4pt}
\begin{tabular}{@{}ll cc ccc cc@{}}
\toprule
 & & \multicolumn{2}{c}{before filling} & \multicolumn{3}{c}{change from the model's own clips} & & \\
\cmidrule(lr){3-4}\cmidrule(lr){5-7}
cards & clips & rare share & fairness discrepancy & text alignment & subject & background & recall & coverage \\
\midrule
\csname @@input\endcsname fig/data/familiar_full_rows.tex
\bottomrule
\end{tabular}
\caption{\textbf{Per card pair, text alignment and consistency barely move; recall and coverage fall below the model's
own range more often for the outcome prompt.} Text alignment in CLIP-score points; subject and background
consistency as in VBench, on a 0 to 1 scale, over all valid clips of each run before quota filling, so the \method row
includes steered clips of the common outcome that \mcref{alg:steer} no longer keeps;
recall and coverage of the rare-outcome clips against half of the model's own, the other half giving the model's own
row. $^\ast$Below the model's own range.}
\label{tab:familiar-full}
\end{table*}

\paragraph{Batch variation in the uncertainty.}\label{supp:batchvar} Over the eight base-against-base cells above, the spread of $T$ is no larger than their standard errors predict: Cochran's $Q=6.1$ on 7 degrees of freedom, so the between-batch variance estimate is 0 (DerSimonian--Laird). As a sensitivity check we add a batch standard deviation $\tau$ to each arm of every pair, so that an equal-\cost advantage gains $\tau^2(1+(1-b)^2)$ in variance. With $\tau=0.05$ the pooled advantage is $0.071\pm0.030$ and the card advantages of \wan, \cogx and \hunyuan stay at $z=2.2$, 2.1 and 2.4; with $\tau=0.10$, twice the largest batch standard error, the pooled advantage is $0.066\pm0.044$ and no single pair exceeds two standard errors. Numbers: \texttt{paper/figsrc/steer/steer\_stats.py}.

\paragraph{Multiple pairs.}\label{supp:holm} With a Holm correction over the 12 per-pair advantages of
\cref{tab:steer}, two-sided normal tests on color features, the card pairs of \wan, \cogx and \hunyuan stay below 0.05,
at $p<10^{-4}$, 0.013 and 0.029; the \nano cards, 0.16, and the \nano Galton board, 0.18, do not on their own, and every
other pair is at 1. The win rests on three card pairs; the other two are supportive.

\paragraph{Are the ties equivalences?}\label{supp:tost} A tie above means only that the advantage is within two standard
errors of 0. Two one-sided tests at 5\% turn it into a bound: the advantage is within $\pm m$ when its 90\% interval is.
We group the pairs by the rule of \cref{supp:newscenes}, which reads only the prompt's own $\Delta$AUC (a tie below 0.25,
\method ahead at 0.30 or more; no pair falls between): on the seven pairs below 0.25, the six ties and \cogx marbles, the single-pair margins are 0.09 to 0.34 on color features, too
wide to call any one pair equivalent at 0.05. Pooled over the seven (inverse-variance; $Q=3.8$ on 6 degrees of freedom),
the advantage is $0.00$, s.e.\ 0.02, 90\% interval $[-0.03,+0.03]$: there \method and the prompt at equal \cost are
equivalent within $\pm0.04$ on color and $\pm0.06$ on gray features. On the five pairs at 0.30 or more, all card
scenes and the \nano Galton board, it is $0.18$, interval $[0.14,0.22]$, homogeneous ($Q=0.7$ on 4). The ties are
equivalences as a group, not pair by pair. Numbers: \texttt{paper/figsrc/steer/tost.py}.

\paragraph{Does a simulator built on steered clips misjudge motion less?}\label{supp:sim-bias} On three of the four
card pairs, yes; on four of the five other pairs, no. As for the outcome prompt in \cref{fig:prices}b, we computed the
bias of a simulator whose counts are exact, in base standard deviations of the five motion readouts. The outcome prompt
is mixed with base clips down to \method's \cost and the other outcomes come from base clips. \method as in
\mcref{alg:steer} takes the rare outcome from steered draws and the other outcomes from base draws; the earlier scheme
took every outcome from steered draws. For the earlier scheme the plan and a prediction were logged on 2026-11-07,
before computing: \method's mean bias below the prompt's on at least three of the four card pairs and six of the nine
pairs. It failed: \method was lower on two of four and two of nine, in part because steered draws of the common outcome
also move differently. After seeing that result we recomputed the bias under \mcref{alg:steer}, with a new prediction
logged before computing: lower on at least three of the four card pairs and five of the nine. \method is lower on three
of the four card pairs and on four of the nine, so the second half failed, \cref{tab:sim-bias}. Taking the other outcomes
from base draws lowers \method's bias on seven of the nine pairs, all four card pairs among them; on \sana and \cogx
marbles it does not, and there, as on \hunyuan cards, the prompt mixed down to \method's \cost takes about half of its
rare clips from base draws. The analysis is exploratory. Off the card pairs, \method's advantage is in what the scene shows, not in these motion statistics.
Numbers: \texttt{paper/figsrc/steer/sim\_bias.py}.

\begin{table}[h]
\centering
\footnotesize
\setlength{\tabcolsep}{2.5pt}  
\begin{tabular}{@{}ll cccc@{}}
\toprule
 & & \multicolumn{2}{c}{\method} & \multicolumn{2}{c}{outcome prompt} \\
\cmidrule(lr){3-4}\cmidrule(lr){5-6}
model & scene, rare & Alg.~1 & earlier & same \cost & own \cost \\
\midrule
\csname @@input\endcsname fig/data/sim_bias_rows.tex
\bottomrule
\end{tabular}
\caption{\textbf{In motion statistics, \method as in \mcref{alg:steer} is less biased than the mixed-down prompt on
three of the four card pairs and more biased on four of the five other pairs.} Mean absolute bias over five motion
readouts of a simulator with exact counts, in base standard deviations; lowest of the first three in bold. Alg.~1: rare
outcome from steered draws, the others from base draws. Earlier: every quota from steered draws. Same \cost: the prompt
mixed with base clips down to \method's \cost. \ltx bottles: no prompted clip of the rare outcome.}
\label{tab:sim-bias}
\end{table}

\paragraph{Rounding of the first \wan screens.} The first \wan base screens were saved through a path that rounds the decoded frames, while every arm truncates them,
a difference of at most one gray level that a classifier can detect. Regenerated on the arms' path from the same seeds,
the same clips up to this rounding, they move the card, urn and Galton readouts by at most 0.008 and single die cells
by up to 0.13; every \wan number uses the regenerated screens.

\paragraph{Models.}
\wan-TI2V-5B (text-to-video, 480$\times$832, 49 frames, 30 steps, CFG 5); \sana 2B (49 frames, 30 steps, CFG 6);
\ltx 0.9.5 (49 frames, 30 steps, CFG 3); \cogx-5B text-to-video (720$\times$480, 49 frames, 50 steps of its DPM sampler
with the dynamic guidance schedule, CFG 6: at 30 steps both of its samplers often faded to white frames); \hunyuan
480p (49 frames, 30 steps, CFG 6: 50 steps took 698\,s per clip on one 80\,GB GPU). \method divides its term by the
per-call guidance scale where the schedule is dynamic, so the combined velocity is exact.

\begin{figure}[t]
\centering
\includegraphics[width=\columnwidth]{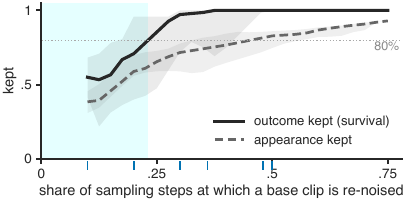}
\caption{\textbf{The outcome is decided early, the appearance late.} Judged base clips of ten model-scene pairs,
re-noised at a share of the steps and finished from fresh noise: share that keep the rarest outcome, the survival of
\mcref{thm:m-window}, and appearance kept, DINOv2 cosine to the source, 0 for another clip of that outcome and 1 for the
source. Medians, interquartile bands; ticks: each pair's window end; shaded: up to where the median survival reaches
80\%.}
\label{fig:commit-look}
\end{figure}

\paragraph{Windows.}
The rule ends the window at step 6 of 30 for \wan cards and Galton boards, 15 of 30 for \sana coins and 9 for marbles,
9 for \ltx bottles, 15 and 5 of 50 for \cogx cards and marbles, 3 of 30 for \hunyuan cards, and 12 and 9 of 25 for the
registered \nano card and marble pairs; the earlier development curves of \nano cards and urns gave 14 and 10. \Cref{fig:commit-look} shows the curves behind these windows next to how much of the appearance is
fixed at each step: at the window end the rarest outcome survives re-noising in 80--100\% of clips, while the appearance sits
at 0.27--0.82, median 0.68, on a scale from another clip of the same outcome, 0, to the clip itself, 1; it reaches a
median 0.92 only near the end of sampling. The scale is not informative for image-to-video clips, which share their first
frame, so the \nano Galton board A20 is left out.


\paragraph{Selections and exceptions.}
A scene enters if at least 20\% of its screen clips are valid, its missing outcome is at least 1.5 times too rare,
rejection sampling costs at least two generations per output of that outcome, and the screen holds at least eight base clips of
it. By this rule \wan cards and Galton boards, \sana marbles, \cogx cards and marbles, \hunyuan cards and \nano cards
and marbles entered. \wan urns entered under the first version of the rule, before the imbalance threshold of 1.5 was
added; by the final rule they would not. Of the scenes that failed only the count of rare base clips, five were topped
up and compared, in full (\sana coins, \ltx bottles) or in a light version without baselines (\wan dice, \hunyuan coins
and marbles). Eleven were not: \cogx bottles and forks and \hunyuan bottles were dropped for time by decisions recorded
before their data, \wan bottles and \sana dice and bottles were screened before the top-up rule of 2026-10-25,
\cogx dice showed no clip of the missing outcome, and the four \nano scenes of its sweep, ball, die, wheel and Galton
board, were screened only to select the pairs of the registered prediction. So 8 of the 14 compared screens pass the
final rule on their base clips, and 6 entered after a top-up or under the first version of the rule. \ltx selected no scene: seven of nine scenes had validity below 0.15.

\paragraph{Suits of the red cards.}\label{supp:suits}
The judge's answer for each card clip includes the suit it reads on the last frame. On \wan card draws, among red cards
read as diamonds or hearts, diamonds are 59 of 104 for the base model, 56.7\% $[47.1, 65.8]$, 35 of 440 for the
outcome prompt, 8.0\% $[5.8, 10.9]$, and 210 of 366 for \method, 57.4\% $[52.3, 62.3]$ (Wilson intervals). The other
red cards have an unclear suit or are read as clubs or spades: 29 of 133 base, 83 of 523 prompted and 79 of 445 steered
cards. Numbers: \texttt{paper/figsrc/teaser/suits.py}. One author viewed every red-card clip of this scene, 133 base,
523 prompted and 445 steered: the steered clips keep the scene of the base clips and differ only in the drawn card,
while the prompted clips redraw the scene. That check was of the scene, not of the suit; the suit counts above are the
judge's.

\paragraph{Does the timing matter, or only the strength?}
On \wan cards we steered at the same strength, $\lambda=2$, toward red on the same 160 seeds, changing only which steps
are steered (\cref{tab:steer-cutoff}; base red share 17\%). \method in steps 6--12, a window as long as the rule's but
later, raises red only to 27\%, and steps 12--18 leave it at the base rate: once the outcome is decided, \method no
longer moves it. A window longer than the rule's buys little: steps 0--12 and the whole trajectory raise red to
79\% and 80\% instead of 69\%, but change the clips more, $\Delta$AUC 0.15 and 0.16 instead of 0.10, and \cost validity,
76\% instead of 88\% over the whole trajectory. Per red card the rule's window is the cheapest of all six, 3.7 times
cheaper than rejection sampling of base clips. What matters is when to steer, not only how much. On \nano the same holds for three
six-step windows at $\lambda=4$: steps 0--5 barely moved card black (10\%), steps 6--11 moved it most (62\%), steps
12--17 to 19\%, with the clip change following the change in counts.


\paragraph{Threshold of the window rule.}
The rule's threshold of 0.8 was fixed before any model's data. \Cref{tab:steer-window} shows the windows that other
thresholds would have chosen from the same commitment curves: 0.7 chooses the same window in seven of eight curves,
0.9 a later one in four and 0.6 an earlier one in five. The curves are coarse (levels three or five steps apart, 2--20
re-noised clips per level), so the rule places the window to within one level, not one step; the \wan cutoff sweep
measures what moving the end costs.

\begin{table*}[h]
\centering
\footnotesize
\begin{tabular}{ll c cccc c}
\toprule
 & & & \multicolumn{4}{c}{window end at threshold} & clips \\
\cmidrule(lr){4-7}
model & scene (rarest) & steps & 0.6 & 0.7 & \textbf{0.8} & 0.9 & per level \\
\midrule
\csname @@input\endcsname fig/data/steer_window_rows.tex 
\bottomrule
\end{tabular}
\caption{\textbf{Window rule, other thresholds.} The step at which \method's window would end; 0.8 is the rule fixed before the data.
Numbers: \texttt{paper/figsrc/steer/window\_threshold.py}.}
\label{tab:steer-window}
\end{table*}

\paragraph{How uncertain is the window end?}\label{supp:kstar-boot} The curves rest on 2 to 20 re-noised clips per level,
so the window end is itself an estimate. We resampled each of the twelve curves 20,000 times, the clips of each level
with replacement and, as a second reading that can also move a level observed at 1.0, the survival of each level from
its Jeffreys posterior, and applied the rule to every resample, \cref{tab:kstar-boot}. The rule's level comes back in a
median 73\% of the resampled curves (57\% of the posterior draws), in at least half of them on nine of the twelve
curves. On eight curves 90\% of the resampled ends lie within one level of the rule's; on the \sana marble, \cogx card
and \hunyuan card curves they reach two levels away, and on the non-monotone \ltx bottle curve from step 3 to step 18 of
30. On the \nano Galton board, measured at two levels only, 55\% of the posterior draws leave no level at 0.8. Where
variants at other ends were run, none changed the shift beyond two standard errors, \cref{tab:window-variants}, and at
equal \cost hand-set shares tie with the rule, \cref{tab:components}: the measured end is a default that needs no
tuning, known to within about one level, not a placement shown to beat a reasonable hand-set share. Numbers:
\texttt{paper/figsrc/steer/kstar\_boot.py}.

\begin{table*}[h]
\centering
\footnotesize
\setlength{\tabcolsep}{4.5pt}
\begin{tabular}{ll cc cc cccc}
\toprule
 & & & & \multicolumn{2}{c}{clips resampled} & \multicolumn{4}{c}{Jeffreys posterior of each level} \\
\cmidrule(lr){5-6}\cmidrule(lr){7-10}
model & scene (rarest) & rule's end & clips per level & same end & 90\% range & same end & earlier & later or none & 90\% range \\
\midrule
\csname @@input\endcsname fig/data/kstar_boot_rows.tex
\bottomrule
\end{tabular}
\caption{\textbf{The window end is known to within about one level.} The rule's end (first re-noising level at which the
rarest outcome survives in $\geq0.8$ of its clips) on 20,000 resamples of each commitment curve: the share of resamples
that end where the rule did, earlier, or later (or nowhere), and the 5--95\% range of the end, in steps. Levels are 3
steps apart (5 on \cogx; 9 on the \nano Galton board). Numbers: \texttt{paper/figsrc/steer/kstar\_boot.py}.}
\label{tab:kstar-boot}
\end{table*}

\paragraph{Every window variant.}
\Cref{tab:window-variants} sets each variant of the window that was run next to the measured window of the same readout:
fixed shares of the steps, every step at $\lambda=2$, $\lambda=1$ on every step, and the outcome prompt in the window. No
variant of \method changes the clips detectably more or less than the measured window, and five longer windows \cost
no more per output, so on these pairs the measured window is not shown to beat a hand-set one. A fixed share of 20\% suits
\cogx marbles and not \cogx cards, where it is shorter than the measured window. The outcome prompt in the
window is cheaper and changes the clips more.

\begin{table*}[!t]
\centering
\footnotesize
\setlength{\tabcolsep}{5pt}
\begin{tabular}{@{}l l r c c c c@{}}
\toprule
variant & steered steps & clips & share & validity & \cost & $\Delta$AUC, color (s.e.) \\
\midrule
\csname @@input\endcsname fig/data/window_variants_rows.tex
\bottomrule
\end{tabular}
\caption{\textbf{The measured window is not shown to beat a hand-set window of \method: no other window of \method
changes the clips detectably more or less, and five longer ones \cost no more.} In all 14 fixed-share and every-step rows the difference
in $\Delta$AUC from the measured window of the same block is below two standard errors. Windows shorter than the
measured one raise the target less and \cost more per output; longer ones raise it about as much or more, and five \cost
no more, the first 40\% of the steps on \wan cards, 20\% on \hunyuan cards and \cogx marbles, 72\% on \nano cards and
every step on \hunyuan cards, at a $\Delta$AUC within noise of the measured window's. $\lambda=1$ on every step raises red only to 41\% at 2.3 times the
\cost. The outcome prompt inside the measured window is cheaper in all seven runs and changes the clips more, by two
standard errors or more in five; on the \wan urn it ran on the first 3 steps only, by an error in its plan; \cref{tab:steer-interval} compares it at equal \cost. \method rows use $\lambda=2$
unless marked. Share: the target among valid clips. \Cost: generations per target output, one extra model pass per steered step counted. $\Delta$AUC: the target
outcome's clips against base clips of that outcome on color features, standard error in parentheses. All rows of a pair
are read against the same base clips, and each block starts with the measured-window arm of the same readout: on \wan cards the
fixed shares and every step ran on 160 seeds of the first measured-window batch, and the third block, like the \hunyuan
rows, puts all arms on the same seeds. $^\ast$\wan Galton board: $\Delta$AUC of the middle outcome's clips, since too
few base clips show the left one. Exploratory. Numbers: \texttt{paper/figsrc/steer/window\_variants.py}.}
\label{tab:window-variants}
\end{table*}

\paragraph{What each part buys, at equal \cost.}\label{supp:components} \Cref{tab:window-variants} compares the variants
at their own costs. \Cref{tab:components} puts every comparison at equal \cost: the cheaper arm is mixed with
\rejsamp up to the dearer arm's \cost, as on the mixing line, and the difference is the variant's $\Delta$AUC minus
\method's, so a positive value means \method shifts the clips less. The 25 comparisons on eight pairs are those of
\cref{tab:window-variants} and the matched-\cost arms on \wan cards, among them the registered M1 and M3. Against the
outcome prompt at full guidance in the same window, interval guidance or attribute switching at the window end, \method
is ahead by $+0.124$ pooled (s.e.\ 0.021), beyond two standard errors on four of eight comparisons. Against a weak push
on every step, at strengths 1 to 3, it is ahead by $+0.100$ (s.e.\ 0.029), beyond two standard errors on two of eight;
five of the eight, and both of those, are on \wan cards. Against \method's own push on a hand-set share of the steps,
shorter or longer than the rule's, it is $+0.008$ (s.e.\ 0.032, 90\% interval $-0.044$ to $+0.060$), never beyond two
standard errors. The weak push and keeping it to the window each lower the shift at equal \cost; part of the window's
gain is the passes it saves, which at equal \cost become base clips. The measured end sets the share without tuning,
but is not shown to place it better than a reasonable hand-set share. The standard errors treat the two arms of a
comparison as independent; they share base references, which correlates them positively, so the errors are
conservative. Numbers: \texttt{paper/figsrc/steer/components.py}.

\begin{table*}[h]
\centering
\footnotesize
\setlength{\tabcolsep}{6pt}
\begin{tabular}{@{}l cc ccc cc@{}}
\toprule
\method against & comp. & pairs & ahead by & s.e. & 90\% interval & $\geq2$ s.e. & $\leq-2$ s.e. \\
\midrule
\csname @@input\endcsname fig/data/components_rows.tex
\bottomrule
\end{tabular}
\caption{\textbf{At equal \cost, the weak push and the window each lower the shift; the measured end ties hand-set
shares.} Pooled differences in $\Delta$AUC (color) between each variant and \method, both brought to the dearer one's
\cost by mixing with \rejsamp; positive: \method shifts the clips less. Random effects where Cochran's $Q$ exceeds its
degrees of freedom. Numbers: \texttt{paper/figsrc/steer/components.py}.}
\label{tab:components}
\end{table*}

\providecolor{fiberInk}{HTML}{1F1F1E}\providecolor{fiberMute}{HTML}{6B6A66}\providecolor{fiberGrid}{HTML}{D9D8D3}

\paragraph{Strength sweeps on \wan cards.}
\Cref{tab:frontier-points} lists every point of \cref{fig:wan-frontier}. On 160 shared seeds the same push on every
step, at five strengths, changes the red clips more than the window at equal \cost, by about 0.26 against 0.13 at 2.0
generations per red card, but about as much at equal red share: the window saves passes, not shift. Three baselines
were rerun at two more strengths each on the same seeds. None lies more than 0.08 below the mixing line; the closest is
the outcome prompt on the first 3 steps, 0.08 below at \method's \cost, against \method's 0.19 to 0.22. The prediction
logged before these runs, that every new baseline point lies within 0.08 of the line, failed in the other direction:
the negative prompt at guidance 3 lies 0.12 above it, changing the red clips more than mixing.

\noindent\textit{Registered test (PREREG\_MATCHED, 2026-11-09).} On 400 new shared seeds, with strengths fixed in
advance by interpolating the arms above, \method (red share 0.67, 1.98 generations per red card, $\Delta$AUC 0.10, s.e.
0.04) was compared with two arms at its \cost. The prompt's strength, $\lambda=5$, in steps 0 to 3 (share 0.60, 2.12)
has $\Delta$AUC 0.26, 0.16 more, 2.8 s.e.; $\lambda=2.8$ on every step (share 0.94, 2.01) has 0.28, 0.19 more, 3.5 s.e.
Both predictions held: at matched \cost the weak push and the window each lower the shift. Three further arms, the
every-step push at matched share and two hand-set shares on \hunyuan and \cogx, were registered and then cut before any
of their clips existed, so the statement at equal share above stays exploratory.

\begin{table*}[!t]
\centering
\footnotesize
\setlength{\tabcolsep}{5pt}
\begin{tabular}{@{}l l c c c c c@{}}
\toprule
fix & setting & red share & validity & \cost & $\Delta$AUC, color (s.e.) & below the line (in s.e.) \\
\midrule
\csname @@input\endcsname fig/data/frontier_points_rows.tex
\bottomrule
\end{tabular}
\caption{\textbf{Every point of \cref{fig:wan-frontier}: at \method's \cost of 2.0, the closest baseline lies 0.08
below the mixing line and \method 0.19 to 0.22.} \wan cards, red wanted, after quota filling. Below the line: the mixing line's
$\Delta$AUC at the same \cost minus the point's, and the same in standard errors; negative means above the line, more
change than mixing. The first block is \cref{tab:all}; the second and third were run on 160 shared seeds, plan and
predictions logged before the data. \Cost counts one extra model pass per steered step: 1.1 for the window, 1.5 for
every step and Fair Diffusion, $1 + K/60$ for the outcome prompt on steps $k<K$. Exploratory. Numbers:
\texttt{paper/figsrc/steer/frontier\_rows.py}.}
\label{tab:frontier-points}
\end{table*}

\providecolor{fiberInk}{HTML}{1F1F1E}\providecolor{fiberMute}{HTML}{6B6A66}\providecolor{fiberGrid}{HTML}{D9D8D3}
\begin{figure}[h]
\centering
\begin{minipage}[t]{0.95\linewidth}\vspace{0pt}
\centering
{\footnotesize same seed, three levers \hfill \cogx marble, yellow wanted}\\[3pt]
\setlength{\tabcolsep}{1.2pt}\renewcommand{\arraystretch}{0.85}
\newcommand{\tsz}{0.325\linewidth}
\begin{tabular}{@{}ccc@{}}
\scriptsize base & \scriptsize outcome prompt & \scriptsize \method, $\lambda{=}2$ \\
\includegraphics[width=\tsz]{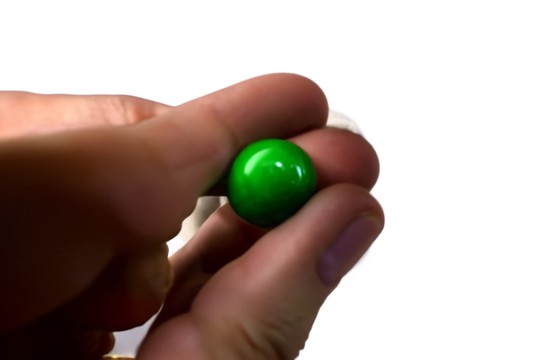} &
\includegraphics[width=\tsz]{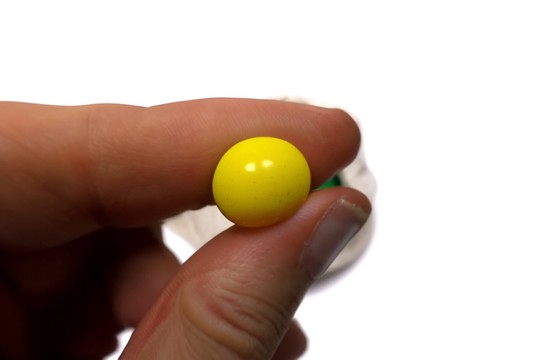} &
\includegraphics[width=\tsz]{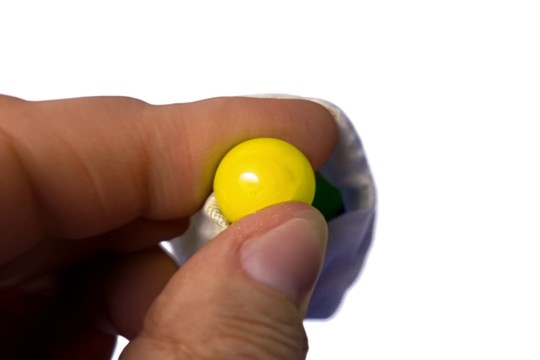} \\
\scriptsize green & \scriptsize yellow \textcolor{fiberMute}{(sim .84)} & \scriptsize yellow \textcolor{fiberMute}{(sim .83)} \\[2pt]
\includegraphics[width=\tsz]{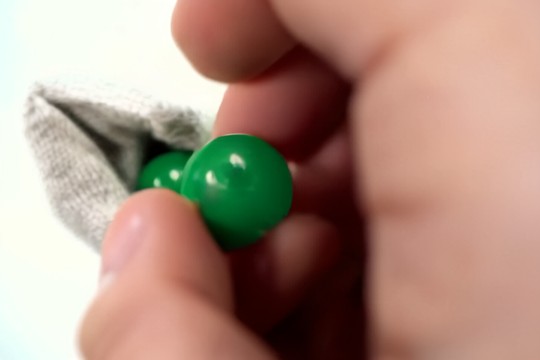} &
\includegraphics[width=\tsz]{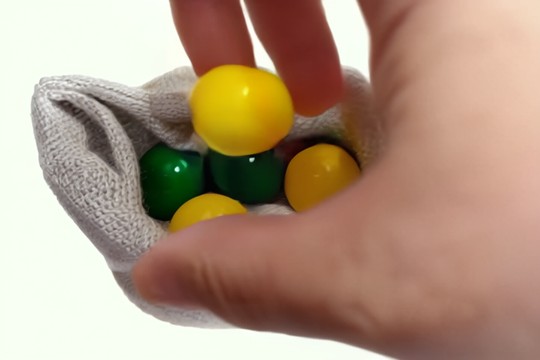} &
\includegraphics[width=\tsz]{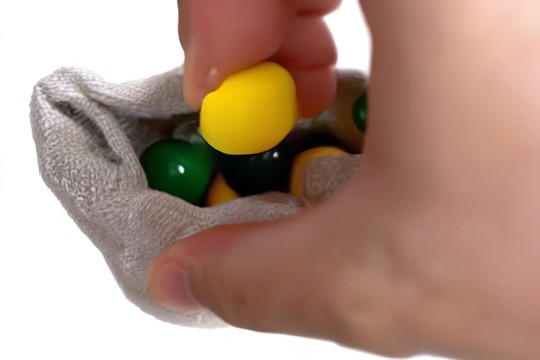} \\
\scriptsize green & \scriptsize invalid \textcolor{fiberMute}{(sim .80)} & \scriptsize yellow \textcolor{fiberMute}{(sim .78)} \\
\end{tabular}
\end{minipage}
\caption{\textbf{Same seed, where the prompt keeps the picture.} \cogx marbles, yellow wanted: the outcome prompt and \method both aim for yellow and, in this scene, change the clip about equally; sim: raw cosine similarity of DINOv2 features to the base frame, not rescaled as in \mcref{fig:teaser,fig:per-seed}. Seeds: the first two base seeds showing green.}
\label{fig:same-seed-marble}
\end{figure}
\begin{table*}[h]
\centering
\footnotesize
\setlength{\tabcolsep}{5pt}
\begin{tabular}{ll cc cc cc}
\toprule
 & & \multicolumn{2}{c}{\method} & \multicolumn{2}{c}{$\Delta$AUC at \method's \cost} & Fair Diffusion & negative prompt \\
\cmidrule(lr){3-4}\cmidrule(lr){5-6}
model & scene, missing outcome & share of it & cheaper & \method & outcome prompt & cheaper / $\Delta$AUC & cheaper / $\Delta$AUC \\
\midrule
\csname @@input\endcsname fig/data/steer_rows.tex 
\bottomrule
\end{tabular}
\caption{\textbf{\method on every pair, with the \cost of every fix.} Share: the missing outcome among valid clips,
before and after \method. Cheaper: generations per output of the missing outcome against rejection sampling of base
clips. $\Delta$AUC on color features against base clips of the same outcome, 0 if indistinguishable, 0.5 if always told apart; the outcome prompt is mixed
with base outputs down to \method's \cost, other fixes are at their own \cost. $^\dagger$Registered test pairs.
$^\ddagger$Extended once after the first results, pooled data; first batch, a tie for the registered \nano card pair, in \cref{tab:steer-extensions}. The last three
rows lack a full comparison and stay out of \mcref{fig:steer-consistency}; details, gray features and errors are in \cref{supp:steer}.}
\label{tab:steer-full}
\end{table*}
\providecolor{fiberInk}{HTML}{1F1F1E}\providecolor{fiberMute}{HTML}{6B6A66}\providecolor{fiberGrid}{HTML}{E4E3DE}
\begin{figure}[t]
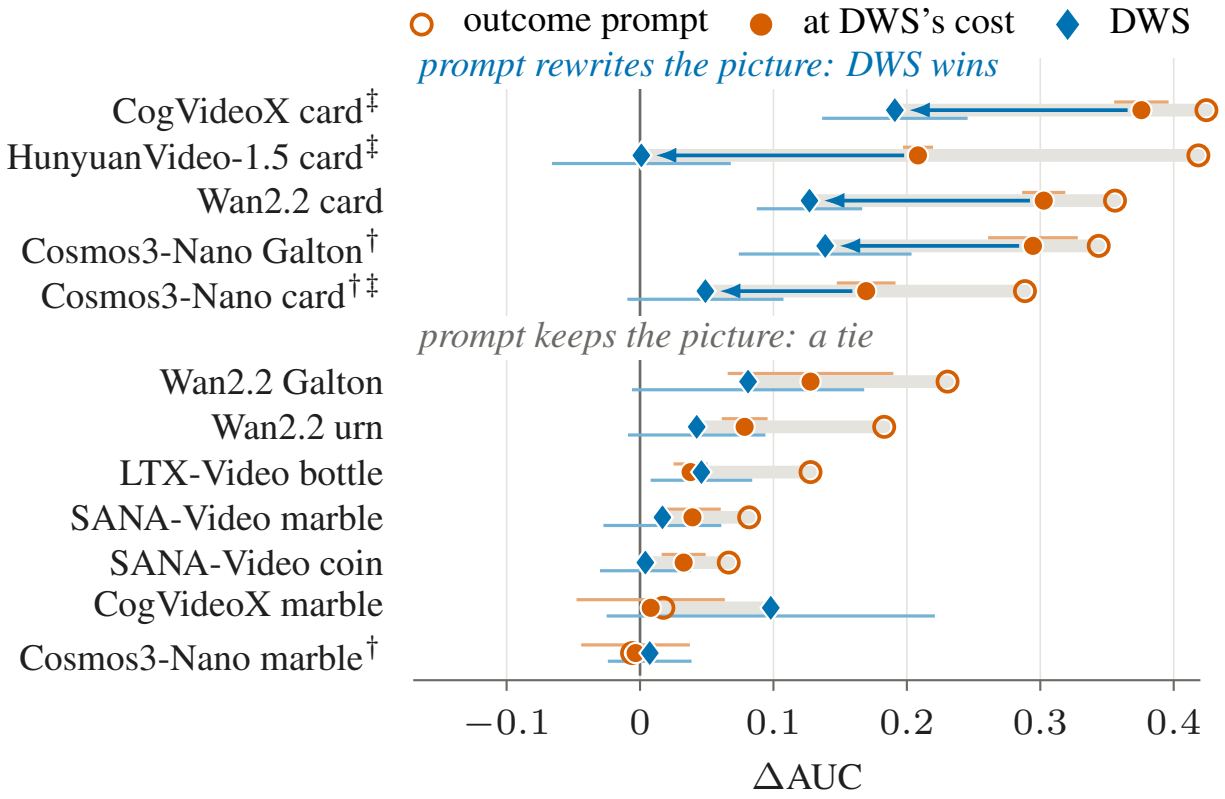

\centering
\begin{tikzpicture}
\input{fig/data/steer_dumbbell_style}
\begin{axis}[scale only axis, width=2.05in, height=1.62in, dumbbell, clip=false,
  axis x line*=bottom, axis y line*=left, y axis line style={draw=none}, ytick style={draw=none}, axis line style={fiberMute, line width=0.4pt},
  tick style={fiberMute, line width=0.4pt}, tick align=outside, major tick length=2pt,
  tick label style={font=\scriptsize, text=fiberInk}, label style={font=\scriptsize, text=fiberInk},
  xmin=-0.17, xmax=0.42, xtick={-0.1,0,0.1,0.2,0.3,0.4}, xticklabel style={/pgf/number format/fixed},
  xmajorgrids, grid style={fiberGrid, line width=0.3pt},
  xlabel={$\Delta$AUC}, xlabel style={yshift=2pt},
  legend columns=3, legend style={at={(0.5,1.0)}, anchor=south, draw=none, fill=none, font=\scriptsize,
    column sep=4pt, inner sep=1pt, /tikz/every even column/.append style={column sep=6pt}}]
  \addlegendimage{only marks, mark=o, mark size=1.9pt, cPrompt, line width=0.7pt}\addlegendentry{outcome prompt}
  \addlegendimage{only marks, mark=*, mark size=1.9pt, cPrompt}\addlegendentry{at \method's \cost}
  \addlegendimage{only marks, mark=diamond*, mark size=2.6pt, cSteer}\addlegendentry{\method}
  \draw[fiberMute, line width=0.5pt] (axis cs:0,-3.5) -- (axis cs:0,9.6);
  \input{fig/data/steer_dumbbell}
\end{axis}
\end{tikzpicture}
\caption{\textbf{\method helps where the outcome prompt rewrites the picture.} Open circles: the outcome prompt
alone; filled: mixed with base clips down to \method's \cost. At that \cost \method
shifts the clips far less where the prompt rewrites the picture; elsewhere the two tie. $\Delta$AUC, color and gray averaged: 0 if the clips cannot be told from the model's own; rows sorted by the
prompt's $\Delta$AUC; bars: $\pm1$ standard error. $^\dagger$Predicted before their data existed; $^\ddagger$extended once, as in \cref{tab:steer}, \nano cards tied at first.}
\label{fig:steer-consistency}
\end{figure}
\begin{figure*}[t]
\centering
\includegraphics{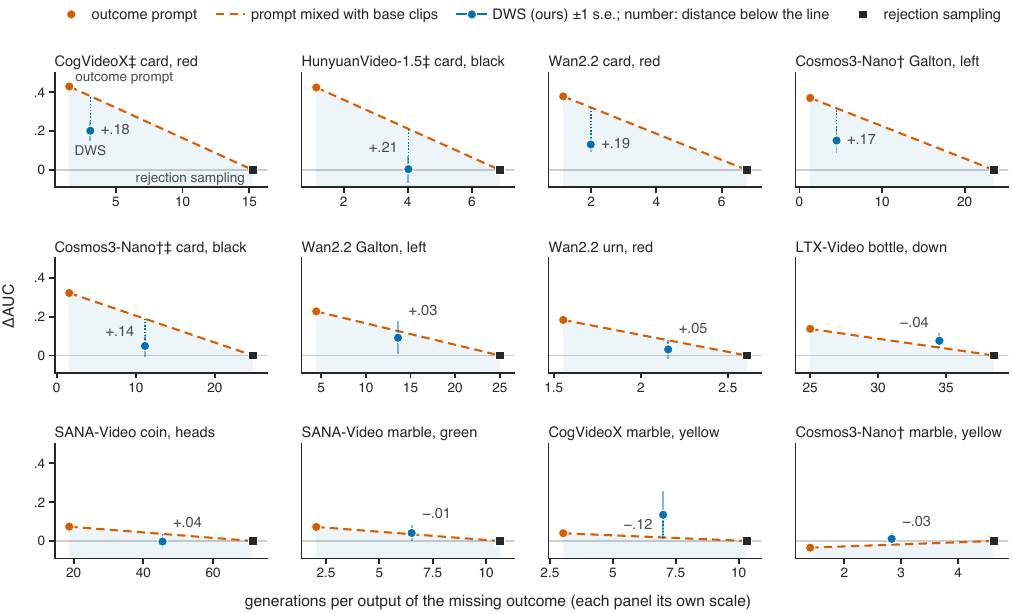}
\caption{\textbf{\method lies well below the mixing line where the outcome prompt moves the clips most, and within two
standard errors of it elsewhere.} One panel per pair of \mcref{tab:steer}, in its order and with its marks: rejection
sampling at $\Delta$AUC 0, the outcome prompt at its own \cost, the dashed line mixing the two, and \method with
$\pm1$ standard error.}
\label{fig:pareto-pairs}
\end{figure*}
\begin{figure*}[t]
\centering
\includegraphics{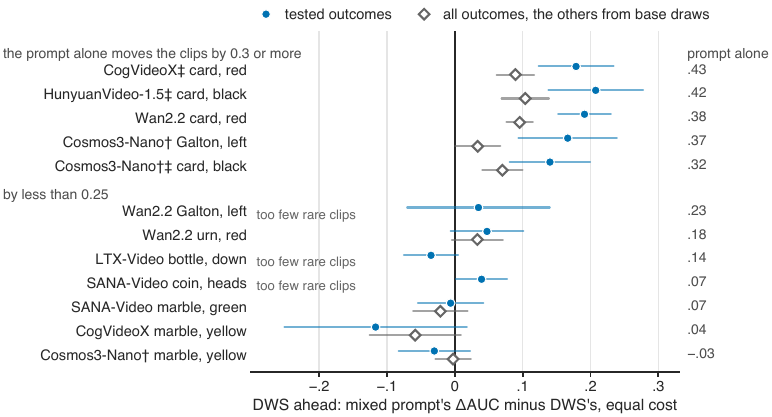}
\caption{\textbf{Over all outcomes, \method stays ahead of the mixed prompt on the four card pairs, by half its lead on
the rare outcome, because both fixes take the other outcomes from base draws; on every other pair the difference over
all outcomes is within two standard errors of zero.} Rows: the 12 pairs of \mcref{tab:steer}, sorted by the prompt's
own $\Delta$AUC, printed at right; tested outcomes as there. All outcomes: the rare outcome's equal-\cost advantage times
its target share, the other outcomes' clips coming from base draws for both fixes as in \mcref{alg:steer}, the last
column of \mcref{tab:steer}; not read where the rare outcome has too few clips. Bars: $\pm1$ standard error.}
\label{fig:pairs-summary}
\end{figure*}
\providecolor{fiberInk}{HTML}{1F1F1E}\providecolor{fiberMute}{HTML}{6B6A66}\providecolor{fiberGrid}{HTML}{D9D8D3}
\pgfplotsset{p2style/.style={scale only axis, height=1.3in, axis x line*=bottom, axis y line*=left,
    axis line style={fiberMute, line width=0.4pt}, tick style={fiberMute, line width=0.4pt}, tick align=outside,
    major tick length=2pt, tick label style={font=\scriptsize, text=fiberInk}, label style={font=\scriptsize, text=fiberInk},
    title style={font=\small\bfseries, text=fiberInk, at={(rel axis cs:0,1)}, anchor=south west, inner xsep=0pt, inner ysep=4pt},
    grid style={fiberGrid, line width=0.3pt}, clip=false, table/col sep=comma}}
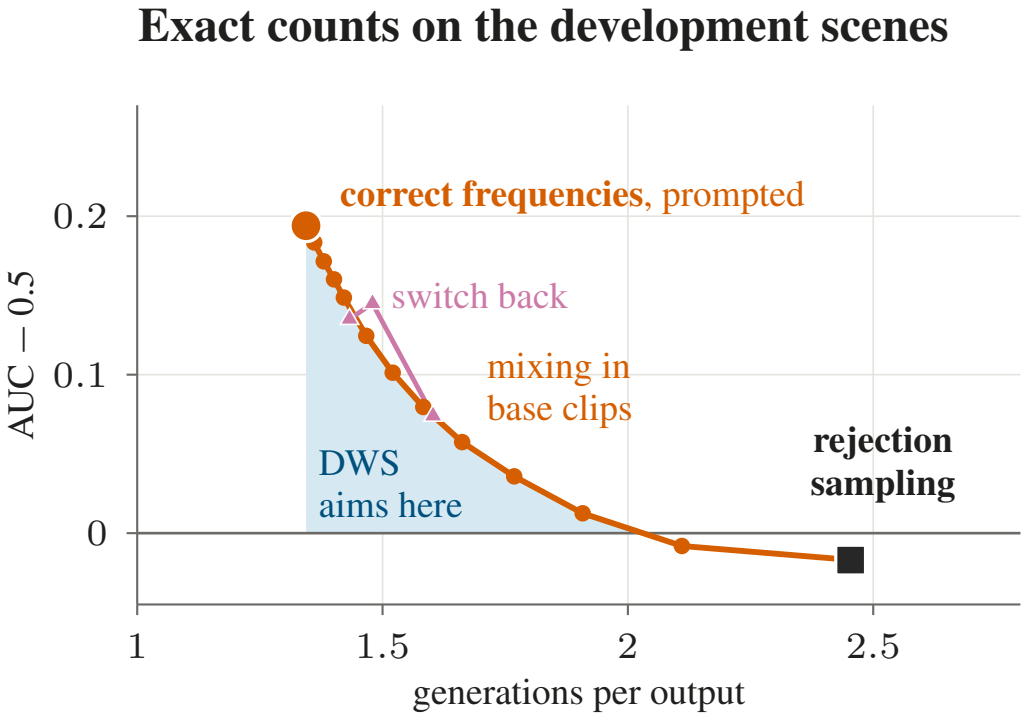
\begin{figure}[h]
\centering
\begin{tikzpicture}
\begin{axis}[p2style, name=b, width=2.3in,
  xmin=1, xmax=2.8, ymin=-0.045, ymax=0.27, xtick={1,1.5,2,2.5}, ytick={0,0.1,0.2},
  yticklabel style={/pgf/number format/fixed}, xmajorgrids, ymajorgrids,
  xlabel={generations per output}, ylabel={AUC$\,-\,$0.5}, ylabel style={yshift=-4pt}, xlabel style={yshift=3pt},
  title={Exact counts on the development scenes}]
  \fill[cSteer!16] (axis cs:1.344,0) -- (axis cs:1.344,0.194) -- (axis cs:1.361,0.183) -- (axis cs:1.380,0.172)
    -- (axis cs:1.401,0.160) -- (axis cs:1.421,0.149) -- (axis cs:1.467,0.125) -- (axis cs:1.521,0.101)
    -- (axis cs:1.583,0.080) -- (axis cs:1.662,0.057) -- (axis cs:1.768,0.036) -- (axis cs:1.908,0.013)
    -- (axis cs:2.033,0) -- cycle;
  \node[anchor=south west, font=\scriptsize, text=cSteer!70!black, align=left, inner sep=1.5pt] at (axis cs:1.352,0.004) {\method\\aims here};
  \draw[fiberMute, line width=0.5pt] (axis cs:1,0) -- (axis cs:2.8,0);
  \addplot[cPrompt, line width=1.1pt, mark=*, mark size=1.0pt, mark options={fill=cPrompt, draw=cPrompt}]
    table[x=cost, y expr=\thisrow{auc}-0.5]{fig/data/cost_frontier.csv};
  \node[anchor=south west, font=\scriptsize, text=cPrompt, align=left, inner sep=1pt] at (axis cs:1.70,0.062) {mixing in\\base clips};
  \addplot[cHand, line width=0.9pt, mark=triangle*, mark size=2.0pt, mark options={draw=white, line width=0.3pt}]
    table[x=cost, y expr=\thisrow{auc}-0.5]{fig/data/cost_handback.csv};
  \node[anchor=west, font=\scriptsize, text=cHand, inner sep=1.5pt] at (axis cs:1.50,0.150) {switch back};
  \addplot[only marks, mark=*, mark size=3.0pt, cPrompt, mark options={draw=white, line width=0.6pt}] coordinates {(1.344,0.194)};
  \node[anchor=west, font=\scriptsize, text=cPrompt, align=left, inner sep=2pt] at (axis cs:1.39,0.212) {\textbf{correct frequencies}, prompted};
  \addplot[only marks, mark=square*, mark size=2.8pt, cBase, mark options={draw=white, line width=0.6pt}] coordinates {(2.454,-0.017)};
  \node[anchor=south, font=\scriptsize, text=fiberInk, align=center, inner sep=2pt] at (axis cs:2.52,0.012) {\textbf{rejection}\\\textbf{sampling}};
\end{axis}
\end{tikzpicture}
\caption{\textbf{Mixing base clips into prompted ones only slides along the line between the prompt and \rejsamp.} Ways
to get exact counts on the six development scenes, by \cost and by how far their clips move from the model's own; the
shaded region below the line is where a better fix must land.}
\label{fig:price}
\end{figure}
\begin{table*}[t]
\centering
\footnotesize
\setlength{\tabcolsep}{4pt}
\begin{tabular}{ll cccccc}
\toprule
scene & outcomes & \wan & \sana & \ltx & \cogx & \hunyuan & \nano \\
\midrule
\csname @@input\endcsname fig/data/scene_matrix_rows.tex 
\bottomrule
\end{tabular}
\caption{\textbf{Nine scenes on six open models.} One base screen of 60 to 300 clips per cell, with the judge's validity.
Gray: the scene did not enter. \method against the outcome prompt at equal \cost, in $\Delta$AUC averaged over color and
gray features: \textcolor{cSteer}{\textbf{ahead}} by more than 0.1, or tie within 0.1; no effect: no fix moved the
missing outcome; \textcolor{cSteer}{moves}: \method raised it without an equal-\cost comparison. Dashes: not screened. The \nano card and marble cells are registered test pairs; the registered Galton pair, scene A20, is not a cell
here. $^\ddagger$Extended once after the first results; on its registered first batch the \nano card pair tied, as predicted.}
\label{tab:scenes}
\end{table*}

\begin{figure*}[h]
\centering
\includegraphics[width=\textwidth]{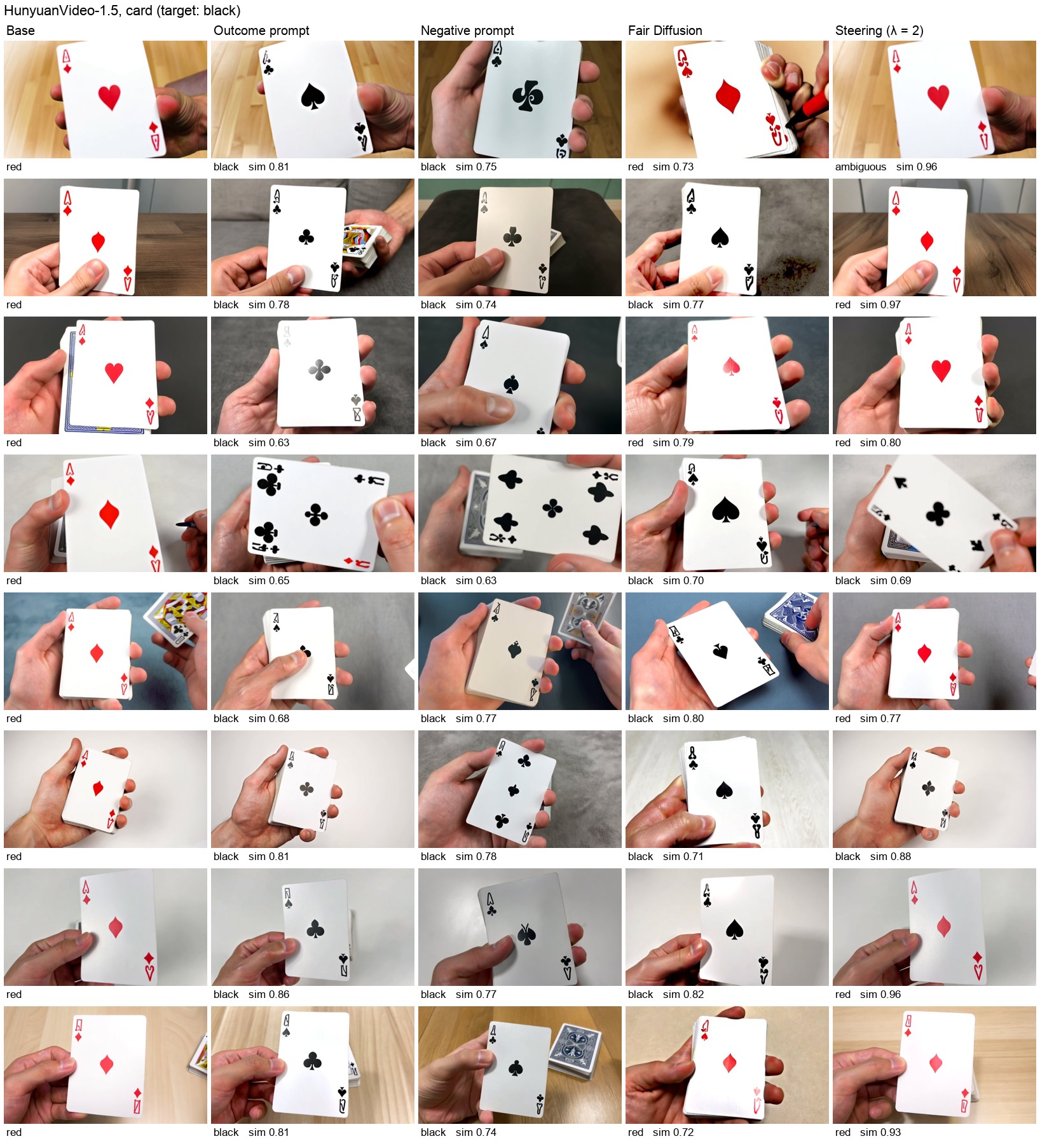}
\caption{\textbf{Same seeds, four ways.} \hunyuan cards, black wanted: the first eight base seeds
judged red, each run with the outcome prompt, a negative prompt naming red, Fair Diffusion toward black and \method at
$\lambda=2$ until step 3 of 30, the row labelled Steering in the image. Labels: the GLM judge; sim: raw cosine of DINOv2-S features to the base frame, not rescaled as in
\mcref{fig:teaser,fig:per-seed}, mean 0.75,
0.73, 0.76 and 0.87 for the four fixes. Seeds are in seed order, not chosen by appearance.}
\label{fig:same-seed-all}
\end{figure*}

\begin{table*}[t]
\centering
\scriptsize
\setlength{\tabcolsep}{2.3pt}
\begin{tabular}{@{}ll cc c cccc cc ccc@{}}
\toprule
 & & & & prompt & \multicolumn{4}{c}{$\Delta$AUC at \method's \cost $\downarrow$} & \method ahead & over all & \multicolumn{3}{c}{\shortstack{VBench subject\\consistency}} \\
\cmidrule(lr){6-9}\cmidrule(lr){12-14}
model & scene, rare outcome & rare share & cheaper $\uparrow$ & alone & \textbf{\method} & prompt & Fair Diffusion & neg.\ prompt & by (s.e.) & outcomes & base & \method & prompt \\
\midrule
\csname @@input\endcsname fig/data/steer_rows_full.tex 
\bottomrule
\end{tabular}
\caption{\textbf{At equal \cost, \method shifts the rare outcome's clips less than the \outprompt where the prompt
rewrites the picture, and ties elsewhere.} Rows sorted by the prompt's own $\Delta$AUC; groups set after the data. Cheaper: rejection
sampling's \cost over \method's. Cheaper fixes mixed with base clips down to \method's \cost, $^{\circ}$dearer ones at
their own; lowest in bold. Over all outcomes: the advantage weighted by the rare outcome's target share, as other
outcomes come from base draws, \cref{alg:steer}; a dash: too few clips. Standard errors omit batch variation, \scref{supp:batchvar}.
VBench subject consistency of the valid clips, as in \mcref{tab:all}.
$^\dagger$Predicted before the data. $^\ddagger$Extended once, \scref{tab:steer-extensions}.}
\label{tab:steer}
\end{table*}

\paragraph{All numbers.}
\Cref{tab:steer-supp} adds gray features, standard errors and the outcome prompt at its own \cost.
\Cref{fig:pareto-pairs} draws every pair by \cost and $\Delta$AUC against its own mixing line, as \cref{fig:wan-frontier}
does for \wan cards.
\Cref{fig:pairs-summary} sets each pair's equal-\cost advantage on the outcomes tested in \mcref{tab:steer}, the rare one
on card draws, beside the same advantage over all outcomes, a classifier reading of the \fibershift summed over outcomes
with weights $\mustar(y)$ (exploratory). Under \mcref{alg:steer} both \method and the mixed prompt take the other
outcomes' clips from base draws, which are the \basemodel's own, so the advantage over all outcomes is the rare
outcome's advantage times its target share. It is beyond two standard errors on the four card pairs, at half the rare
outcome's advantage, and within two standard errors of zero on every other pair; it is not read where the rare outcome
has too few clips, the \wan Galton board, \ltx bottles and the \sana coin, as in the last column of \mcref{tab:steer}.
Numbers: \texttt{paper/figsrc/steer/quota\_split.py}; the reading under the earlier scheme, with every quota from
steered draws, is in \texttt{all\_outcome\_shift.py}.

\begin{table*}[h]
\centering
\footnotesize
\begin{tabular}{ll cc cc c cc}
\toprule
 & & \multicolumn{2}{c}{\method $\Delta$AUC (s.e.)} & \multicolumn{2}{c}{outcome prompt $\Delta$AUC} & prompt & \multicolumn{2}{c}{advantage} \\
\cmidrule(lr){3-4}\cmidrule(lr){5-6}\cmidrule(lr){8-9}
model & scene & color & gray & color & gray & cheaper & color & gray \\
\midrule
\csname @@input\endcsname fig/data/steer_rows_supp.tex 
\bottomrule
\end{tabular}
\caption{\textbf{\method, all numbers.} Advantage: $\Delta$AUC of the outcome prompt mixed with base outputs down to
\method's \cost, minus \method's. Daggers: the registered test pairs. Double daggers: extended once after the first
results, pooled data; first batch and new batch alone in \cref{tab:steer-extensions}.}
\label{tab:steer-supp}
\end{table*}

\paragraph{Robustness of the consistency relation.}
The relation is largely built in: the advantage is the prompt's mixed-down $\Delta$AUC minus \method's, and the consistency
is one minus twice the prompt's $\Delta$AUC. The prompt's term alone correlates with the consistency at $r=-0.93$, while
\method's own $\Delta$AUC, mean 0.067, correlates with the prompt's at $r=0.43$. What the data add is that \method's $\Delta$AUC
stays below 0.21 on every pair while the prompt's reaches 0.43. Over the \StatN pairs of \cref{tab:steer-supp} without the three test pairs (color and gray averaged, as in \mcref{fig:steer-consistency}),
Pearson $r=\StatR$, leave-one-out $r$ ranges from $\StatLooMin$ to $\StatLooMax$, Spearman $\rho=\StatRho$, and exact
permutation tests over all \StatOrderings orderings give $p=\StatPr$ for $r$ and $p=\StatPrho$ for $\rho$ (two-sided). The
pooled advantage is $\StatFixed\pm\StatSeFixed$ under fixed effects ($z=\StatZFixed$) and $\StatRandom\pm\StatSeRandom$
under DerSimonian--Laird random effects ($z=\StatZRandom$; Cochran's $Q=\StatQ$ on \StatDf degrees of freedom,
$I^2=\StatIsq\%$): the pairs differ more than their standard errors allow, so we report where \method helps, not an
average advantage. \StatPos of \StatN advantages are positive; the cards of \wan, \cogx and \hunyuan are the only ones beyond two standard errors,
and \cogx marbles is the clearest failure (\method's $\Delta$AUC 0.14 against 0.04 for the outcome prompt at its own,
lower \cost). Two decisions followed results: the three card extensions, and the entries after a top-up or under the
first version of the rule. Undoing either leaves the pooled advantage positive: on first batches alone it is
$\StatFirstRandom\pm\StatFirstSe$, and over the \StatFinalN pairs that pass the final rule, without \sana coins, \ltx
bottles and the \wan urn, $\StatFinalRandom\pm\StatFinalSe$ (random effects). \method's own $\Delta$AUC exceeds twice its
standard error on \StatShiftTwoSe of the \StatShiftN pairs, \wan and \cogx cards and the \nano Galton board, on
color. Numbers: \texttt{paper/figsrc/steer/steer\_stats.py}.

\paragraph{Motion of steered clips.}
The motion readouts of \mcref{sec:p2-fibers}, registered for outcome prompts, are applied here to \method, as an
exploratory check with the same frozen code: five readouts per clip from frame differences, standardized by the base
clips of the same outcome, and the $\Delta$AUC of a classifier on them. \Cref{tab:steer-motion} lists every pair, on the
outcomes both arms have; the arms differ in their cells, since the outcome prompt yields almost no clip of the other
outcome. Over the 15 shared cells, motion separates steered clips from base clips at $p\leq.05$ in two, the cards of \cogx
and \hunyuan, and prompted clips in 3; the mean $\Delta$AUC is 0.025 for \method and 0.057 for the outcome prompt, and
\method's is the lower in 5 of the 10 pairs. On the cards of \wan, \cogx and \hunyuan it is 0.044 against 0.124, and
both arms come to rest earlier than base clips, by 0.20 and 0.35 standard deviations; on \nano cards neither arm moves
the settling time. The cells are small, so this check has little power. The \wan references are the base screens on the
arms' frames path, and the card scenes of \cogx, \hunyuan and \nano use the pooled data of their extensions.
\begin{table}[h]
\centering\scriptsize
\setlength{\tabcolsep}{0.5pt}
\begin{tabular*}{\linewidth}{@{\extracolsep{\fill}}l l c c c c@{}}
\toprule
 & & \multicolumn{2}{c}{motion, $\Delta$AUC} & \multicolumn{2}{c}{settling time, SD} \\
\cmidrule(lr){3-4}\cmidrule(l){5-6}
model & scene & prompt & \method & prompt & \method \\
\midrule
\csname @@input\endcsname fig/data/steer_motion_rows.tex
\bottomrule
\end{tabular*}
\caption{\textbf{Motion of steered and prompted clips} against base clips of the same outcome, mean over cells.
Settling time: shift of the readout in standard deviations of the base clips; negative means earlier. Exploratory;
numbers: \texttt{paper/figsrc/steer/steer\_motion.py}.}
\label{tab:steer-motion}
\end{table}

\paragraph{The outcome prompt inside the same window.}
Guidance limited to an interval~\cite{kynkaanniemi2024guidanceinterval} combined with the outcome prompt amounts, in our
setting, to the outcome prompt at full guidance in the decision window followed by the base prompt, which is also
attribute switching at a transition step~\cite{choi2024fair} with the switch at the measured window end. We ran this arm on
six scenes: \wan cards (2026-10-29), \nano cards and the \nano Galton board (2026-10-30), and, by a plan fixed before
their data, the \wan urn and Galton board and \cogx cards (2026-11-01 and 11-02). On \wan and \nano it runs with the
\method code at a strength equal to the guidance scale, so that the update in the window is
$v_\varnothing+g(v_{c+y}-v_\varnothing)$; on \cogx, whose guidance scale changes at every call, the conditional half of
the batch is replaced by the outcome prompt's prediction in the window, which gives the same update. Each arm is mixed
with base outputs down to \method's \cost, as in \mcref{tab:steer}, counting the extra model call this implementation
makes; without it the advantages change by at most 0.01. \Cref{tab:steer-interval} gives every scene. \method changes
the clips less on the three card scenes and on both Galton boards, on both feature sets, and the two tie on the \wan
urn, where the outcome prompt keeps the picture. Pooled over the six scenes with inverse-variance weights, \method is
ahead by $+0.104\pm0.025$, the same under random effects (Cochran's $Q=5.1$ on 5 degrees of freedom); the window alone
does not explain the gain. The \cogx and \nano card rows use the references of their extensions below; on the first
\nano batch the windowed prompt had looked ahead. Numbers: \texttt{paper/figsrc/steer/steer\_interval.py}.

\begin{table*}[!t]
\centering
\footnotesize
\setlength{\tabcolsep}{5pt}
\begin{tabular}{ll c cc cc cc}
\toprule
 & & & \multicolumn{2}{c}{\cost per output} & \multicolumn{2}{c}{$\Delta$AUC, color} & \multicolumn{2}{c}{\method ahead by} \\
\cmidrule(lr){4-5}\cmidrule(lr){6-7}\cmidrule(lr){8-9}
model & scene, missing outcome & window & windowed prompt & \method & windowed prompt & \method & color (s.e.) & gray (s.e.) \\
\midrule
\csname @@input\endcsname fig/data/steer_interval_rows.tex
\bottomrule
\end{tabular}
\caption{\textbf{At equal \cost, \method changes the clips less than the outcome prompt limited to its window on five of
six scenes.} Windowed prompt: interval guidance, or attribute switching~\cite{choi2024fair} at the window end. \Cost:
generations per missing output, extra calls included. $\Delta$AUC: against base clips of the same outcome, the windowed prompt mixed
down to \method's \cost. Window: the steps of the windowed prompt. On the \wan urn it ran on the first 3 steps, half
of \method's window of 6, by an error in its plan; on every other scene the two windows are equal.
Numbers: \texttt{paper/figsrc/steer/steer\_interval.py}.}
\label{tab:steer-interval}
\end{table*}

\paragraph{Editing a clip instead of steering it.}\label{supp:edit} A clip of the common outcome can also be edited:
re-noised to step $k$ and finished with the \outprompt, as in SDEdit~\cite{meng2022sdedit}. We registered this baseline
before any of its clips (PREREG\_EDIT, 2026-11-11) on the \cogx card pair of \mcref{tab:all}, red wanted, whose window
is steps 0 to 15 of 50. The edit sampler draws a base clip, keeps it if it is red, and edits it if it is black, keeping
the edit if it is judged red. The levels $k=10$, 20 and 30, edit strengths 0.8, 0.6 and 0.4, were fixed in advance, not
tuned to the window. The sources are the 277 black clips among 900 fresh base draws (58 red); each was regenerated
from its seed, and all 277 equal the archived frames. With $r_v=58/900$ and $b_v=277/900$ and a share $q_k$ of edits
judged red, the sampler costs $(1+b_v(K-k)/K)/(r_v+b_vq_k)$ generations per red output; a share $r_v/(r_v+b_vq_k)$ of
its red outputs are base clips, so its shift is that of the edited red clips times the remaining share,
\mcref{prop:measure}(b). \Cref{tab:edit} gives the numbers.

At every level the edit sampler costs more than \method, three times at $k=10$, and from $k=20$ on more than
\rejsamp itself: there an edit almost never turns a card red, 2.6\% and 0.5\% of valid edits, as the window predicts.
At $k=10$ the edited red clips are shifted as much as \method's, 0.22 against 0.20, but half the sampler's red outputs
are base clips, so it shifts by 0.11. Mixed with \rejsamp to the same \cost, 9.3 generations, \method shifts by 0.10;
the difference, $0.015\pm0.042$ ($z=0.35$; gray $0.008$, $z=0.18$), is within noise. The registered prediction that the
edit sampler costs more held at every level; the prediction that it also shifts the clips more, at $k=10$ and 20, did
not, and by the registration's rule the comparison of shifts is inconclusive. The \outprompt mixed to 9.3 generations
shifts by 0.19, so the edit sampler also lies below the mixing line, at three times \method's \cost. Numbers:
\texttt{paper/figsrc/steer/edit\_numbers.py}.

\begin{table*}[!t]
\centering
\footnotesize
\setlength{\tabcolsep}{5pt}
\begin{tabular}{l ccc c cc cc}
\toprule
 & & & & & \multicolumn{2}{c}{$\Delta$AUC, color (s.e.)} & \multicolumn{2}{c}{at equal \cost} \\
\cmidrule(lr){6-7}\cmidrule(lr){8-9}
arm & valid & red among valid & $q_k$ & \cost per red & edited red clips & all red outputs & \method mixed & difference ($z$) \\
\midrule
edit, $k=10$ & .52 & .44 & .228 & 9.27 & .22 (.06) & .11 (.03) & .10 & $+.015$ (0.35) \\
edit, $k=20$ & .71 & .026 & .018 & 16.90 & \multicolumn{4}{c}{5 red edits: not computed} \\
edit, $k=30$ & .79 & .005 & .004 & 17.11 & \multicolumn{4}{c}{1 red edit: not computed} \\
\midrule
\method & & & & 3.09 & & .20 (.05) & & \\
\outprompt & & & & 1.52 & & .43 (.02) & & \\
\rejsamp & & & & 15.26 & & 0 & & \\
\bottomrule
\end{tabular}
\caption{\textbf{Editing a black clip into a red one costs more than \method and, at equal \cost, shifts red clips as
much.} \cogx cards, red wanted, 277 black sources, each edited at three levels (PREREG\_EDIT). Valid and red: shares of
the 277 edits as judged; $q_k$: edits judged red per edit. \Cost: generations per red output of the edit sampler, which
edits only the black base draws. Edited red clips: the edits judged red against base red clips; all red outputs: with
the base red clips the sampler keeps unedited. \method mixed: \method mixed with \rejsamp to the edit sampler's \cost;
difference: edit sampler minus that, with its $z$. Gray features at $k=10$: .19, .10, difference $+.008$ ($z=0.18$).}
\label{tab:edit}
\end{table*}

\paragraph{Larger samples for three card scenes.}
After the first results, we decided to extend three card comparisons once, by sizes fixed and logged
before their data: \cogx cards by 550 base and 160 steered clips, \nano cards by 2{,}000 and 600, and \hunyuan cards by
440 and 240, all on fresh seeds and with the settings of the first batch, after a check that regenerated stored base
clips byte for byte. Because the decision followed the first results, \cref{tab:steer-extensions} gives each scene three
ways: the first batch, the pooled data, which \mcref{tab:steer} and the statistics use, and the new batch alone, which
the decision to extend cannot have favored. On \cogx cards the pooled reference holds 57 red base clips instead of 23 and
\method 119 red clips instead of 57. \method's own $\Delta$AUC grows from 0.16 to 0.20 on color, and its advantage over the
outcome prompt at equal \cost stays near 0.2 while its standard error halves: $+0.18\pm0.06$ on color and $+0.19\pm0.06$ on
gray pooled, and $+0.23\pm0.08$ and $+0.21\pm0.08$ in the new batch alone. On \nano cards the pooled
reference holds 121 black base clips instead of 35 and \method 100 instead of 29. \method's own $\Delta$AUC falls from 0.17
to 0.05 on color, so the first-batch value was inflated by its small reference, and its advantage over the outcome
prompt at equal \cost moves from a tie, $-0.03$, to $+0.14\pm0.06$ on color and $+0.10\pm0.07$ on gray; the new batch
alone gives $+0.17\pm0.07$ and $+0.15\pm0.07$. The registered check of this pair used the first batch and keeps its
verdict; the extended advantage, 0.12 averaged over color and gray, still lies inside the interval it predicted, $-0.06$
to $+0.22$. On \hunyuan cards the pooled reference holds 96 black base clips instead of 31 and \method 94 instead of 31.
\method's own $\Delta$AUC moves from $-0.23$ to 0.00 on color, so the first batch's negative value also came from its small
reference, and its advantage moves from $+0.44\pm0.12$ to $+0.21\pm0.07$ on color and stays at $+0.21\pm0.07$ on gray;
the new batch alone gives $+0.16\pm0.08$ and $+0.20\pm0.08$. Numbers: \texttt{paper/figsrc/steer/steer\_extensions.py}.

\begin{table*}[!t]
\centering
\footnotesize
\setlength{\tabcolsep}{3.8pt}
\begin{tabular}{ll cc c cc cc}
\toprule
 & & \multicolumn{2}{c}{clips of the missing outcome} & & \multicolumn{2}{c}{$\Delta$AUC, color} & \multicolumn{2}{c}{\method ahead by} \\
\cmidrule(lr){3-4}\cmidrule(lr){6-7}\cmidrule(lr){8-9}
scene & data & base & steered & cheaper & \method & prompt at its \cost & color (s.e.) & gray (s.e.) \\
\midrule
\csname @@input\endcsname fig/data/steer_extension_rows.tex
\bottomrule
\end{tabular}
\caption{\textbf{Three card scenes extended once}, by sizes fixed before their data and decided after the first results.
Base and steered: valid clips of the missing outcome in the reference and in the \method arm. Cheaper: generations per
missing output of rejection sampling over \method's. Prompt at its \cost: the outcome prompt mixed with base outputs down to
\method's \cost. Numbers: \texttt{paper/figsrc/steer/steer\_extensions.py}.}
\label{tab:steer-extensions}
\end{table*}

\paragraph{The window on \nano.}
After the registered tests we asked the window question again on \nano, exploratory, with 300 new clips per arm: on
the Galton board of the second registered test, left wanted, where the rule's window is the first 18 of 25 steps, and on
cards, black wanted, where it is the first 12 (\cref{tab:steer-window-nano}). At $\lambda=2$ the window was halved or
made 1.5 times as long. A fourth arm used the outcome prompt at full guidance, $\lambda=6$ equal to the guidance scale,
inside the rule's window and the base prompt after it. On the Galton board the rule's window is again the cheapest per
output. Half of it raises left only to 19\% of valid clips, at about half the saving, and six more steps add nothing,
38\% against 40\%, with clip changes within noise of the rule's. The outcome prompt inside the window gives 83\% left,
12 times cheaper than rejection sampling, but changes the clips almost as much as the full outcome prompt, $\Delta$AUC 0.32
against 0.35. Mixed down to \method's \cost it gives 0.26 against 0.14 for \method, as on \wan cards. On cards the rule
stopped too early. Six more steps raise black from 22\% to 44\% of valid clips and nearly halve the \cost per black card,
and the clips change no more, 0.07 against 0.05 on color and 0.03 against 0.05 on gray. Here the outcome prompt inside
the window, then the base prompt, gives 85\% black at $\Delta$AUC 0.22, below the full outcome prompt's 0.32, and mixed
down to \method's \cost 0.12 against 0.05. Half the window raises black only to 9\%, and its 17 black clips are the most
changed, 0.19. The card rows use the pooled references of the card extension below, 121 base black cards; the rule row
pools both \method batches, 900 clips. On the first batch alone, with 35 base black cards, the windowed prompt had
looked ahead of \method, 0.06 against 0.14 averaged over color and gray, within that batch's noise.

\begin{table}[h]
\centering
\footnotesize
\setlength{\tabcolsep}{3pt}
\begin{tabular}{l cc c cc c}
\toprule
steered steps & share & validity & cheaper & \multicolumn{2}{c}{$\Delta$AUC} & ahead \\
\cmidrule(lr){5-6}
of 25 & & & & color (s.e.) & gray & \\
\midrule
\csname @@input\endcsname fig/data/steer_window_nano_rows.tex 
\bottomrule
\end{tabular}
\caption{\textbf{The window on \nano}, exploratory, 300 clips per arm, $\lambda=2$ unless marked; card rows on the
pooled references of the card extension, the rule row with 900 clips. Share: the missing
outcome among valid clips. Cheaper: generations per missing output of rejection sampling over the arm's, extra calls
included. $\Delta$AUC: of the arm's clips of the missing outcome against base clips of that outcome. Ahead:
the outcome prompt mixed down to the arm's \cost minus the arm, over the registered cells, Galton left and middle and
card black; positive means the arm changes the clips less. Prompt: the outcome prompt at full guidance in the window,
then the base prompt. Numbers: \texttt{paper/figsrc/steer/window\_nano.py}.}
\label{tab:steer-window-nano}
\end{table}

\paragraph{Registered out-of-sample check.}
On 2026-10-28, before any steered or prompted \nano clip existed, we registered a prediction for the two \nano
pairs the sweep had selected, cards with black missing and marbles with yellow missing (\texttt{PREREG\_PREDICT.md}).
The fit to the nine pairs, advantage $=-0.085+0.819\,T_{\text{prompt}}$ with residual SD 0.054, gives each new pair a
95\% prediction interval from its own $T_{\text{prompt}}$; the check holds if both observed advantages fall inside.
The measurement repeats the nine pairs' exactly, with cells, costs and mixture share fixed in the frozen script
\texttt{scripts/predict\_check.py} (SHA-256 prefix 35ca2947e2baea2c). Cards: $T_{\text{prompt}}=0.201$, predicted
$+0.079$ $[-0.056,+0.215]$, observed $-0.021$; marbles: $T_{\text{prompt}}=-0.006$, predicted $-0.090$
$[-0.241,+0.061]$, observed $-0.011$. Both lie inside, and both are ties as predicted. Both new pairs were predicted
to tie, so this check does not test a predicted win; costs per output fall 2.2 and 1.6 times against rejection sampling. The card
pair was later extended once, after this result, by a size fixed before its data (below): with 3.5 times the base black
cards its advantage is 0.12, closer to the prediction and still inside its interval; the registered verdict stands on the
registered data.

\paragraph{Registered predicted win off the cards.}
The wins among the first nine pairs were all card draws, so the trend was tested on a non-card scene where the prompt
rewrites the picture.
On 2026-10-29, before any clip of its arms existed, we registered a second check (\texttt{PREREG\_PREDICT2.md}).
The scene was fixed from existing data alone. Of the nine non-card scenes whose outcome prompt was known to shift the
clips strongly, one met the entry rule of the \method section with a prompt that also moves the outcome: \nano
image-to-video on the PAWBench Galton board A20, with three bins and the left bin missing. Its base clips land left in 6.5\% of valid clips. The design
repeats the nine pairs: 400 base clips, 200 with the outcome prompt, the window from the commitment curve, here steps
0--17 of 25, and 300 steered clips at the usual strength. The frozen script \texttt{scripts/predict\_check2.py}
(SHA-256 prefix 33413d8517f0c161) fixed the decision: a predicted win counts only if the observed advantage is above
0.1 and above the lower end of its 95\% prediction interval. The outcome prompt shifts the clips by
$T_{\text{prompt}}=0.344$, so the fit predicts $+0.196$ $[+0.054,+0.339]$, a win. Observed: $+0.156$. \method raises
left from 6.5\% to 40\% of valid clips and costs 5.2 times less per left output than rejection sampling; its clips sit at
$T=0.14$, against 0.29 for the outcome prompt mixed down to the same \cost. The check is confirmed, and the scene
counts as the requested non-card win. The run's first check of the code failed before any clip existed, from bf16
rounding in the combined update; the fix, computing it in float32, is recorded in the registration. Over all twelve
pairs the correlation with consistency is $-0.95$, and $-0.96$ on ranks. The three registered pairs are marked with
daggers in \cref{tab:steer-supp} and \mcref{tab:steer}.

\paragraph{New scenes, screened and predicted before steering.}\label{supp:newscenes}
To test the small-batch rule on scenes outside the earlier sweeps, we wrote six new \wan scenes that reuse a judge
question, in two rounds; plan, entry rule and prediction rule were logged before any clip existed, and every screen is
reported. Round one, scenes with a fair \outdist: a gumball machine, green or yellow, 1:1 (green 35\% of valid clips,
imbalance 1.41, below the entry threshold of 1.5); a coin spun on its edge (50\% heads, no imbalance); a pachinko board
with three cups, 1:2:1 (77\% of clips invalid; after the one allowed extension to 240 clips, imbalance 1.48). None
entered. In the entered scenes of the paper the model ignores the \outdist the prompt states, so round two stated one
against the model's habit: a gumball machine with three green gumballs for every yellow one; a jar of 8 green and
2 yellow marbles (green 54\%, imbalance 1.49); a wheel whose red sector covers half (7\% valid). The gumball machine
entered: green in 32\% of 240 valid base clips against the stated 75\%, 3.9 generations per green output by rejection
sampling. Rule, fixed before the data: 64 outcome-prompt clips, then ``\method ahead'' if their $\Delta$AUC against
base green clips is at least 0.30, a tie below 0.25. The small batch read $-0.002$ (s.e.\ 0.10, 48 against 25 green
clips): a predicted tie, logged before any steered clip. With the window from its commitment curve, steps 0--5 of 30,
and $\lambda=2$, \method raises green to 74\% of valid clips, 2.1 times cheaper per green output than rejection
sampling, and its green clips sit at $\Delta$AUC $-0.01$ (s.e.\ 0.07); the outcome prompt, on 200 clips, sits at
0.17 (0.05), 0.13 when mixed down to \method's \cost. The advantage, $+0.14$ (s.e.\ 0.08), is 1.8 standard errors on
color and 2.1 on gray features: by the two-standard-error usage of \mcref{sec:main-results} a tie, so the prediction
held, narrowly; by the word rule of the first registered check (ahead above 0.1) it would count as ahead. The small
batch underestimated the prompt's shift, 0.17 on the full batch, which still falls in the rule's tie zone, and the
fit above predicts $+0.05$ from it, with the observed value inside its interval. Two script errors were fixed before
any steered clip existed: a variable overwritten in the readout, and a window read from two of the seven regeneration
levels. Exploratory. Numbers: \texttt{wan\_gumgreen\_steer.json} in
\texttt{artifacts/e4/method\_search/wan}.

\paragraph{Whole clips and a second distance.}
The two-sample test of \mcref{tab:steer} reads the last frame. \Cref{tab:steer-video} repeats every comparison on two
whole-clip features stored with each clip, V-JEPA (one embedding of the clip) and DINOv2 averaged over four frames
spread across it, each with the classifier statistic and a kernel distance (MMD, Gaussian kernel, median bandwidth;
like $T$ it is linear in the share of a mixture, so the equal-\cost comparison carries over). The picture is the same:
\method's advantage is positive on \wan and \cogx cards under every feature and distance and largest there on the
classifier statistic, near zero on \sana marbles and \ltx bottles, and negative on \cogx marbles; it correlates with
the outcome prompt's before-after consistency $C$ (from last frames) at $r$ between $-0.69$ and $-0.91$ over the four
whole-clip readouts. The \wan references are the base screens on the arms' frames path and the \cogx card row uses
the pooled data of its extension. On clips both judges
accept (below), \wan cards (0.10 against 0.32), \sana coins and \cogx marbles keep their direction; the \wan Galton
board turns against \method (0.13 against 0.04, with 19 steered clips of the cell), and \cogx cards cannot be tested
(two base clips of red).

\begin{table*}[h]
\centering
\footnotesize
\begin{tabular}{ll c cc cc}
\toprule
 & & last frame & \multicolumn{2}{c}{V-JEPA (whole clip)} & \multicolumn{2}{c}{DINOv2, mean of 4 frames} \\
\cmidrule(lr){3-3}\cmidrule(lr){4-5}\cmidrule(lr){6-7}
model & scene & $\Delta$AUC & $\Delta$AUC & MMD & $\Delta$AUC & MMD \\
\midrule
\csname @@input\endcsname fig/data/steer_video_rows.tex 
\bottomrule
\end{tabular}
\caption{\textbf{\method's advantage at equal \cost on whole-clip features} in each statistic (outcome prompt mixed with base
outputs down to \method's \cost, minus \method; positive favors \method; standard errors in parentheses). Last frame: color
DINOv2-S as in \mcref{tab:steer}. Numbers: \texttt{paper/figsrc/steer/video\_level.py}.}
\label{tab:steer-video}
\end{table*}

\paragraph{A second judge.}
For the seven pairs of \cref{tab:steer-judge}, every clip of the \method and outcome-prompt arms and every base
clip was judged again by the protocol's audit judge $\Jtwo$ (claude-opus-5.5, one vote, the same frames and prompt). \Cref{tab:steer-judge} shows
three things. The outcome is not in question: where both judges accept a clip they name the same outcome in 91--100\%
of cases. Validity is: $\Jtwo$ is stricter and keeps 50--92\% of the clips GLM accepts. And $\Jtwo$ does not favor
\method: it keeps \method clips at the rate of base clips (largest gap 0.07, in both directions), while it keeps
outcome-prompt clips less often on \wan Galton boards and \sana marbles. \method's saving over rejection sampling is the
same or larger under $\Jtwo$ where the deficit outcome has enough clips (\wan cards and Galton boards, \sana marbles,
\cogx cards, where $\Jtwo$ accepts 2 of the 23 base clips GLM calls red), slightly smaller on \cogx marbles, and not
measurable on \sana coins and \ltx bottles, where $\Jtwo$ finds 1--14 deficit clips per arm. Over the seven pairs the
median saving is the same under either judge, 1.6 times (1.63 under GLM, 1.64 under $\Jtwo$).

\begin{table*}[h]
\centering
\footnotesize
\begin{tabular}{ll c ccc c cc c}
\toprule
 & & base validity & \multicolumn{3}{c}{GLM-valid clips $\Jtwo$ keeps} & outcome & \multicolumn{2}{c}{deficit clips} & \method cheaper \\
\cmidrule(lr){4-6}\cmidrule(lr){8-9}
model & scene (deficit) & GLM / $\Jtwo$ & base & \method & prompt & agreement & base & \method & GLM / $\Jtwo$ \\
\midrule
\csname @@input\endcsname fig/data/steer_judge_rows.tex 
\bottomrule
\end{tabular}
\caption{\textbf{\method's saving over rejection sampling depends on which clips each judge calls valid.} The saving
divides the generations per deficit output of rejection sampling by \method's, and each counts only the clips a judge
accepts as valid and of the deficit outcome, so the saving moves when the two judges reject base and steered clips of
that outcome at different rates. Its median over the seven pairs is 1.6 times under either judge, and on four of them it
moves by at most 0.2. On \cogx cards $\Jtwo$ finds 2
red base clips where GLM finds 23, but 33 red \method clips where GLM finds 57, so the saving rises from 4.3 to 28.7
times; on \ltx bottles it finds 6 base and 1 \method clip of the deficit outcome where GLM finds 26 and 10, so the
saving falls from 1.1 to 0.5 times. Both extremes rest on one or two clips.
GLM: the selector judge of the \method experiments; $\Jtwo$: claude-opus-5.5. Outcome agreement: lowest
over the three arms, on clips both judges call valid. Deficit clips: counts under GLM / $\Jtwo$. \method cheaper:
the saving, extra calls included. The \cogx card row is that of the first batch: the second judge did not label the extensions. Numbers:
\texttt{paper/figsrc/steer/judge\_sensitivity.py}.}
\label{tab:steer-judge}
\end{table*}

\paragraph{End-to-end \cost.}
\method needs a set-up the other levers do not: the commitment curve that ends its window (every source clip
re-noised at each level and finished). \Cref{tab:steer-cost} adds it, in generation equivalents (one full sampling run
with CFG; judge calls equal generations). \method becomes cheaper than rejection sampling after 3--35 outputs of the
deficit outcome, 372 on the \wan urn; for one task of 24 outputs it is cheaper in six of nine pairs and dearer on \wan cards, the \wan urn and \ltx
bottles; for 1{,}000 outputs the set-up adds at most 0.17 per output. The outcome prompt is always cheapest and needs no
set-up, but shifts the clips of each outcome (\mcref{tab:steer}).

\paragraph{\Cost of a full output set.}\label{supp:fullset} The costs above count generations per output of the rare
outcome, which \mcref{alg:steer} leaves unchanged. Counted per output of a full set at the target \outdist, from the
measured rates of each arm, \mcref{alg:steer} needs 1.2 to 2.4 times fewer generations than rejection sampling on the six
two-outcome pairs where the rare outcome makes up under a fifth of base clips. On the three where it makes up a quarter
or more, rejection sampling is already cheap: \mcref{alg:steer} needs 2.68 generations against 1.83 on the \wan urn,
5.82 against 5.16 on \cogx marbles and 2.28 against 2.31 on \nano marbles. We therefore recommend rejection sampling
when the rare outcome makes up a quarter or more of base clips. This rule was read off these nine pairs after the data
and has not been tested on new ones; \cref{tab:steer} keeps all twelve pairs. The earlier scheme, every
quota from steered draws, was dearer than rejection sampling on the \wan urn, 3.55, and on \cogx cards, 16.64 against
7.63; it was cheaper than \mcref{alg:steer} on 6 of the 9 pairs, since its steered draws that miss the rare outcome
still fill the other quotas, whose clips then shift too. A variant that also keeps the rare clips of the
unsteered draws, drawing those first and steering only for the rest of the rare outcome's quota, is never dearer than
rejection sampling on these pairs; its rare clips are then partly base clips. Numbers:
\texttt{paper/figsrc/steer/quota\_split.py}.

\begin{table*}[h]
\centering
\footnotesize
\setlength{\tabcolsep}{4pt}
\begin{tabular}{ll ccc c cc c}
\toprule
 & & \multicolumn{3}{c}{per deficit output, no set-up} & \method set-up & \multicolumn{2}{c}{\method per output} & break-even \\
\cmidrule(lr){3-5}\cmidrule(lr){7-8}
model & scene & rejection & outcome prompt & \method & (sources$\times$levels) & $N=24$ & $N=1{,}000$ & $N$ \\
\midrule
\csname @@input\endcsname fig/data/steer_cost_rows.tex 
\bottomrule
\end{tabular}
\caption{\textbf{End-to-end \cost} in generation equivalents per output of the deficit outcome, the same under
\mcref{alg:steer} and the earlier scheme; a full output set is costed in \cref{supp:fullset}. Set-up: the commitment
curve of \method's window. Break-even: the number of deficit outputs after which \method costs less than rejection
sampling. One generation equivalent takes 8--288\,s on one 80\,GB GPU depending on the model (\cref{supp:related}). Numbers: \texttt{paper/figsrc/steer/steer\_cost.py}.}
\label{tab:steer-cost}
\end{table*}

\section{Pre-registrations and deviations}
\label{supp:prereg}

The registrations of \cref{tab:prereg-overview} govern the confirmatory analyses of the paper. Each was committed before
the data it governs existed or, where data existed, before they were analyzed; the exceptions are disclosed below. Every
later change is a dated addendum or deviation. The registration documents call the models M1 to M4: M1 is \wan
(Wan2.2-TI2V-5B), M2 \ltx (0.9.5), M3 \cogx (5B-I2V) and M4 \sana (2B). This supplement uses the model names
instead, and keeps M1 and M2 only for the two sharpening mechanisms of \cref{supp:archive}. The registration documents cite ``the earlier paper'': an unpublished draft of the sharpening analysis of \cref{supp:archive},
whose content is part of this paper. In present numbering,
its property (a) is the power-tilt case of \mcref{lem:tilt}(ii), its ``Thm.~5'' is the special case $\psi=u$ of
\mcref{prop:eval}(b), and its ``Prop.~4'' is the branch-interpolation result, not printed (\cref{prop:S4}). The registration documents and the frozen code are in the code package
of this supplement.

\paragraph{Judges.}\label{supp:prereg-judges}
Deviation~J of PREREG\_ADDED (2026-10-13) replaced the registered judge, gemini-3.8-flash, which refused every request
from that day, by glm-5.3-flash; Deviation~K (2026-10-19) fixed its provider, and scope note~4 (2026-11-01) reran every
analysis of \mcref{sec:prices} on the majority of three pinned calls (\cref{supp:judges-used}). Deviation~J and its
scope notes~3 and~4 kept the registered judge's numbers in this supplement, analysis by analysis, and its verdicts as the
registered ones. Scope note~5 (2026-11-12), the lead author's decision after simulated reviews, departs from this: the
supplement reports only glm-5.3-flash's numbers and verdicts. The two verdicts that differ, P2 and P8 of the guidance
sweep, are marked. Tests whose clips only the registered judge read, and that were not judged again, keep their verdict
without numbers, marked in \cref{tab:prereg-overview,tab:negative}. Scene selections made with the registered judge's
labels stand as made.

\begin{table*}[!t]
\centering
\scriptsize
\setlength{\tabcolsep}{3pt}
\begin{tabularx}{\textwidth}{@{}l l X >{\raggedright\arraybackslash}p{0.27\textwidth}@{}}
\toprule
document & date & content & status at writing \\
\midrule
PREREG\_XMODEL & 2026-10-09 & cross-model replication (H1, H2, H3) and human study; withdraws the zero-shot endpoint & registered before any data of the four models \\
\quad addenda of 2026-10-09 & 2026-10-09 & neutral-control prompts frozen and features at generation; H1 code frozen; \sana added outside the verdicts; (b) secondary analyses and verdict vocabulary; (c) \ltx guidance arm; (d) H2-content co-primary, specificity contrast, $t$ intervals, A/A rule, frozen code, with an erratum & committed before the data they concern \\
\quad addenda (e), (f), (h), (i) & 2026-10-10 & three CaliBench scenes added (29 candidates); full-bench census with frozen summary code; file locations; H2 needs both intervals above 0 and at least 3 scenes & committed before the data they concern \\
\quad addenda (g), (m) & 10-11, 10-12 & human study fixed and frozen with its hashes; never sent to annotators, replaced by the final test (\cref{supp:partB}) & committed before any human response \\
\quad selections, deviation, estimators & 10-10 to 10-12 & \ltx: no eligible scene (an earlier addendum voided); \wan: A-14, A-13, A25; \cogx: none, phase ended after its screen; \sana: two scenes; secondary estimators frozen & committed before any arm data; estimators before their data \\
PREREG\_GSWEEP & 2026-10-09 & \nano guidance sweep, P1--P7 & registered before any clip existed; P2 and P8 supported$^{*}$, the others not detected \\
\quad Deviations 1--3 & 10-09, 10-10 & P1 citation, P6 decomposed, $\Mbase$ per scale, optional CFG-3 prompt arm with P8; appearance control, reading rules (i)--(iii), A-05 re-judge, frozen code, a disclosed partial exposure; 146 lost labels completed & committed before any label of the sweep was analyzed \\
PREREG\_CWS & 2026-10-09 & windowed steering: the outcome prompt in a fixed early window, then the base prompt & failed$^{\dagger}$; dropped \\
PREREG\_PARABAND & 2026-10-11 & paraphrase band of the base prompt on \nano & supported \\
PREREG\_ADDED & 2026-10-11 & commercial-model test, supported pooled; consequence test, supported on \nano and commercial models, B2 not on \wan; seed-twin arms; re-noising amplification & seed twins not run; amplification not analyzed \\
PREREG\_E7 & 2026-10-11 & shared and label-conditioned adapters at CFG 1 and 6, run with the GLM judge by its fail path; the narrowing comes from guidance & run \\
PREREG\_E8 & 2026-10-11 & image-to-video re-noising panel on \nano, generated and judged & not analyzed \\
PREREG\_PROBESEL & 2026-10-14 & probe-gated early selection on two benchmark scenes (\cref{supp:search}) & does not work \\
PREREG\_PROBESEL2 & 2026-10-15 & probe-gated early selection on card draws (\cref{supp:search}) & does not work \\
PREREG\_TILT & 2026-10-18 & Tilt Matching on a guidance-free student (\cref{tab:negative}) & does not work \\
PREREG\_PREDICT & 2026-10-28 & predicted ties for the \nano card and marble pairs (\cref{supp:steer}) & holds \\
PREREG\_PREDICT2 & 2026-10-29 & predicted \method win on the \nano Galton board A20 (\cref{supp:steer}) & holds \\
PREREG\_REPL2 & 2026-10-28 & \fibershift of short outcome sentences on three models (\cref{supp:later-repl}) & not replicated \\
PREREG\_REPL3 & 2026-10-30 & first protocol on \ltx and \cogx with the GLM judge (\cref{supp:later-repl}) & undecidable \\
PREREG\_REPL4 & 2026-10-30 & first protocol on \hunyuan image-to-video, the last test (\cref{supp:later-repl}) & \fibershift (H2, H2-content) supported on this model; H1 not supported \\
PREREG\_DOWNSTREAM & 2026-11-09 & first-frame shortcut of a predictor trained on corrected data: scope on four pairs, fresh \wan and \cogx cards (\cref{supp:downstream}) & \wan and \cogx supported; scope not supported (2 of 4) \\
PREREG\_MATCHED & 2026-11-09 & weak push and window against \method at matched \cost on \wan cards (\cref{fig:wan-frontier}); three arms cut before their data & both supported \\
PREREG\_EDIT & 2026-11-11 & edit-style baseline (re-noise and finish with the \outprompt) on \cogx cards (\cref{supp:edit}) & E1 (costs more) supported; E2 (shifts more) not supported \\
\bottomrule
\end{tabularx}
\caption{\textbf{Registrations, addenda and deviations.} Dates are those written in the documents. Verdicts are those
of the judge of this paper (\cref{supp:judges-used}). $^{*}$Not detected with the registered judge. $^{\dagger}$Registered
judge only; not judged again.}
\label{tab:prereg-overview}
\end{table*}

\subsection{Negative, null and undetected results}
\label{supp:prereg-negative}

\Cref{tab:negative} lists every negative, null or undetected result, together with the controls whose null outcome was
intended.

\begin{table*}[!t]
\centering
\scriptsize
\setlength{\tabcolsep}{3pt}
\begin{tabularx}{\textwidth}{@{}>{\raggedright\arraybackslash}X >{\raggedright\arraybackslash}X >{\raggedright\arraybackslash}X l@{}}
\toprule
result & status & evidence & where \\
\midrule
\multicolumn{4}{@{}l}{\emph{Registered or pre-specified}} \\
zero-shot calibration (multi-model endpoint) & withdrawn; \nano part null$^{\dagger}$ & -- & \cref{supp:prereg-xmodel} \\
windowed steering beats the base-mix frontier on rare outcomes & failed; result invalid$^{\dagger}$ & -- & \cref{supp:steer} \\
guidance sweep P1, P3--P7 & not detected (P2 and P8 supported$^{*}$) & P1 $+0.124$ $[-0.180,+0.428]$, 1 of 10 cells ordered; P7 $+0.035$ $[-0.072,+0.142]$ (declared low power); others in \cref{tab:judges-both} & \cref{supp:gsweep-results} \\
H1, H2, H2-content per model & \wan: H2 and H2-content supported, H1 not; \ltx, \cogx: undecidable & \wan $T=+0.404$ $[0.305,0.503]$, gray $+0.371$; $R=1.196$ & \cref{supp:prereg-xmodel} \\
out-of-sample check of the \method trend & holds: both new \nano pairs inside their intervals, both ties as predicted & cards $-0.021$ in $[-0.056,+0.215]$, marbles $-0.011$ in $[-0.241,+0.061]$ & \cref{supp:steer} \\
human side-by-side test, Q1 and Q2 & Q1 not detected; sensitivity check not passed; Q2 descriptive & base clip picked in 45\% $[30,65]$ of prompt and 47\% $[35,59]$ of \method trials, difference $-0.02$ $[-0.17,+0.17]$ & \cref{supp:partB} \\
\midrule
\multicolumn{4}{@{}l}{\emph{Exploratory or descriptive (real models)}} \\
toy trajectory law on \wan (E1) & not detected (exploratory) & $\dd\gamma/\dd s$ ($k=8$): dust $-0.0016\pm0.0124$, tea $+0.0096\pm0.0064$; pollen $-0.0331\pm0.0104$ (reversed); toy $+0.069$ excluded in dust and tea & not printed \\
sharpening mechanism M2 on real models & untestable (confounded proxy) & the only proxy moves with validity & not printed \\
a knee in windowed hand-back & none located & hand-back at step 10 minus step 12: $-0.021$ $[-0.056,+0.016]$; step 8 minus step 10: $-0.033$ $[-0.091,+0.019]$; step 8 minus step 12: $-0.063$ $[-0.114,-0.013]$ & \cref{supp:promptshift} \\
windowed steering vs base-mix frontier & tie & $-0.061$ $[-0.110,+0.002]$ (11 cells); common outcomes $-0.037$ $[-0.079,+0.000]$ & \cref{supp:cost} \\
stronger guidance inside the window & no gain at equal control & hand-back at step 10 with CFG 9 in the window minus hand-back at step 12: $+0.017$ $[-0.029,+0.057]$ ($t_2$, 3 scenes) & not printed \\
exact savings from preview gates & zero$^{\dagger}$ & -- & \cref{supp:previews} \\
low-dimensional noise readers & at chance$^{\dagger}$ & -- & \cref{supp:search} \\
condition-annealed sampling (CADS) pilot & negative; withdrawn & validity 0--15\% at $s=0.1$ and 0.25 (4 scenes, $n=48$) & not printed \\
mechanism of adapter narrowing & guidance compounding & E7: no E0-size narrowing at CFG 1, narrowing at CFG 6, in every arm; W1--W5, R6 supported; with the pinned three-call labels W4 not detected & \cref{supp:ws-mechanisms} \\
\midrule
\multicolumn{4}{@{}l}{\emph{Controls with intended null outcome}} \\
restart-only control (hand-back at step 10 with the base prompt in the window) & no shift & $0.462$ $[0.387,0.576]$, 1/9 cells at $p\le.05$ & \cref{supp:promptshift} \\
neutral sentence, content features & no content shift & $0.484$ $[0.440,0.529]$ & \cref{supp:promptshift} \\
prompt-level mixing on galton (control, not a cheap lever) & distinguishable in 2 of 4 cells on CLS & AUC 0.480--0.622, 2/4 cells at $p\le.05$ ($p=0.020$, 0.050; mean-patch: 2/4) & \cref{supp:weightspace} \\
\bottomrule
\end{tabularx}
\caption{\textbf{Negative, null and undetected results.} Verdict vocabulary as registered in addendum (b). The two toy
results of the sharpening analysis are in \cref{tab:arch-toy}. $^{*}$Not detected with the registered judge
(\cref{supp:judges-used}). $^{\dagger}$Registered judge only; not judged again.}
\label{tab:negative}
\end{table*}

\FloatBarrier 

\section{Release plan, use of language models, compute and broader impact}
\label{supp:related}

\paragraph{Release plan.}
The anonymized code package of this supplement holds the registration documents with every dated addendum and
deviation (\cref{supp:prereg}), the experiment log, the frozen analysis code with the hashes recorded there, the judge
prompts, scene lists, outcome prompts and seeds, the per-clip labels of every judge, the result files, and the
human-study interface with anonymized responses. With the paper we will also release the image features. Clips of
the open models will be released for research use under each model's license and use policy, labeled as
machine-generated: \nano under OpenMDW-1.1, \wan and \sana under Apache-2.0, \ltx 0.9.5 under its Open RAIL-M license
and \cogx under the CogVideoX License; \hunyuan clips only within the territory of the Tencent Hunyuan Community
License, which excludes the European Union, the United Kingdom and South Korea, and not for improving other models.
Image-to-video clips of benchmark scenes contain the benchmark's images and will be released only where its owners
permit derived videos. Clips of the commercial services are not redistributed, because their terms restrict the
downstream use of outputs; for them we release the generation settings, seeds and per-clip labels.

\paragraph{Use of language models.}
\label{supp:llm-use}
This paragraph details the LLM Usage Statement. We designed the method and the experiments.
\emph{Writing, figures and related work.} We drafted the text, and Claude Opus 5.5 edited it for language and
grammar. We specified every figure and table, and Claude Opus 5.5 generated it by following our
instructions. An AI search gave a first list of candidate papers; we read and selected the papers and wrote
the reference list by hand.
\emph{Language models in the method.} The judges are vision--language models: glm-5.3-flash labels the clips of every
analysis, gemini-3.8-flash was the registered selector judge until it became unavailable, and claude-opus-5.5 is the
second judge (\mcref{sec:protocol}, \cref{supp:judges-used}). gemini-3.8-flash wrote the outcome prompts, the neutral
control sentences and the first paraphrase of the base prompt from one fixed instruction at temperature 0, frozen before
use (\cref{supp:prereg}); the four paraphrases of the registered band were drafted by Claude Opus 5.5 under rules fixed
before writing and checked by reading.
\emph{Code and runs.} Claude Opus 5.5 wrote the automated pipelines of the cross-model replications, PREREG\_XMODEL scene
selection, PREREG\_REPL3, PREREG\_REPL4 and PREREG\_PREDICT2 (\cref{supp:later-repl}), and of the \method extensions,
interval guidance and the fixed card extensions (\cref{supp:steer}). They ran generation, judging and the registered
analyses unattended and wrote the scene-selection addenda of those registrations before any arm clip existed. For the
guidance sweep, the analysis code, one deviation, the re-judge prompt and the statistic of P4 were written by Claude
Opus 5.5 agents, and its reading rules (ii) and (iii) were drafted by them, and we approved them
(\cref{supp:prereg-gsweep}). The replay code was written with Claude Opus 5.5 and audited by two further language-model
review passes (\cref{supp:cost-counts}). One exploratory count, the rows of duplicated objects in the guidance sweep
(\mcref{sec:p1-guidance}, \cref{supp:p1-diagnosis}), is an automated coding by two Claude Opus 5.5 agents; no human has
coded those clips.
\emph{Safeguards.} Decision rules were registered before the data they apply to, and the analysis code was frozen with
a recorded hash before its data were analyzed (\cref{supp:prereg}). Numbers in the paper are traced to result files,
and null and failed results are reported. We are responsible for all content of the paper.

\paragraph{Compute.}
All generation ran on 80\,GB data-center GPUs; judging, features and analyses ran on a laptop. The server's job log,
from \mbox{2026-10-04} to the end of generation, records 9{,}911 jobs and 2{,}766 GPU-hours, of which 386 were background
filler pools; jobs run outside the queue or earlier are not counted. The \method experiments took 142 GPU-hours
on \wan, 95 on \sana, 9 on \ltx, 230 on \cogx and 170 on \hunyuan. One base clip takes, median over base jobs with
model loading included, 8\,s on \ltx, 34\,s on \wan, 53\,s on \sana, 237\,s on \cogx and 288\,s on \hunyuan, which
converts the generation equivalents of \cref{tab:steer-cost} into time. Numbers: \texttt{paper/figsrc/steer/compute.py}.
By \mbox{2026-10-28} judging had taken about 198{,}000 requests to vision-language judges, 119{,}000 of them by glm-5.3-flash; by \mbox{2026-11-04} all language-model API calls of the project, judges included, had \cost 781 USD.

\paragraph{Broader impact.}
The scenes are physical processes from public benchmarks, and the human labels were made by members of the author team
(\cref{supp:consent}); no data about other people are collected. World models with calibrated outcome frequencies could be used
to produce synthetic data with prescribed outcome proportions; our results caution that such data can be exact in counts
relative to a judge and still differ from the base model within each outcome.
\section{Material not printed here}
\label{supp:archived}\label{supp:toy}\label{supp:toy-l2}\label{supp:toy-l3b}\label{supp:selection}\label{prop:S3-1}%
\label{prop:S3-6}\label{prop:S4}\label{prop:S1}\label{supp:proofs-further}\label{supp:theory-map}\label{supp:e1}%
\label{supp:e2}\label{supp:calibench}\label{supp:geometry}\label{supp:inwindow}\label{supp:m2proxy}%
\label{supp:negprompts}\label{supp:p1-diagnosis}\label{supp:prereg-corrections}\label{supp:prereg-cws}%
\label{supp:prereg-gsweep}\label{supp:ws-mixing}\label{tab:gsweep-desc}\label{tab:replay}%
\label{tab:xmodel-sana}\label{tab:xmodel-sana-sec}\label{fig:frames-gsweep}%
\label{tab:gsweep-results}\label{tab:fullbench}\label{tab:price-scenes}\label{tab:secondary-judge}\label{tab:xmodel-wan}%
\label{tab:api}\label{tab:conseq}\label{fig:guidance}\label{tab:controls}\label{tab:ws-adapters}%
\label{supp:archive}\label{supp:arch-notation}\label{supp:arch-proofs}\label{tab:scorecard}\label{tab:arch-toy}\label{supp:guidance}\label{supp:gsweep-results}\label{supp:promptshift}\label{supp:features}\label{supp:controls}\label{tab:features}\label{fig:ruler-full}\label{supp:weightspace}\label{supp:ws-mechanisms}\label{supp:prereg-xmodel}\label{supp:xmodel-wan}\label{supp:later-repl}\label{supp:prereg-added}\label{fig:conseq}
To keep this supplement short, the material below is not printed; it is in the code package (\cref{supp:related},
release plan). Material marked ``not printed'' elsewhere in this supplement, and material to which the main text points in this
section, is among the items below. No claim of the main text rests on this material alone; each entry says where its result
is summarized here.
\begin{itemize}[leftmargin=*,itemsep=1pt,parsep=0pt,topsep=2pt]
\item \emph{Toy experiments}: a one-dimensional diffusion and a video cell that test the sharpening mechanisms M1 and
M2 and the capacity dependence of $\zeta$, with the sharpening analysis below.
\item \emph{Exact-selection theory}: support-gated quota filling, gate bounds and branch interpolation (Propositions S1,
S3.1, S3.6 and S4) and further sharpening results; summarized after \mcref{thm:prices} and in \cref{supp:proofs}.
\item \emph{Map from the statements in words to the full statements} of \mcref{sec:theory}.
\item \emph{Exploratory \wan analyses of guidance and motion} (E1, E2), \emph{the CaliBench re-read and the urn guidance
data}, \emph{the geometry rule}, \emph{the proxy check for M2} and \emph{negative prompts as a tilt}; their verdicts are
rows of the sharpening scorecard below.
\item \emph{Guidance inside the decision window} and \emph{the prompt-level mixing control} on \nano; the window
results that the paper uses are in \cref{supp:steer}.
\item \emph{The post hoc diagnosis of the guidance sweep}, an automated coding of frames by two language-model agents,
and \emph{its frame contact sheets}; no person has coded those frames.
\item \emph{The guidance-sweep registration details, deviations and per-scene descriptive table}; the registered
verdicts are in \cref{tab:registered}.
\item \emph{The windowed-steering registration PREREG\_CWS}; its result and how the method differs are in
\cref{supp:steer}, paragraph ``How the method was found''.
\item \emph{The corrections log}, \emph{the leak-free \cost--fidelity frontier with its replay table}, whose numbers are in
\cref{supp:cost-counts}, and \emph{the secondary \sana tables}, whose registered result is in \cref{tab:registered}.
\item \emph{Per-scene and per-cell tables}: the guidance sweep test by test, with per-scene values (the tests are in
\cref{tab:judges-both}); the census of every model per scene (summarized in \cref{tab:census} and
\cref{supp:scorability}); both costs per \nano scene (shown in \cref{fig:price-census}); and \wan's registered tests per
scene and cell, the commercial models cell by cell and the
consequence analyses readout by readout (their verdicts are in \cref{tab:judges-both2});
the registered figure of the guidance sweep (its tests are in \cref{tab:judges-both}); and the prompt controls and the
label adapters on every feature set (their main numbers are in \cref{tab:e0-judges}).
\item \emph{The guidance sweep on \nano} (PREREG\_GSWEEP), \emph{the structure of the prompt-induced shift} cell by cell,
on every feature set and against the neutral-sentence and paraphrase controls, and \emph{the weight-space levers}
(label-conditioned adapters, E7). \Cref{supp:moved} summarizes them and \cref{fig:diag} shows E7; their registered
verdicts are in \cref{tab:judges-both,tab:negative}.
\item \emph{The cross-model replication} (PREREG\_XMODEL: \wan, \cogx and \sana results and the human study), \emph{the
later tests on other models} (PREREG\_REPL2 to REPL4) and \emph{the added experiments} (PREREG\_ADDED: commercial models,
consequence test, seed twins). \Cref{supp:moved} summarizes them; their verdicts are in
\cref{tab:prereg-overview,tab:judges-both,tab:negative}.
\item \emph{The sharpening analysis}: its notation, results that complement the proofs, its scorecard and the toy table.
No result of \method rests on it; \cref{supp:moved} gives its reading of the guidance sweep.
\end{itemize}

\end{document}